\pdfoutput=1
\documentclass[10pt,twocolumn,letterpaper]{article}
\usepackage[T1]{fontenc}
\usepackage[pagenumbers]{cvpr}  %
\newcommand{\benchmarkname}{\texorpdfstring{\textup{\textsc{RePin}}}{RePin}}%
\newcommand{\taskID}{ID}
\newcommand{\taskPT}{PT}
\newcommand{\taskDE}{DE}
\newcommand{\emo}[1]{\raisebox{-0.18em}{\includegraphics[height=1em]{figures/emoji/#1.png}}}
\definecolor{nodeE}{HTML}{5C913B}
\definecolor{nodeI}{HTML}{3B88C3}
\definecolor{nodeP}{HTML}{DD2E44}
\definecolor{nodeD}{HTML}{F4900C}
\newcommand{\nodeE}{\ensuremath{E}}\newcommand{\cnodeE}{\ensuremath{\textcolor{nodeE}{E}}}
\newcommand{\nodeI}{\ensuremath{I}}\newcommand{\cnodeI}{\ensuremath{\textcolor{nodeI}{I}}}
\newcommand{\nodeP}{\ensuremath{P}}\newcommand{\cnodeP}{\ensuremath{\textcolor{nodeP}{P}}}
\newcommand{\nodeD}{\ensuremath{D}}\newcommand{\cnodeD}{\ensuremath{\textcolor{nodeD}{D}}}
\usepackage{tikz}\usetikzlibrary{arrows.meta} %
\usepackage{multirow}  %
\usepackage{colortbl}  %
\newcommand{\taskchip}[2]{\begingroup\setlength{\fboxsep}{1.6pt}\colorbox{#1!13}{\textcolor{#1!80!black}{\textbf{#2}}}\endgroup}
\newcommand{\inlinechip}[2]{\begingroup\setlength{\fboxsep}{0.8pt}\colorbox{#1!7}{\textcolor{#1!65!black}{\textnormal{#2}}}\endgroup}

\DeclareRobustCommand{\qtl}[1]{\mbox{\foreach \s in {#1}{\ifnum\s=0 X\else Y\fi}}}

\usepackage{tcolorbox}\tcbuselibrary{skins}
\newtcolorbox{promptbox}[2][]{enhanced, colback=black!4, colframe=black!55, coltitle=white, colbacktitle=black!55,
  fonttitle=\bfseries\small, title={#2}, boxrule=0.5pt, arc=1.2pt, left=5pt, right=5pt, top=4pt, bottom=4pt,
  toptitle=1.5pt, bottomtitle=1.5pt, before skip=5pt, after skip=5pt, fontupper=\ttfamily\footnotesize,
  before upper={\raggedright\frenchspacing\setlength{\parskip}{3.5pt}\setlength{\parindent}{0pt}}, #1}
\newcommand{\pph}[1]{<#1>}
\definecolor{phFrame}{HTML}{1B8A8A}\definecolor{phRef}{HTML}{6E4BB3}\definecolor{phPlace}{HTML}{8A6A1F}\definecolor{phDir}{HTML}{A23B72}
\newcommand{\pphc}[2]{{\setlength{\fboxsep}{0.8pt}\colorbox{#2!16}{\textcolor{#2!60!black}{\bfseries <#1>}}}}
\newcommand{\pkeyc}[2]{{\rmfamily\bfseries\setlength{\fboxsep}{1.2pt}\colorbox{#2!16}{\textcolor{#2!60!black}{#1}}}}                                           %
\newcommand{\ponly}[1]{\quad{\rmfamily\itshape\color{black!65}#1}}   %
\newcommand{\pkey}[1]{{\rmfamily\bfseries #1}}                       %
\newcounter{promptboxfig}
\newcommand{\promptcaption}[2]{\refstepcounter{promptboxfig}\label{#1}\par\vspace{4pt}{\small Box~\thepromptboxfig. #2\par}}

\definecolor{cvprblue}{rgb}{0.21,0.49,0.74}
\usepackage[pagebackref,breaklinks,colorlinks,allcolors=cvprblue]{hyperref}

\def\confName{CVPR}
\def\confYear{2027}

\title{\benchmarkname{}: Benchmarking Interaction-Grounded\\
Object Memory in Egocentric Video}

\author{Wenqi Jia \qquad Junho Kim \qquad James Matthew Rehg\\
University of Illinois at Urbana-Champaign}

\InputIfFileExists{output/pdf/build-mode.tex}{}{}
\ifdefined\MainTextOnly
  \makeatletter
  \InputIfFileExists{output/pdf/supplementary-labels.tex}{}{}
  \makeatother
\fi

\begin{document}
\raggedbottom
\twocolumn[{
  \renewcommand\twocolumn[1][]{#1}%
  \maketitle
  \begin{minipage}{\textwidth}
\centering
\includegraphics[width=\textwidth]{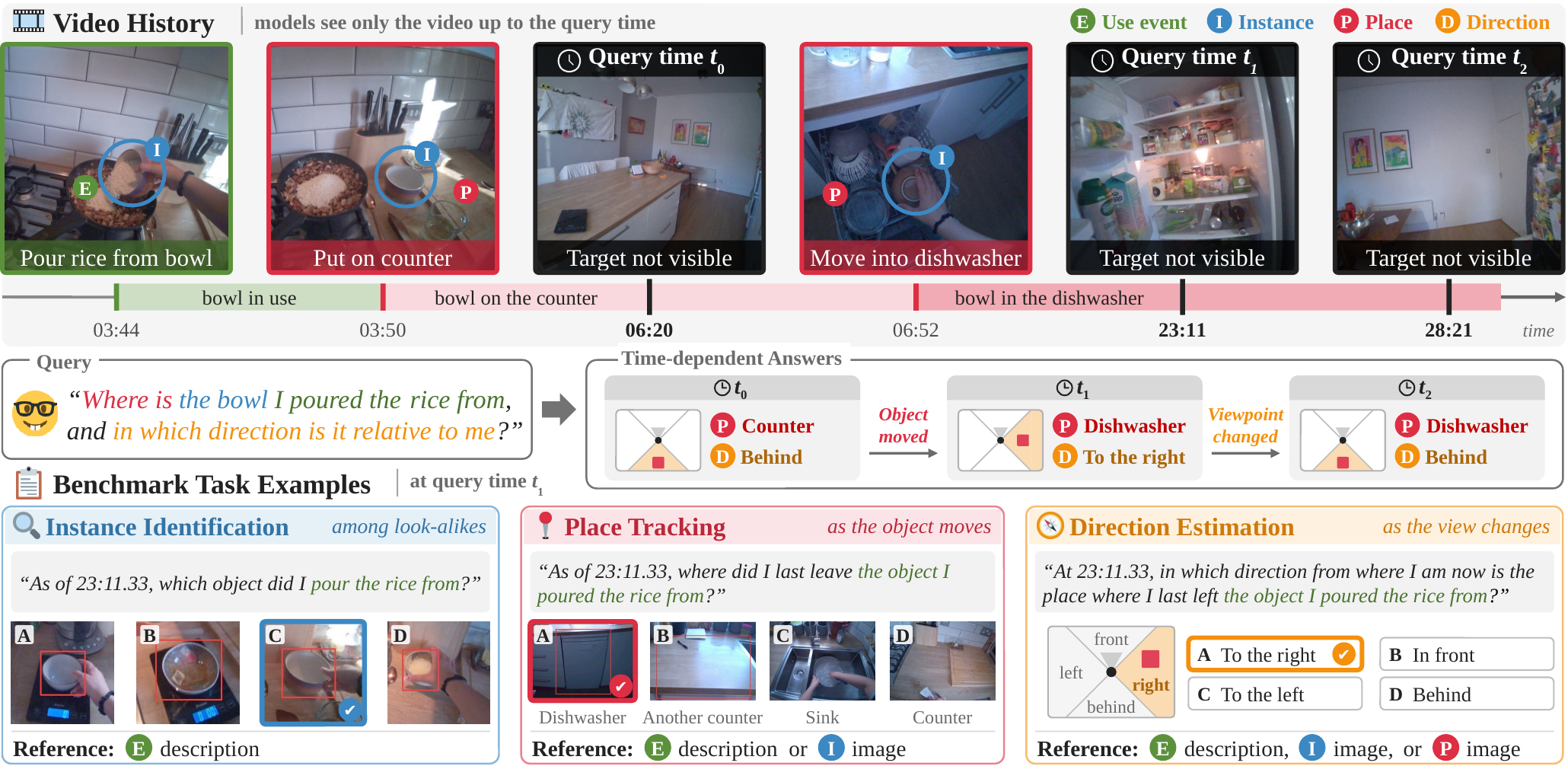}
\captionof{figure}{\textbf{Interaction-grounded object memory.}
The use event identifies the target bowl among similar instances. The bowl
moves from the counter to the dishwasher between $t_0$ and $t_1$.
Between $t_1$ and $t_2$, its resting place stays fixed while its direction
changes with the viewpoint. The lower panels show the three tasks at $t_1$.}
\label{fig:task-overview}
\end{minipage}

  \vspace{8pt}
}]
\begin{abstract}
We introduce \benchmarkname{}, a benchmark for interaction-grounded object
memory in egocentric video. Its three connected tasks (Instance
Identification, Place Tracking, and Direction Estimation) link a past use
event to a specific instance among similar objects, its latest resting
place, and that place's direction from the current view. The target object
is out of view for place and direction queries. Matched questions about
the same object support controlled reference and evidence comparisons,
measure joint correctness across tasks, and test whether answers update
after the object moves.
Built on HD-EPIC, \benchmarkname{} contains 5,669 questions and 20,653
question--reference combinations with human-reviewed components.
We evaluate seven open-weight and two proprietary vision--language models.
On shared questions with identical visual inputs, humans score
\mbox{89--91\%}, exceeding the best proprietary scores by up to 31.7
percentage points. After an object moves, Place Tracking accuracy drops by
\mbox{13--34} points for eight of the nine models, and six of the seven
open-weight models choose the old place more often than the new one.
Even with instance images
for Place Tracking and correct place images for Direction Estimation,
all three answers are correct for at most 38.9\% of matched objects with
proprietary models and 3.1\% with open-weight models. These results show
that current models do not reliably update an object's place and direction
as it moves and the wearer's viewpoint changes.\\
Project page: \url{https://vjwq.github.io/RePin}\par
\end{abstract}

\section{Introduction}
\label{sec:introduction}
\nopagebreak[4]
A wearable assistant could help users find specific objects they used
earlier. While cooking, for example, a user may ask, \emph{``Where did I
leave the bowl I poured the rice from?''} Several similar bowls may have
been used, and the intended one may have since been moved elsewhere. With
the object out of view at query time, the assistant must identify the
intended instance from its past use, recover its latest resting place, and
relate that place to the user's current view to indicate where to look
(Fig.~\ref{fig:task-overview}). Reliable assistance therefore requires
correct instance, place, and direction judgments for the same object.

Existing benchmarks cover different parts of this process. Some ask which of several similar instances is meant~\cite{goletto2024amego,xiao2026myego}; others locate a target specified by a crop, box, or unique name~\cite{grauman2022ego4d,mai2023egoloc,perrett2025hdepic,ma2026beyond3d}, or estimate its direction relative to the wearer~\cite{wang2026ucsbench,ma2026beyond3d}.
However, evaluating these capabilities on unmatched questions leaves unclear whether a model can make all three judgments correctly for the same object. Existing benchmarks also do not score repeated queries about an object separately by whether it has moved, which is needed to test whether answers update after a move and remain correct otherwise.

We introduce \benchmarkname{}, the first benchmark for interaction-grounded object memory in egocentric video that links instance, place, and direction through matched questions about the same objects. \benchmarkname{} organizes object finding
along the chain
$\cnodeE\rightarrow\cnodeI\rightarrow\cnodeP\rightarrow\cnodeD$:
from a past use event ($\cnodeE$) to the object instance ($\cnodeI$), its
latest resting place ($\cnodeP$), and that place's direction ($\cnodeD$) from
the current view. We probe each link through Instance
Identification ($\cnodeE\rightarrow\cnodeI$), Place Tracking
($\cnodeI\rightarrow\cnodeP$), and Direction Estimation
($\cnodeP\rightarrow\cnodeD$). The chain describes
how the tasks depend on one another; each question is
answered independently. The target object is out of view for place and
direction queries.

Matched questions support controlled comparisons across target
references, video evidence, and query times. Replacing an event
description with an instance or place image provides a later entry point
into the chain. Varying the input frames tests how performance
depends on the available video evidence. Answers to repeated
Place Tracking queries are scored separately with and without an intervening
move. On objects matched across all three
tasks, we also measure how often instance, place, and direction judgments
are all correct, capturing joint performance that separate task scores do
not reveal.

\benchmarkname{} is constructed from HD-EPIC~\cite{perrett2025hdepic}
videos and annotations and contains 5,669 questions; pairing each with its
target references yields 20,653 question--reference combinations.
Video histories average 20.6 minutes and extend up to 74.7
minutes. In most questions, the wearer has already handled another object
of the target's fine-grained category before the query, so a category name
alone cannot identify the intended instance. Human reviewers verify
object identities, referring events, placements, query visibility, and
reference images.

Our work makes the following contributions:
\begin{itemize}[leftmargin=*,nosep]

\item \textbf{Interaction-grounded object memory.} We formulate finding a previously used object as identifying a specific instance among similar ones from its past use, tracking its latest resting place, and estimating that place's direction as objects move and viewpoints change.
\item \textbf{Matched evaluation across tasks and time.} \benchmarkname{} provides 5,669 questions with human-reviewed components and matches questions about the same object to measure joint correctness across tasks, updates after moves, and continued correctness without moves. Controlled changes to target references and input frames isolate the effects of target specification and video evidence.

\item \textbf{Where the chain breaks.} We evaluate nine vision--language models against humans under matched visual inputs, revealing a substantial gap in interaction-grounded object memory. Current models struggle to make reliable judgments about the same object across tasks and query times as its place and the wearer's viewpoint change.

\end{itemize}

\section{Related Work}
\label{sec:related-work}
Tab.~\ref{tab:benchmark-comparison} compares related benchmarks in terms of
task coverage and support for paired comparisons.
\begin{table}[t]
\centering
\footnotesize
\setlength{\tabcolsep}{2.2pt}
\renewcommand{\arraystretch}{1.12}
\DeclareRobustCommand{\hbY}{\tikz[baseline=-2.3pt]{\fill[black!85] (0,0) circle (2.5pt);}}
\DeclareRobustCommand{\hbP}{\tikz[baseline=-2.3pt]{\draw[black!85,line width=0.45pt] (0,0) circle (2.5pt);
  \fill[black!85] (0,2.5pt) arc (90:270:2.5pt) -- cycle;}}
\DeclareRobustCommand{\hbN}{\tikz[baseline=-2.3pt]{\draw[black!40,line width=0.45pt] (0,0) circle (2.5pt);}}
\caption{\textbf{Comparison with the closest benchmarks.} \hbY~yes,
\hbP~partly, \hbN~no; ---: the target is given by a crop or box. The first
three columns say whether a benchmark asks which instance (\emo{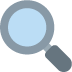}),
where an object is (\emo{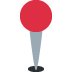}), and its direction from the current view
(\emo{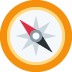}). The last four say whether it offers the paired comparisons of
Sec.~\ref{sec:counterparts}, across references, evidence, time and tasks;
Temporal requires paired scores before and after a move.
Details are in App.~\ref{app:benchmark-comparison}.}
\label{tab:benchmark-comparison}
\begin{tabular*}{\columnwidth}{@{\extracolsep{\fill}}lccccccc@{}}
\toprule
Benchmark & \cellcolor{nodeI!14}\emo{which} & \cellcolor{nodeP!14}\emo{where} & \cellcolor{nodeD!14}\emo{way} & Reference & Evidence & Temporal & Task \\
\midrule
Ego4D VQ3D~\cite{mai2023egoloc} & --- & \hbY & \hbY & \hbN & \hbN & \hbN & \hbN \\
AMB~\cite{goletto2024amego} & \hbY & \hbY & \hbN & \hbN & \hbN & \hbN & \hbP \\
HD-EPIC VQA~\cite{perrett2025hdepic} & --- & \hbY & \hbP & \hbN & \hbP & \hbN & \hbN \\
MyEgo~\cite{xiao2026myego} & \hbY & \hbY & \hbN & \hbN & \hbY & \hbN & \hbN \\
EgoStream~\cite{forte2026egostream} & \hbN & \hbY & \hbN & \hbN & \hbN & \hbP & \hbN \\
VSTAT~\cite{yu2026vstat} & \hbY & \hbY & \hbN & \hbN & \hbP & \hbN & \hbP \\
UCS-Bench~\cite{wang2026ucsbench} & \hbN & \hbY & \hbY & \hbN & \hbN & \hbP & \hbN \\
Beyond3D~\cite{ma2026beyond3d} & \hbN & \hbY & \hbY & \hbN & \hbP & \hbN & \hbP \\
STORM-Bench~\cite{zhong2026storm} & \hbP & \hbP & \hbN & \hbN & \hbN & \hbP & \hbP \\
\midrule
\textbf{Ours} & \hbY & \hbY & \hbY & \hbY & \hbY & \hbY & \hbY \\
\bottomrule
\end{tabular*}
\end{table}

\noindent\textbf{Object Identification and Grounding.}
Ego4D visual queries~\cite{grauman2022ego4d,mai2023egoloc} and HD-EPIC
VQA~\cite{perrett2025hdepic} specify targets by crops and boxes, while
Beyond3D uses names unique within the video~\cite{ma2026beyond3d}.
RefEgo and LongEgoRefer study language
grounding~\cite{kurita2023refego,kato2026longegorefer}, EgoStream and
EgoProbe query past actions and event-specific details~\cite{forte2026egostream,pang2026egoprobe}, and MyEgo asks personalized questions
about similar instances~\cite{xiao2026myego}. \benchmarkname{} matches a use
event to a specific instance among candidate images with similar
distractors; that event also specifies the target for Place Tracking and
Direction Estimation.

\noindent\textbf{Object Memory and State Tracking.}
Prior work addresses episodic QA~\cite{barmann2022keys}, visual
retrieval~\cite{grauman2022ego4d,mai2023egoloc}, and persistent 3D object
memory~\cite{plizzari2025osnom,chalk2026whareformer,fan2025embodiedvideoagent,chaudhari2026neverlookback}.
EgoStream, VSTAT, UCS-Bench, and STORM-Bench examine memory and state
changes over time~\cite{forte2026egostream,yu2026vstat,wang2026ucsbench,zhong2026storm}.
The Active Memories Benchmark (AMB) queries object interactions and
locations through visual references~\cite{goletto2024amego}.
\benchmarkname{} specifies an instance through a past use event and pairs
queries about its latest resting place across time, testing updates after
moves and correctness when the place is unchanged.

\noindent\textbf{Egocentric Spatial Reasoning.}
VSI-Bench studies spatial reasoning in indoor videos~\cite{yang2025thinking},
while VQ3D locates an object's last-seen position relative to the query
camera~\cite{mai2023egoloc}. UCS-Bench and Beyond3D ask for directions
relative to the wearer~\cite{wang2026ucsbench,ma2026beyond3d}.
EgoRecall grounds out-of-view targets in 3D from observation
history~\cite{tam2026egorecall}.
\benchmarkname{} compares direction judgments made from an
event description with those made from the correct place image, examining
performance when the place must be recovered from history and when it is
given.

\noindent\textbf{Diagnostic Evaluation.}
ReST evaluates activity, object, and time queries~\cite{yang2023rest}, while
MultiHop-EgoQA scores answers and supporting temporal
evidence~\cite{chen2025multihop}. Existing diagnostics vary key
frames~\cite{xiao2026myego}, textual
evidence~\cite{perrett2025hdepic,yu2026vstat,ma2026beyond3d}, or
spatiotemporal hints~\cite{nagrani2026minervaego}; OmniCompass tests
consistency when an image supplements a textual target
reference~\cite{liu2026omnicompass}. MemInStream uses evidence
controls to test memory necessity~\cite{he2026meminstream}. \benchmarkname{} changes the chain's
entry point by supplying the correct instance or place image, combining
these reference controls with evidence, temporal, and cross-task comparisons
on matched questions about the same object.

\section{Tasks: From a Use Event to a Direction}
\label{sec:tasks}
\benchmarkname{} evaluates interaction-grounded object memory through three
connected tasks: identifying an object
instance from a use event, tracking its latest resting place, and estimating
the direction of that place relative to the current view
(Tab.~\ref{tab:benchmark-statistics}). Each question specifies the queried
object or place through an event description or a reference image.
\begin{table}[t]
\centering
\footnotesize
\setlength{\tabcolsep}{2pt}
\renewcommand{\arraystretch}{1.25}
\newcommand{\txt}{\emo{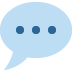}}
\newcommand{\img}{\emo{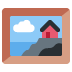}}
\newcommand{\chain}[3]{\tikz[baseline=-0.55ex,x=5mm]{
  \draw[black!18,line width=0.5pt] (0,0)--(3,0);
  \foreach \i in {0,1,2,3} \fill[black!22] (\i,0) circle (1.1pt);
  \draw[#3,line width=1.3pt,-{Latex[length=3.6pt,width=3.6pt]}] (#1,0)--(#2,0);
  \fill[#3] (#1,0) circle (1.7pt);
  \foreach \i in {1,2} {\ifnum\i>#1\relax\ifnum\i<#2\relax \fill[#3] (\i,0) circle (1.7pt);\fi\fi}}}
\newcommand{\chainhead}{\tikz[baseline=(E.base),x=5mm]{
  \node[inner sep=0pt,text=nodeE] (E) at (0,0) {$\nodeE$}; \node[inner sep=0pt,text=nodeI] at (1,0) {$\nodeI$};
  \node[inner sep=0pt,text=nodeP] at (2,0) {$\nodeP$}; \node[inner sep=0pt,text=nodeD] at (3,0) {$\nodeD$};}}
\caption{\textbf{Overview of the \benchmarkname{} tasks.}
Each row pairs a task with a reference type;
its arrow runs from the entry point to the node asked for.
\txt: text; \img: image. \#Obj.: object instances, counted per recording;
\#Q: questions, 5,669 in total.}
\label{tab:benchmark-statistics}
\begin{tabular*}{\columnwidth}{@{\extracolsep{\fill}}llcccc@{}}
\toprule
Asks for & Reference & \chainhead & Options & \#Obj. & \#Q \\
\midrule
\emo{which}\ \textcolor{nodeI}{Instance} & \txt\ Event & \chain{0}{1}{nodeI} & 4\,$\times$\,\img & 1,061 & 1,203 \\
\midrule
\multirow{2}{*}{\emo{where}\ \textcolor{nodeP}{Place}} & \txt\ Event & \chain{0}{2}{nodeP}
& \multirow{2}{*}{4\,$\times$\,\img} & \multirow{2}{*}{1,066} & \multirow{2}{*}{2,880} \\
& \img\ Instance & \chain{1}{2}{nodeP} & & & \\
\midrule
\multirow{3}{*}{\emo{way}\ \textcolor{nodeD}{Direction}} & \txt\ Event & \chain{0}{3}{nodeD}
& \multirow{3}{*}{4\,$\times$\,\txt} & \multirow{3}{*}{880} & \multirow{3}{*}{1,586} \\
& \img\ Instance & \chain{1}{3}{nodeD} & & & \\
& \img\ Place & \chain{2}{3}{nodeD} & & & \\
\bottomrule
\end{tabular*}
\end{table}

\subsection{The \texorpdfstring{$\nodeE\rightarrow \nodeI\rightarrow \nodeP\rightarrow \nodeD$}{E-I-P-D} Chain}
{
We consider queries issued at times $t$ along an egocentric video stream.
For each query, the model receives video frames sampled only from the
prefix $V_{\leq t}$. Let $\cnodeE$ denote a prior use event involving
object instance $\cnodeI$. Its latest resting place $\cnodeP_t$ is where
$\nodeI$ was last visibly put down and left by $t$.
$\cnodeD_t$ is the horizontal direction of $\nodeP_t$ relative to the
camera heading at $t$. Alongside the video frames, a target reference
describes $\nodeE$ textually or depicts $\nodeI$ or $\nodeP_t$ visually.\par}

\subsection{Three Tasks Along the Chain}
\label{sec:three-tasks}
\begin{itemize}[leftmargin=1.45em,labelsep=0.4em,nosep]
\item[\emo{which}] \taskchip{nodeI}{Instance Identification (\taskID{})}
Given a description of $\nodeE$ and four candidate images
$\mathcal{C}=\{c_1,\dots,c_4\}$, select the image depicting $\nodeI$. The
candidates are distinct object instances from the same recording.
\item[\emo{where}] \taskchip{nodeP}{Place Tracking (\taskPT{})}
Given a target reference and four candidate places
$\mathcal{A}=\{a_1,\dots,a_4\}$, each represented by a photograph, select
the target's latest resting place $\nodeP_t$. The object is out of view at
$t$, and its resting place may have changed since the use event.
\item[\emo{way}] \taskchip{nodeD}{Direction Estimation (\taskDE{})}
Given a target reference, select the direction $\nodeD_t$ of
$\nodeP_t$ from $\{\text{front},\text{left},\text{behind},\text{right}\}$.
The four directions correspond to
$90^\circ$ horizontal sectors, with front centered on the camera heading
at $t$. The target object is out of view at $t$.
\end{itemize}

{
Repeated \taskPT{} and \taskDE{} queries test whether answers update when
the correct answer changes and remain correct otherwise. \taskPT{} groups
query the same object at increasing times with fixed candidate places and
option order. Their correct place sequences are
\inlinechip{nodeP}{\qtl{0}}, \inlinechip{nodeP}{\qtl{0,0}},
\inlinechip{nodeP}{\qtl{0,1}}, \inlinechip{nodeP}{\qtl{0,1,1}}, and
\inlinechip{nodeP}{\qtl{0,0,1}}, where \qtl{0} denotes the initial place and
\qtl{1} the place after a move. Figure~\ref{fig:task-overview} illustrates
an \qtl{0,1,1} group. For \taskDE{}, we pair queries about the same object
and referring event at different times.\par}

\subsection{Target Specification}
\label{sec:target-specification}
We consider three types of target reference, corresponding to entry points
$\nodeE$, $\nodeI$, and $\nodeP$ in
the chain, respectively.
\begin{itemize}[leftmargin=*,nosep]
  \item \textbf{Event description.} A first-person
  description of the use event that names the target at one of three
  levels, \textbf{generic} (\taskchip{nodeE}{object}),
  \textbf{coarse} (\taskchip{nodeE}{container}), or
  \textbf{fine} (\taskchip{nodeE}{bowl}):
  ``the object\,/\,container\,/\,bowl I poured the rice from.''
  \taskID{} uses only the generic wording, and the main results for the
  other tasks also use it.
  \item \textbf{Instance image.} An image from earlier in the same recording,
  with the target marked by a bounding box, replaces the event description.
  \item \textbf{Place image.} A photo of $\nodeP_t$ specifies the place whose
  direction is queried.
\end{itemize}
For each task and reference type, we indicate the entry and
answer nodes (Tab.~\ref{tab:benchmark-statistics}):
$\nodeE\!\rightarrow\!\nodeI$; $\nodeE\!\rightarrow\!\nodeP$ and $\nodeI\!\rightarrow\!\nodeP$;
$\nodeE\!\rightarrow\!\nodeD$, $\nodeI\!\rightarrow\!\nodeD$ and $\nodeP\!\rightarrow\!\nodeD$.
For image references, the model must still associate the depicted object or
place with the video.

\subsection{Paired Comparisons}
\label{sec:counterparts}
Building on these task--reference combinations, we compare
answers about the same object instance while varying the target reference,
input frames, query time, or task. Formally, we represent an evaluation instance as
$q=(\nodeI,c,F,t,k)$, where $\nodeI$ is the target instance, $c$ the target
reference, $F$ the input frames, $t$ the query time, and $k$ the task.
\begin{itemize}[leftmargin=1.45em,labelsep=0.4em,nosep]
  \item[$c$] \textbf{Reference comparisons.} For the same question, we vary
  the target reference while keeping the video frames, answer options, and
  option order fixed.
  \item[$F$] \textbf{Evidence comparisons.} For the same question, we vary
  the input frames while keeping the target reference, answer options, and
  option order fixed.
  \item[$t$] \textbf{Temporal comparisons.} We query the same target at
  different times while keeping the task, reference, answer options, and
  option order fixed. Later queries draw evidence from a longer video history.
  \item[$k$] \textbf{Cross-task comparisons.} We pair questions across tasks
  for the same object, recording, and query time. Detailed
  matching requirements are given in App.~\ref{app:cross-task-matching}.
\end{itemize}

\section{Benchmark Construction}
\label{sec:construction}
We construct \benchmarkname{} from HD-EPIC's egocentric videos and
annotations~\cite{perrett2025hdepic}, organizing the annotations into object
records for question construction (Fig.~\ref{fig:construction-pipeline}).

{
\subsection{From Recordings to Questions}
\label{sec:construction-steps}
HD-EPIC provides 156 egocentric recordings from nine kitchens, with action
narrations, object annotations, scene geometry, and camera poses
(Fig.~\ref{fig:construction-pipeline}, block~1).

\noindent\textbf{Object records.}
Human reviewers confirm object identities and merge or split the
annotated tracks so that each record corresponds to one instance
$\nodeI$ (block~2).
Coarse and fine category labels are proposed with
GPT-6.1 Sol~\cite{openai2026gpt61sol} and reviewed by human annotators. Each
record contains these labels, use
events $\nodeE$ derived from the narrations with their time intervals, and
a placement history.

\noindent\textbf{Referring events.}
GPT-6 Astra~\cite{openai2026gpt6astra} extracts the wearer's interactions with
objects from the narrations as use events, recording the action,
material, and object role (instrument, source, destination, or vessel).
Consecutive narrations of the same action are merged into one event.
We retain an event as a \emph{referring event} when (i)~human reviewers confirm
the target object, action, and role against the video, and (ii)~its description uniquely
identifies the object within the video prefix of every
query that uses it. We derive first-person
descriptions from the retained events, following the task-specific wording conditions in
Sec.~\ref{sec:target-specification}. An object can have multiple
referring events, each yielding a separate set of questions.

\noindent\textbf{Placement histories.}
HD-EPIC annotates when each object is picked up and put down and the
kitchen fixture where it is left. Each put-down starts a resting interval,
which lasts until the next pick-up. Human reviewers verify the time and
place of every put-down.

{
\noindent\textbf{Query times.}
For \taskPT{} and \taskDE{}, we propose candidate query times using camera
poses and object positions (block~2). Human reviewers confirm that the
target is out of view at each retained query (block~3). \taskPT{} queries
fall within a resting interval, at least 30\,s after the
put-down, and
follow the temporal group structures in Sec.~\ref{sec:three-tasks};
repeated queries within an interval are at least 120\,s apart. \taskID{} queries occur after their referring events and
reuse \taskPT{} query times where possible. \taskDE{} queries are derived
from \taskPT{} query times, adjusted when needed for stable direction
labels, and supplemented so that all four directions are represented.
\par}

\begin{figure*}[t]
\centering
\includegraphics[width=\textwidth]{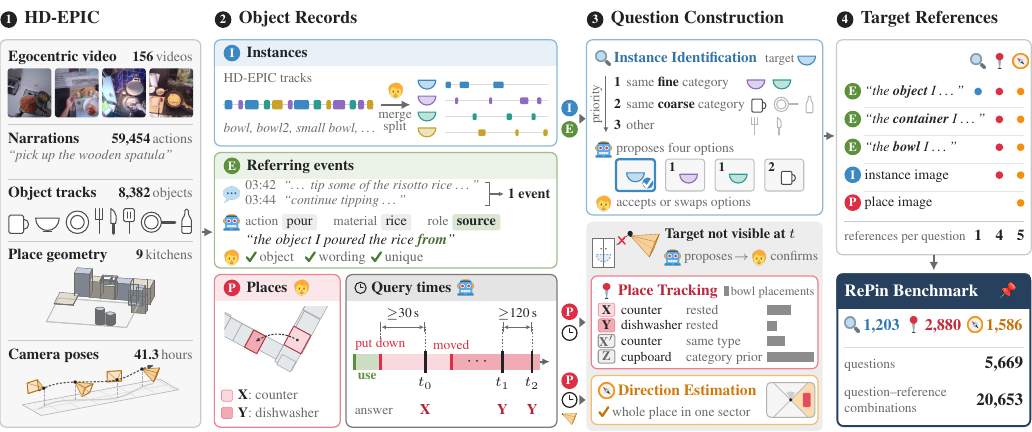}
\caption{\textbf{Construction workflow.}
From HD-EPIC videos and annotations~(1), we build object records linking
instances, use events, placements, and query times~(2). We then derive the
correct answers and construct candidate options for each task~(3), before
pairing each question with its task-specific references~(4).}
\label{fig:construction-pipeline}
\end{figure*}

{
\noindent\textbf{Question construction.}
\begin{itemize}[leftmargin=1.45em,labelsep=0.4em,nosep]
  \item[\emo{which}] \textbf{\taskID{}.} For each referring event, the object record
  identifies the target instance. We construct a four-image gallery
  containing the target and three distractors from the same recording.
  Distractors are selected first from the target's fine category, then
  its coarse category, and finally other objects when necessary. Each
  candidate is shown as a crop. Human reviewers check the gallery for
  instance recognizability and answer-revealing depictions of the queried
  use event, replacing unsuitable options.
  \par
  \item[\emo{where}] \textbf{\taskPT{}.} The resting interval containing query time $t$
  determines the correct place $\nodeP_t$. Each temporal group uses one
  four-place gallery containing all resting places occupied by the target
  within the group, with the options and their order fixed across queries.
  For each such place, we add a clearly separated alternative of the same
  type when available. Remaining options are selected using placement
  frequencies by object category and camera-pose priors, both derived from
  other recordings of the same kitchen. We also include out-of-view
  distractors to limit visibility-based shortcuts. Each place is represented
  by a fixed photograph from the kitchen's recordings, which may come from
  outside the query prefix.
  \par
  \item[\emo{way}] \textbf{\taskDE{}.} We derive the correct direction $\nodeD_t$ from
  the geometry of $\nodeP_t$ and the camera pose at $t$, using the four
  sectors defined in Sec.~\ref{sec:three-tasks}. We retain a query only
  when the entire place region lies within a single sector, with a margin
  for geometric uncertainty.
\end{itemize}
}

With the answer and options established, we pair each question
with the target references specified for its task in
Sec.~\ref{sec:target-specification} (Fig.~\ref{fig:construction-pipeline}, block~4).
}

{
\subsection{Quality Control and Statistics}
\label{sec:construction-audits}
\noindent\textbf{Review.}
Human reviewers verify object identities, referring events, placements,
query visibility, and reference images throughout construction
(Fig.~\ref{fig:construction-pipeline}). For \taskID{}, reviewers additionally
inspect each complete question, including its wording, all four options,
and the correct answer.

\noindent\textbf{Shortcut audits.}
We assess category and camera-pose shortcuts using the annotation-based
baselines described in Sec.~\ref{sec:eval-protocol}. For \taskDE{}, we select
a direction-balanced challenge subset of 484 queries on which the pose
baseline used for selection performs near chance.

\noindent\textbf{Statistics.}
In 56--67\% of questions across the three tasks, the wearer has handled
another object of the target's fine category before the query, so a
category name alone would not identify the target.
In 39\% of \taskPT{} queries, the object's last observed put-down occurs
more than 5\,min after the referring event ends. These queries require
linking the object identified by the use event to its later
placement.
}

\section{Evaluation Setup}
\label{sec:evaluation}
{
We evaluate nine vision--language models (Tab.~\ref{tab:main-results}) and
compare memory- and retrieval-based frame-selection baselines.
Models answer each question independently.

\subsection{Evaluation Protocol}
\label{sec:eval-protocol}
\noindent\textbf{Models.}
We evaluate seven open-weight VLMs (8B--31B parameters) on the full task sets.
For the two proprietary models, Gemini~3.8 Flash~\cite{google2026gemini38flash}
and GPT-6.1 Sol~\cite{openai2026gpt61sol}, we use
stratified random samples of 600 questions each for \taskID{} and \taskPT{}
and the \taskDE{} challenge subset.
Open-weight models are evaluated zero-shot by selecting the highest-scoring
option letter at the first output position, without generating a reasoning
trace; proprietary models generate answers. Prompts and inference settings
are in App.~\ref{app:inputs} and~\ref{app:model-settings}.

\noindent\textbf{Input frames.}
We compare three main video inputs, fixing the reference, answer options,
and option order:
\begin{itemize}[leftmargin=*,nosep]
  \item \emph{None.} The model receives the question, reference, and answer
  options without any video frames.
  \item \emph{Uniform.} We sample 64 frames uniformly from
  $V_{\leq t}$, including the query frame at $t$.
  \item \emph{Key.} This oracle input uses the annotated
  times of referring events and put-downs. We sample 32 frames around the referring event for
  \taskID{}, and 16 each around the event and the last put-down for
  \taskPT{} and \taskDE{}. For \taskDE{}, we also include the query frame.
\end{itemize}
For \taskDE{} with the place image, we also evaluate the
query frame alone to measure the effect of adding history
(App.~\ref{app:de-current-only}).
In Sec.~\ref{sec:results-evidence}, we also vary the frame
budget and compare MEMO~\cite{li2026memo} and CLIP~\cite{radford2021clip}
retrieval with uniform sampling (App.~\ref{app:frame-budgets}).
Video frames are resized to
$448\times448$ and presented chronologically with timestamps.

\begin{table*}[t]
\centering
\footnotesize
\setlength{\tabcolsep}{2.6pt}
\newcommand{\ch}[1]{\textcolor{black!42}{#1}}
\caption{\textbf{Main results (\%).} \taskID{}/\taskPT{} report accuracy;
\taskDE{} reports four-direction macro recall (chance: 25\%).
Event descriptions use generic wording.
Inputs: \emph{none}, no video; \emph{unif.}, 64 uniformly sampled frames;
\emph{key}, annotation-selected frames.
\textbf{Annotation-based baseline}: \taskPT{} 35.7, \taskDE{} 62.0.
\textbf{Human baseline} (64 frames / full video): \taskID{} 89.2\,/\,96.7, \taskPT{} 90.8\,/\,96.7, \taskDE{} 90.0\,/\,97.5 (challenge subset).
\ch{Gray}: the 95\% interval includes chance.
\textbf{Bold}: best open-weight model per column.}
\label{tab:main-results}
\begin{tabular*}{\textwidth}{@{\extracolsep{\fill}}l ccc ccc ccc ccc ccc ccc@{}}
\toprule
& \multicolumn{3}{c}{\cellcolor{nodeI!14}\emo{which}\,$\nodeE\!\to\!\nodeI$} & \multicolumn{3}{c}{\cellcolor{nodeP!14}\emo{where}\,$\nodeE\!\to\!\nodeP$} & \multicolumn{3}{c}{\cellcolor{nodeP!14}\emo{where}\,$\nodeI\!\to\!\nodeP$} & \multicolumn{3}{c}{\cellcolor{nodeD!14}\emo{way}\,$\nodeE\!\to\!\nodeD$} & \multicolumn{3}{c}{\cellcolor{nodeD!14}\emo{way}\,$\nodeI\!\to\!\nodeD$} & \multicolumn{3}{c}{\cellcolor{nodeD!14}\emo{way}\,$\nodeP\!\to\!\nodeD$} \\
Model & none & \textbf{unif.} & key & none & \textbf{unif.} & key & none & \textbf{unif.} & key & none & \textbf{unif.} & key & none & \textbf{unif.} & key & none & \textbf{unif.} & key \\
\midrule
\multicolumn{19}{@{}>{\columncolor{black!5}[0pt][0pt]}l@{}}{\rule{0pt}{2.1ex}\emph{Proprietary models}} \\
Gemini 3.8 Flash & 61.0 & 75.8 & 78.7 & 37.3 & 65.2 & 88.0 & 40.7 & 65.7 & 89.5 & \ch{25.2} & 48.3 & 55.0 & \ch{25.0} & 49.4 & 55.6 & 22.7 & 58.1 & 59.7 \\
GPT-6.1 Sol & 55.3 & 75.0 & 77.2 & 35.0 & 67.8 & 95.3 & 33.8 & 72.7 & 95.7 & \ch{25.4} & 59.1 & 67.9 & \ch{26.9} & 56.0 & 68.0 & \ch{24.8} & 72.9 & 69.4 \\
\midrule
\multicolumn{19}{@{}>{\columncolor{black!5}[0pt][0pt]}l@{}}{\rule{0pt}{2.1ex}\emph{Open-weight models}} \\
Gemma 4 31B~\cite{gemmateam2026gemma4} & \textbf{43.6} & 48.3 & 61.4 & \textbf{29.3} & 35.1 & 55.2 & \textbf{33.6} & 38.2 & 58.6 & \ch{23.7} & \ch{26.1} & \ch{27.3} & \ch{23.5} & \ch{24.3} & \ch{25.3} & \ch{23.3} & \textbf{30.2} & \ch{27.6} \\
Qwen3.6-27B~\cite{qwenteam2026qwen36} & 43.3 & \textbf{53.6} & \textbf{67.2} & 29.0 & \textbf{38.8} & \textbf{59.7} & 32.9 & \textbf{41.9} & \textbf{66.0} & \ch{25.6} & \ch{22.7} & \ch{26.7} & \ch{25.1} & \ch{23.7} & \ch{24.7} & \ch{24.2} & 29.1 & \textbf{27.7} \\
Gemma 4 12B~\cite{gemmateam2026gemma4} & 36.2 & 37.4 & 47.3 & 27.5 & 29.6 & 37.9 & 32.5 & 30.5 & 40.4 & \ch{27.3} & \ch{23.9} & \ch{24.5} & \ch{24.8} & \ch{25.0} & \ch{24.1} & \ch{25.3} & \ch{24.3} & \ch{25.4} \\
Qwen3.5-9B~\cite{qwenteam2026qwen35} & 36.5 & 47.9 & 58.8 & \ch{26.2} & 33.3 & 54.2 & 31.9 & 35.5 & 55.4 & \ch{24.2} & \ch{25.9} & \ch{26.7} & \ch{23.5} & \ch{25.7} & \ch{25.7} & \ch{24.7} & \ch{24.7} & \ch{27.0} \\
GLM-4.6V-Flash~\cite{glmvteam2025glm45v} & 35.0 & 37.0 & 49.3 & 26.5 & 35.3 & 57.0 & 29.7 & 37.3 & 58.6 & \ch{24.6} & \ch{26.2} & \ch{24.7} & \ch{25.2} & \ch{25.3} & \ch{24.8} & \ch{23.5} & \ch{26.1} & \ch{26.1} \\
Qwen3-VL-8B~\cite{bai2025qwen3vl} & 37.5 & 41.4 & 56.9 & 28.0 & 34.9 & 53.2 & 31.1 & 37.5 & 58.6 & \ch{25.6} & 23.0 & \ch{24.7} & \ch{24.6} & \ch{24.0} & \ch{23.5} & \ch{22.3} & \ch{24.9} & \ch{24.6} \\
InternVL3.5-8B~\cite{wang2025internvl35} & 30.9 & 28.4 & 38.1 & \ch{26.7} & 30.5 & 49.3 & 29.2 & 28.6 & 48.9 & \ch{23.8} & \ch{23.8} & \ch{24.4} & \ch{24.2} & \ch{24.7} & \ch{22.7} & \ch{27.4} & \ch{22.8} & \ch{25.7} \\
\bottomrule
\end{tabular*}
\end{table*}

\noindent\textbf{Annotation-based baseline.}
We audit shortcuts using other recordings of the same kitchen.
\taskPT{} combines placement frequencies by object category with votes
for candidate places from queries at similar camera poses; \taskDE{}
uses pose-based votes for directions.

\noindent\textbf{Human baseline.}
Four participants answered a shared set of 60 questions per
task using generic event descriptions. Each question was answered under
two conditions by different participants: the same 64 uniform frames
provided to the models, and the full video prefix $V_{\leq t}$ with free
seeking.

\subsection{Metrics}
\label{sec:eval-metrics}
We report accuracy for \taskID{} and \taskPT{} and macro recall over the
four directions for \taskDE{}.

\begin{itemize}[leftmargin=1.45em,labelsep=0.4em,itemsep=0.35em,topsep=0.25em,parsep=0pt]
  \item[$c$] \textbf{Reference comparisons.} For \taskPT{} and \taskDE{},
  we report the score change $\Delta$ when switching target references.

  \item[$F$] \textbf{Evidence comparisons.} For all three tasks, we report
  paired score differences between video inputs.

  \item[$t$] \textbf{Temporal comparisons.} For consecutive
  queries in \taskPT{} groups, we report the accuracy change with and without
  a move, post-move accuracy, how often post-move answers name the old place,
  and complete-group accuracy, which requires all queries in a group to be
  correct. \taskDE{} query pairs are analyzed in
  App.~\ref{app:direction-pairs}.

  \item[$k$] \textbf{Cross-task comparisons.} We report three-task joint
  accuracy, the share of matched objects with all three answers correct
  (event description for \taskID{}, instance image for
  \taskPT{}, correct place image for \taskDE{}).
  On matched \taskID{}--\taskPT{} and \taskPT{}--\taskDE{} pairs
  with generic event descriptions,
  we also report the second-task
  score separately for correct and incorrect first-task answers.
\end{itemize}

Scores are averaged across option orders within each question. We estimate
95\% confidence intervals by bootstrapping recordings. Matching and scoring
details are in App.~\ref{app:cross-task-matching} and
\ref{app:paired-comparisons}.

}

\section{Results}
\label{sec:results}
\begin{figure*}[t]
\centering
\includegraphics[width=\textwidth]{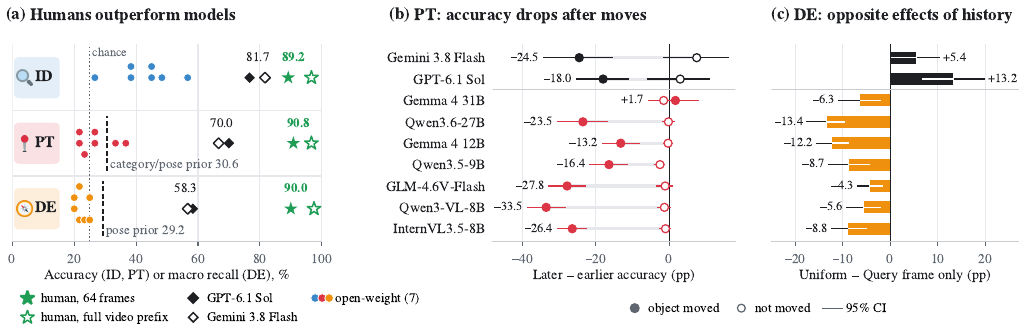}
\caption{\textbf{Human--model gaps and paired comparisons.}
(a) Humans and models answer the same 60 questions per task; humans view
either the same frames or the full video prefix with free seeking.
(b) Later minus earlier \taskPT{} accuracy for consecutive queries, with
and without a move.
(c) \taskDE{} macro recall with uniform input minus that with the query
frame alone, using the correct place image.
Models in (a,b) use generic event descriptions and 64 uniform frames.
Changes are in percentage points; error bars show 95\% confidence intervals.}
\label{fig:human-model-analysis}
\end{figure*}

{
We use 64 uniformly sampled frames as the standard input. We first compare
model and human performance and report three-task joint accuracy, then
use paired comparisons to examine evidence selection, tracking across
moves, and the effect of history on direction estimation.

\subsection{Overall Performance}
{
Under the standard input, the best proprietary scores with generic event
descriptions are 75.8\% on \taskID{}, 67.8\% on \taskPT{}, and 59.1\% on
\taskDE{} (Tab.~\ref{tab:main-results}). On the 60 shared questions per
task, humans score 89--91\% from the same input, exceeding the best
proprietary score by 7.5 points on \taskID{}, 20.8 on \taskPT{}, and 31.7
on \taskDE{} (Fig.~\ref{fig:human-model-analysis}(a)). On 298 objects
matched at the same query frame, the model receives the instance image
for \taskPT{} and the correct place image for \taskDE{}. All three
answers are correct for at most 38.9\% of objects with proprietary models
and 3.1\% with open-weight models, with chance = 1.6\%
(App. Fig.~\ref{fig:chain-accuracy}).
\par}

{
\noindent\textbf{The proprietary models gain more from video.}
With generic event descriptions, adding video raises their scores by 15--34 points
across the three tasks, compared with at most 11.4 points for the
open-weight models (Tab.~\ref{tab:main-results}).
\par}

\subsection{From Use to Place}
\label{sec:results-evidence}
{
\noindent\textbf{Denser sampling and retrieval fall short of key frames.}
With generic event descriptions, key frames raise \taskPT{} accuracy by 8--28
points across all models (Tab.~\ref{tab:main-results}), whereas replacing
the event description with the instance image under the standard input
changes it by only $-2.0$ to $+4.8$ points
(App. Tab.~\ref{tab:paired-comparisons-full}). Across \taskPT{} temporal
groups, 72\% of queries have no uniformly sampled frame within
2\,s of the put-down. Missing this window does
not fully explain the human--model gap: on the 43 human-study questions
with this window uncovered, humans score 87.2\% from the same input,
against 67.4\% for both proprietary models
(App.~\ref{app:coverage} and App. Tab.~\ref{tab:human-coverage}). For GPT-6.1 Sol, increasing
the uniform budget from 64 to 256 frames raises accuracy from 63.8\% to
78.7\%, closing about half the gap to 93.7\% with key frames. The same
increase adds at most 2.1 points for the four tested open-weight models
(Tab.~\ref{tab:evidence-selection}(a)).
\par}

}
\begin{table}[t]
\centering
\footnotesize
\setlength{\tabcolsep}{8pt}
\caption{\textbf{Frame budget and selection (accuracy, \%).}
\textbf{(a)} \taskPT{} with generic event descriptions; GPT-6.1 Sol uses queries from
temporal groups.
\textbf{(b)} Frame selection with Qwen3-VL-8B (Transformers) at a fixed
16-frame budget. Key frames are annotation-selected.
Full results: Tabs.~\ref{tab:frames} and~\ref{tab:evidence-selection-full}.}
\label{tab:evidence-selection}
\begin{tabular}{@{}l ccc@{}}
\toprule
\textbf{(a) Input frames} & 64 & 256 & Key \\
\midrule
Gemma 4 31B & 35.5 & 36.1 & 55.4 \\
Qwen3.6-27B & 38.6 & 40.2 & 59.8 \\
Qwen3.5-9B & 33.4 & 34.5 & 54.4 \\
GLM-4.6V-Flash & 35.7 & 37.8 & 56.9 \\
\cmidrule(lr){1-4}
GPT-6.1 Sol & 63.8 & 78.7 & 93.7 \\
\midrule
\textbf{(b) Frame selection} & \cellcolor{nodeI!13}$\nodeE\!\to\!\nodeI$ & \cellcolor{nodeP!13}$\nodeE\!\to\!\nodeP$ & \multicolumn{1}{>{\columncolor{nodeP!13}[\tabcolsep][0pt]}c@{}}{$\nodeI\!\to\!\nodeP$} \\
\midrule
Uniform & 40.4 & 34.1 & 36.8 \\
MEMO~\cite{li2026memo} & 42.4 & 33.7 & 34.3 \\
MEMO (cue) & 41.4 & 33.9 & 35.9 \\
CLIP retrieval & 42.1 & 35.4 & 35.2 \\
\cmidrule(lr){1-4}
Key frames & 57.3 & 51.6 & 56.6 \\
\bottomrule
\end{tabular}
\end{table}

{
{
With Qwen3-VL-8B and a fixed 16-frame budget,
MEMO~\cite{li2026memo} and CLIP~\cite{radford2021clip} retrieval stay within 2.5 points of uniform
sampling and 15--22 points below key frames on \taskID{} and \taskPT{}
(Tab.~\ref{tab:evidence-selection}(b)).

\noindent\textbf{Seeing the evidence is not enough.}
With key frames, open-weight models still miss 40--62\% of \taskPT{}
questions with generic event descriptions. On \taskID{}, key frames add
10--16 points for open-weight models but only 2--3 for proprietary models,
which still miss 21--23\% of questions. Even with key frames,
Qwen3.6-27B scores 56.1\% when all
four \taskID{} options share a fine category, compared with 72.5\% when
they share only a coarse category (App. Tab.~\ref{tab:q1-difficulty}).
\par}

\begin{table}[t]
\centering\footnotesize
\setlength{\tabcolsep}{2.5pt}
\caption{\textbf{Tracking across moves (\%).} \taskPT{} with generic event descriptions. U: Uniform; K: Key. \emph{Old/new}: post-move answers naming the old/new place; \emph{all 3}: all three queries correct in a group containing a move. \textbf{Bold}: significantly higher U old/new rate based on a paired 95\% CI. Full results: \mbox{Tab.~\ref{tab:after-move-full}.}}
\label{tab:after-move}

\begin{tabular*}{\columnwidth}{@{\extracolsep{\fill}}l cc c cc@{}}
\toprule
\cellcolor{nodeP!14}Model\;\emo{where}\,$\nodeE\!\to\!\nodeP$ & U: old & U: new & K: new & U: all 3 & K: all 3 \\
\midrule
Chance & 25.0 & 25.0 & 25.0 & 1.6 & 1.6 \\
\midrule
Gemma 4 31B & 30.8 & 33.2 & 55.2 & 2.9 & 22.4 \\
Qwen3.6-27B & \textbf{42.1} & 22.2 & 49.2 & 3.0 & 28.3 \\
Gemma 4 12B & \textbf{33.8} & 21.5 & 36.0 & 1.3 & 7.9 \\
Qwen3.5-9B & \textbf{39.5} & 22.5 & 42.7 & 1.8 & 18.8 \\
GLM-4.6V-Flash & \textbf{43.2} & 18.0 & 46.7 & 1.8 & 24.2 \\
Qwen3-VL-8B & \textbf{49.3} & 15.6 & 38.6 & 1.6 & 19.7 \\
InternVL3.5-8B & \textbf{39.7} & 15.5 & 32.3 & 0.6 & 14.7 \\
\midrule
Gemini 3.8 Flash & 37.0 & 46.5 & 89.5 & 23.5 & 70.0 \\
GPT-6.1 Sol & 28.0 & \textbf{54.5} & 93.0 & 28.0 & 86.0 \\
\bottomrule\end{tabular*}
\end{table}

\subsection{Tracking Across Moves}
{
\noindent\textbf{Tracking accuracy drops after a move.}
Under the standard input, \taskPT{} accuracy drops by 13--34 points for
eight of the nine models across a move, compared with changes of $-2.5$
to $+7.5$ points without a move (Fig.~\ref{fig:human-model-analysis}(b)).
Six of the seven open-weight models favor the old place over the new one
and achieve only 16--23\% post-move accuracy
(see Fig.~\ref{fig:qualitative-cases}(a)
for an example). Post-move accuracy is 46.5\%
for Gemini 3.8 Flash and 54.5\% for GPT-6.1 Sol
(Tab.~\ref{tab:after-move}).
\par}

\begin{figure*}[t]
\centering
\includegraphics[width=\textwidth]{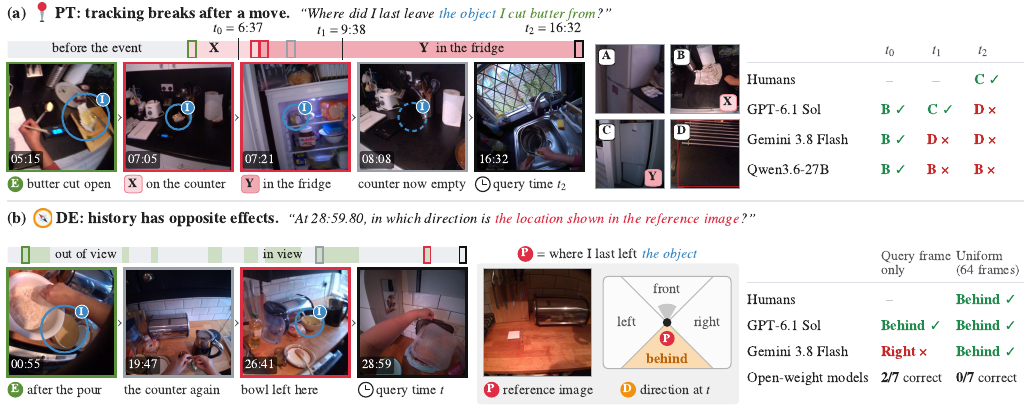}
\caption{\textbf{Qualitative examples.} Symbols follow
Fig.~\ref{fig:task-overview}. Strips show the 64
uniform input frames (in (a), those of the query at $t_2$); outlined cells
are the frames shown, and blue circles mark the target object (dashed: its
previous position).
(a)~The same question (wording lightly edited) is asked at $t_0$, $t_1$,
and $t_2$; between $t_0$ and $t_1$, the object moves from the counter
(X, option~B) to the fridge (Y, option~C). All models answer correctly at
$t_0$. After the
move, Qwen3.6-27B keeps choosing the old place, and both proprietary models
choose D, another counter, at $t_2$; humans choose C from the same 64 frames.
(b)~\taskDE{} with the correct place image, which shows where the bowl was
last left. Green cells mark frames with this place in view (from camera
poses). Adding history corrects Gemini 3.8 Flash while GPT-6.1 Sol
stays correct, and correct open-weight answers drop from two of seven to none.}
\label{fig:qualitative-cases}
\vspace{-8pt}
\end{figure*}

{
\noindent\textbf{Key frames improve tracking across the full sequence.}
On three-query groups containing a move, key frames raise complete-group
accuracy from 23.5\% to 70.0\% for Gemini 3.8 Flash and from 28.0\% to
86.0\% for GPT-6.1 Sol. Open-weight models improve from 0.6--3.0\% to
7.9--28.3\%, but most groups still contain an incorrect answer
(Tab.~\ref{tab:after-move}).
\par}

\subsection{From Place to Direction}
\label{sec:results-direction}
{
\noindent\textbf{Place and direction correctness are linked for proprietary models.}
We compare independently answered \taskPT{} and \taskDE{} questions for the
same object and query time, using generic event descriptions and the
standard input. After balancing the four correct directions, Gemini 3.8
Flash scores 53.5\% on \taskDE{} when \taskPT{} is correct, versus 37.6\%
when it is incorrect; the corresponding GPT-6.1 Sol scores are 65.4\% and
46.3\%. Even when \taskPT{} is correct, \taskDE{} scores for open-weight
models remain 21--30\%
(App. Tab.~\ref{tab:paired-comparisons-full}).
\par}

{
Under the standard input, replacing the event description with the place
image raises \taskDE{} macro recall by 9.7 points for Gemini 3.8 Flash and
13.8 for GPT-6.1 Sol, compared with at most 6.3 points for open-weight
models (App. Tab.~\ref{tab:paired-comparisons-full}).
\par}
{
\noindent\clubpenalty=10000
\textbf{Historical context has opposite effects when the place is given.}
Adding uniformly sampled history to the query frame raises \taskDE{}
macro recall by 5.4 points for Gemini 3.8 Flash and 13.2 for GPT-6.1 Sol,
but lowers it by 4.3--13.4 points for all seven open-weight models
(Fig.~\ref{fig:human-model-analysis}(c)). Unlike \taskPT{}, key frames
offer no consistent advantage over uniform sampling in this condition
(Tab.~\ref{tab:main-results}).
{
In Fig.~\ref{fig:qualitative-cases}(b), GPT-6.1 Sol correctly answers
\emph{behind} with either input, while adding history changes Gemini 3.8
Flash's answer from \emph{right} to \emph{behind} and reduces correct
open-weight answers from two of seven to none.}
\par}

{
\noindent\textbf{The gains and losses differ across directions.}
With the correct place image, adding history raises left and right recall
from 43--46\% to 62--78\%
for GPT-6.1 Sol, and from 19--26\% to 38--41\% for Gemini 3.8 Flash.
For six of the seven open-weight models, behind recall falls to 0--7\%
(App. Fig.~\ref{fig:de-direction-recall}).
\par}
}

\section{Discussion and Limitations}
\label{sec:limitations}
Isolated correct answers can coexist with unreliable tracking: models that
answer a single query correctly often keep the old place after a move or
fail on the same object in another task. Humans also stay accurate when the
put-down is not among the sampled frames, suggesting that models miss
indirect evidence that people use.

\noindent\textbf{Limitations.}
\benchmarkname{} covers kitchen activities in HD-EPIC with multiple-choice
questions, and the proprietary models are evaluated on fixed subsets;
extending it to other environments and open-ended answers would broaden
the evaluation.

\section{Conclusion}
\label{sec:conclusion}
{
We introduced \benchmarkname{}, a benchmark for interaction-grounded object
memory in egocentric video. Matched questions about the same object examine
the effects of references and video evidence, alongside correctness across
tasks and over time. Our evaluation reveals substantial human--model gaps,
strong gains from key frames on Place Tracking, and sharp accuracy drops
after object moves. With the correct place image, history improves
Direction Estimation for proprietary models but degrades it for
open-weight models. \benchmarkname{} supports evaluating progress toward
wearable assistants that reliably help users find specific objects they
used earlier.
}

{\small
\bibliographystyle{ieeenat_fullname}
\bibliography{references}
}

\ifdefined\MainTextOnly\else
  \clearpage
  \appendix
\begingroup
\maketitlesupplementary
\subsection*{Contents}
\makeatletter
\setcounter{tocdepth}{2}
\begingroup
\setlength{\parskip}{0pt}
\@starttoc{apx}
\endgroup
\makeatother

\let\appendixoriginaladdcontentsline\addcontentsline
\renewcommand{\addcontentsline}[3]{%
  \def\appendixentryfile{#1}%
  \def\appendixmainfile{toc}%
  \ifx\appendixentryfile\appendixmainfile
    \appendixoriginaladdcontentsline{apx}{#2}{#3}%
  \else
    \appendixoriginaladdcontentsline{#1}{#2}{#3}%
  \fi
}

\section{Scope of the Benchmark Comparison}
\label{app:benchmark-comparison}
Tabs.~\ref{tab:benchmark-comparison} and~\ref{tab:comparison-scale-human} compare how related
benchmarks specify targets, organize tasks, and evaluate corresponding answers.
We group related tasks across answer formats and base the comparison on the tasks and conditions
each benchmark reports. Partial coverage reflects limits on target types, input comparisons, or scoring.

\paragraph{Task organization.}
Benchmarks differ in how a question refers to its target and in what it asks about it.
VQ3D asks for the last-seen 3D location of an object specified by a crop~\cite{mai2023egoloc}.
HD-EPIC VQA uses boxes for object-location and movement questions and fixture names for clock-direction
questions~\cite{perrett2025hdepic}.
AMB connects object/place image queries to interaction histories~\cite{goletto2024amego}.
Some MyEgo questions ask which of several similar objects the wearer interacted with~\cite{xiao2026myego}.
Concurrent work Beyond3D studies out-of-sight
spatiotemporal reasoning on HD-EPIC using uniquely named targets~\cite{ma2026beyond3d}.
\benchmarkname{} matches identification questions about past use with place and direction
questions about the same object.

\paragraph{Matched evaluation across tasks and time.}
Several benchmarks revisit the same entity across questions or over time. EgoStream repeats queries
while the original answer remains valid, whereas UCS-Bench includes repeated queries with updated
answers~\cite{forte2026egostream,wang2026ucsbench}. VSTAT tests entity association and evolving
states within procedural videos; STORM-Bench combines state-change questions with query-time
answerability~\cite{yu2026vstat,zhong2026storm}.
For objects matched across all three tasks, \benchmarkname{} reports how often all three answers
are correct. For matched task pairs, it reports second-task accuracy separately for correct and incorrect first answers.
It also scores repeated \taskPT{} query pairs separately for cases with and without a change of resting place.

\paragraph{Diagnostic inputs.}
Diagnostic conditions differ in the information they add or remove. MyEgo supplies key evidence
frames, HD-EPIC substitutes narrations for video, and VSTAT supplies event transcripts for three
synthetic tasks~\cite{xiao2026myego,perrett2025hdepic,yu2026vstat}. Beyond3D tests temporal and
visibility cues while retaining name-based target references~\cite{ma2026beyond3d}. STORM-Bench tests
evidence use with text-only, shuffled-frame, and recent-history conditions~\cite{zhong2026storm}.
In addition to key-frame controls, \benchmarkname{} varies the target reference: it replaces the
event description with the correct instance or place image while keeping the video and
answer options fixed.

\begin{table*}[tp]
\centering
\footnotesize
\setlength{\tabcolsep}{2pt}
\renewcommand{\arraystretch}{1.1}
\DeclareRobustCommand{\hbY}{\tikz[baseline=-2.3pt]{\fill[black!85] (0,0) circle (2.5pt);}}
\DeclareRobustCommand{\hbP}{\tikz[baseline=-2.3pt]{\draw[black!85,line width=0.45pt] (0,0) circle (2.5pt);
  \fill[black!85] (0,2.5pt) arc (90:270:2.5pt) -- cycle;}}
\DeclareRobustCommand{\hbN}{\tikz[baseline=-2.3pt]{\draw[black!40,line width=0.45pt] (0,0) circle (2.5pt);}}
\newcommand{\no}{\textcolor{black!40}{---}}
\caption{\textbf{Detailed benchmark comparison.}
The task columns cover instance selection or association (\emo{which}), object location (\emo{where}),
and view-relative direction (\emo{way}). As in Tab.~\ref{tab:benchmark-comparison}, \hbY{} indicates full coverage,
\hbP{} partial coverage, and \hbN{} no coverage. In the instance column, a dash indicates a target given by a crop or box.
The last three columns
state each benchmark's related diagnostic designs and evaluations: control of the target reference, repeated queries
over time and their evaluation, and the design and evaluation of related tasks (cf.~Sec.~\ref{sec:counterparts}). Among
the compared benchmarks, only our proposed \benchmarkname{} benchmark covers all three task types for a target
specified by a use event.}
\label{tab:comparison-scale-human}
\begin{tabular*}{\textwidth}{@{\extracolsep{\fill}}l l@{\hspace{6pt}}c@{\hspace{6pt}}c@{\hspace{6pt}}c@{\hspace{10pt}}lll@{}}
\toprule
& \multicolumn{4}{c}{\cellcolor{black!6}Target specification and task coverage} & \multicolumn{3}{c}{\cellcolor{black!6}Diagnostic design and evaluation} \\
Benchmark & Target reference & \emo{which} & \emo{where} & \emo{way} & Target-reference control & Temporal evaluation & Cross-task evaluation \\
\midrule
Ego4D VQ3D~\cite{mai2023egoloc} & object crop & --- & \hbY & \hbY & \no & \no & \no \\
AMB~\cite{goletto2024amego} & object or place crop & \hbY & \hbY & \hbN & \no & \no & separate task scores \\
HD-EPIC VQA~\cite{perrett2025hdepic} & box or fixture name & --- & \hbY & \hbP & \no & \no & \no \\
MyEgo~\cite{xiao2026myego} & wearer-centred description & \hbY & \hbY & \hbN & \no & \no & \no \\
EgoStream~\cite{forte2026egostream} & text description & \hbN & \hbY & \hbN & \no & re-asked, answer unchanged & \no \\
VSTAT~\cite{yu2026vstat} & varies by task & \hbY & \hbY & \hbN & \no & \no & separate task scores \\
UCS-Bench~\cite{wang2026ucsbench} & text description & \hbN & \hbY & \hbY & \no & re-asked, answer updated & \no \\
Beyond3D~\cite{ma2026beyond3d} & unique object name & \hbN & \hbY & \hbY & \no & \no & shared object--time anchors \\
STORM-Bench~\cite{zhong2026storm} & text description & \hbP & \hbP & \hbN & \no & state-change questions & answer and answerability \\
\midrule
\textbf{\benchmarkname{}} & \textbf{use-event description} & \hbY & \hbY & \hbY & \textbf{description $\to$ image} & \textbf{paired move/no-move scores} & \textbf{joint and conditional scores} \\
\bottomrule
\end{tabular*}
\end{table*}

\section{Benchmark Construction and Statistics}
\label{app:construction}

\subsection{Use Events and Reference Images}
\label{app:identity-events}
\label{app:references}
\label{app:query-visibility}
\paragraph{Use-event extraction.}
Box~\ref{box:event-prompt} lists the output fields for candidate use events (Sec.~\ref{sec:construction}).
Fig.~\ref{fig:ledger-review} shows the page on which reviewers check object identities, placements and use
events for each recording.

\paragraph{Reference images.}
By default, we select an \taskID{} candidate crop from the same recording, outside all annotated use
intervals for that object. The correct candidate and the distractors follow the
same selection rule. Human review considers instance recognizability and whether the crop reveals which candidate was used.

For \taskPT{} and \taskDE{}, matched questions (App.~\ref{app:cross-task-matching}) use the same instance image
(Sec.~\ref{sec:target-specification}). The \taskDE{} place image is the photo of the correct place among the
\taskPT{} options. For \taskPT{}, we check place photos from the query's recording if they were taken while the target
rested at the pictured place. If a photo would reveal the answer, we select a different photo of the correct place
or choose a different place for a distractor.
\begin{figure*}[t]
\begin{promptbox}{Use-event output fields}
row\_id: anchor the ACTUAL narrated operation, not earlier pickup or later placement. Use a valid zero-based row ID from the input.

material\_surface: concise food/material/patient phrase. Resolve vague mixture references only when context supports it. Do not merge separately prepared mixtures or stock and transferred portions without evidence.

durable\_surface: concise descriptive phrase for the object used. Preserve local distinctions (e.g. salad bowl versus egg-and-cheese bowl). Do not invent physical IDs, visual appearance, or an object's identity across ambiguous mentions.

geometry: in / on / covered\_by / contact\_only. Use in for container cavities, on for support surfaces, covered\_by for a contacting wrapper, contact\_only for tools. A spoon holding a portion can support on/in; a cutting knife typically has contact\_only. Do not force every instrument to be a support vessel.

target\_role: instrument / source / destination\_in / destination\_on / vessel. Use instrument for the implement applying the operation; source for the vessel from which material is actually removed; destination\_in/on for the receiver; vessel for the working container or support during processing. Preserve these roles even if the same object serves another role later. A merely mentioned stock package is not a source event until withdrawal occurs.

action: short base verb (e.g. cut, stir, pour, scoop, scrape, fill, put, strain, wash, measure, wrap). Preserve meaning; do not rename an unsupported operation just to fit a parser.

support\_row\_ids: sorted unique original rows supporting the event and contextual referents, including row\_id. No irrelevant long ranges.
\end{promptbox}
\promptcaption{box:event-prompt}{Field definitions from the instruction used to extract candidate use events with
GPT-6 Astra. The narration of the complete recording is appended to the instruction.}
\end{figure*}

\subsection{Dataset Composition and Temporal Groups}
\label{app:dataset-statistics}
\label{app:q24-details}
The \taskID{}, \taskPT{} and \taskDE{} sets draw on 119, 115 and 109 of HD-EPIC's 156 recordings,
respectively, and each covers all nine kitchens. The targets are 1,448 objects from 9 coarse and 92 fine categories.
The most common coarse categories are containers (fine categories include bowl, bag, and jar)
and cooking utensils (spoon, knife, and spatula).
Fig.~\ref{fig:question-statistics} summarizes question composition and timing. The object was last put down
more than five minutes before the query in 34.1\% of \taskPT{} questions and 38.5\% of \taskDE{} questions.
\begin{figure*}[t]
\centering
\includegraphics[width=\textwidth]{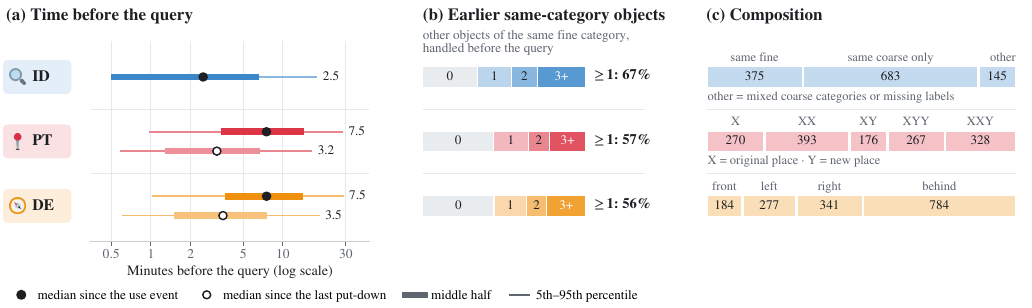}
\caption{\textbf{Query timing and benchmark composition.}
(a)~Time from the end of the use event (\textcolor{black}{$\bullet$}) or the last put-down (\textcolor{black}{$\circ$}) to the query.
(b)~Other objects in the target's fine category handled before the query.
(c)~Category agreement among \taskID{} options, \taskPT{} group structures, and \taskDE{} answer directions.
The 1,434 \taskPT{} groups span 2,880 distinct questions.}
\label{fig:question-statistics}
\end{figure*}

\subsection{Direction Geometry and Challenge Subset}
\label{app:q4}

A \taskDE{} label follows from the camera pose and the place geometry at the query frame.
The camera heading is the horizontal projection of the camera's optical axis at the query frame.
We represent the resting place by the footprint of its fixture in HD-EPIC's digital twin. The four directions are
$90^\circ$ horizontal sectors, with front centred on the camera heading. We retain a query only if the entire place
region lies within one sector, with an angular margin of at least $10^\circ$ from each boundary. We additionally
require the region to remain within that sector under a $5^\circ$ heading error and a 0.15\,m position error.

The challenge subset contains 484 of the 1,586 \taskDE{} queries, 121 per direction. It was selected so that
the camera-pose baseline described in App.~\ref{app:category-pose-priors} performs near chance on this subset.
Subset membership was fixed without using VLM scores.

\noindent\textbf{Release.} We will release the benchmark questions, reference images, and evaluation code.
The videos are available from HD-EPIC~\cite{perrett2025hdepic} under its license.\par

\section{Evaluation Protocol and Model Settings}
\label{app:evaluation}

\subsection{Task Prompts and Image Presentation}
\label{app:inputs}
\label{app:prompts}
Box~\ref{box:prompts} shows the order of text and images sent for each task. Box~\ref{box:prompts-de} gives the text
for the highlighted placeholders. After each option rotation, candidate and place images are relabelled A--D in presentation
order. Each \taskDE{} question
uses one of the four cyclic orders of its options, so that the correct letter is balanced across questions.
\begin{figure*}[t]
\tcbset{compact prompt/.style={top=2pt, bottom=2pt, before skip=2pt, after skip=2pt,
  before upper={\raggedright\frenchspacing\setlength{\baselineskip}{8.7pt}%
  \setlength{\parskip}{0.6pt}\setlength{\parindent}{0pt}}}}
\begin{promptbox}[compact prompt]{\emo{which}\enspace Instance Identification prompt}
Candidate A: \pph{image}\quad Candidate B: \pph{image}\quad Candidate C: \pph{image}\quad Candidate D: \pph{image}

\pph{video frames}

You are answering a question about a first-person kitchen recording.

The first 4 images are candidate reference images, labelled A, B, C, D in the order shown. A colored box marks the candidate object in each reference image.

After the candidate images, the remaining \pph{N} images are video frames in chronological order. Their timestamps in seconds are: \pph{timestamps}.

Question: \pph{question}

Identify which candidate object the question refers to.

Output exactly one uppercase letter: A, B, C, or D.
\end{promptbox}
\begin{promptbox}[compact prompt]{\emo{where}\enspace Place Tracking prompt}
The following \pph{N} images are chronological video frames. Their timestamps in seconds are: \pph{timestamps}.

\pph{video frames}

\pphc{reference label}{phRef} \pph{image}\ponly{This line is included only when the target reference is an instance image.}

Location A: \pph{image}\quad Location B: \pph{image}\quad Location C: \pph{image}\quad Location D: \pph{image}

\pphc{frame statement}{phFrame}

Use only the video up to the stated time. Choose the last place where the target was visibly put down and left resting, not a place it merely passed through while being carried. The four place images identify locations; they are not a chronological sequence. Answer with A, B, C, or D only. Displayed times are rounded; the provided video cutoffs are exact.

Question: \pph{question}

Output exactly one uppercase letter: A, B, C, or D.
\end{promptbox}
\begin{promptbox}[compact prompt]{\emo{way}\enspace Direction Estimation prompt}
The following \pph{N} images are chronological video frames. Their timestamps in seconds are: \pph{timestamps}.

\pph{video frames}

\pphc{reference label}{phRef} \pph{image}\ponly{This line is included only when the target reference is an instance or place image.}

\pphc{frame statement}{phFrame}

\pphc{place-image sentences}{phPlace} Directions are relative to the RGB camera's facing direction projected onto the horizontal plane at the exact cutoff. Use only the video prefix through that cutoff. The question refers to the resting place. Displayed times are rounded; video cutoffs are exact. Answer with A, B, C, or D only.

Question: \pph{question}

A. \pphc{direction}{phDir}\\
B. \pphc{direction}{phDir}\\
C. \pphc{direction}{phDir}\\
D. \pphc{direction}{phDir}

Output exactly one uppercase letter: A, B, C, or D.
\end{promptbox}
\promptcaption{box:prompts}{\textbf{Prompt templates for \taskID{}, \taskPT{}, and \taskDE{}.}
Angle brackets mark placeholders. The highlighted placeholders match the headings in Box~\ref{box:prompts-de}.
Italic notes indicate when a line is included.}
\smallskip
\begin{promptbox}[compact prompt]{Placeholder text}
\pkeyc{\texttt{\pph{frame statement}}}{phFrame}\enspace{\rmfamily\itshape \taskPT{} and \taskDE{}}\\
\pkey{No video}\enspace No video frames are supplied.\\
\pkey{Ends at the query frame}\enspace \pph{N} chronological video frames through the exact cutoff are supplied.\\
\pkey{\taskPT{} frames end before the query}\enspace \pph{N} chronological video frames from before the cutoff are supplied.

\pkeyc{\texttt{\pph{reference label}}}{phRef}\\
\pkey{Instance image (\taskPT{} and \taskDE{})}\\
Target-object reference image (a separate reference, not a chronological video frame):\\
\pkey{Place image (\taskDE{})}\\
Target-place reference image (a separate reference, not a chronological video frame):

\pkeyc{\texttt{\pph{place-image sentences}}}{phPlace}\enspace{\rmfamily\itshape \taskDE{} with a place image}\\
The reference image identifies the target place and is not part of the chronological video sequence. Report the direction of that place as a whole.

\pkeyc{\texttt{\pph{direction}}}{phDir}\enspace{\rmfamily\itshape Insert the direction labels in each question's option order.}\\
In front, To the left, Behind, To the right
\end{promptbox}
\promptcaption{box:prompts-de}{\textbf{Placeholder text for Box~\ref{box:prompts}.}
For inputs without video, \taskPT{} and \taskDE{} omit the timestamp header and frame images and use the
\emph{No video} frame statement.}
\end{figure*}

\subsection{Video Sampling and Input Preparation}
\label{app:video-sampling}
The uniform and key inputs of Sec.~\ref{sec:eval-protocol} select frames as follows.
For \taskID{} with query frame $T$, \emph{unif.} uses
$\operatorname{round}(iT/63)$ for $i=0,\ldots,63$.
For event start/end times $s,e$ and frame rate $f$, \emph{key} uses
$L=\max(0,\operatorname{round}((s-4)f))$ and
$H=\min(T,\operatorname{round}((e+4)f))$, then selects
$L+\operatorname{round}(i(H-L)/31)$ for $i=0,\ldots,31$.
With uniform sampling, \taskPT{} and \taskDE{} use 64 frames spaced uniformly from the first frame to the query frame. Their
\emph{key} input takes 16 frames over the referring event $\pm$4\,s and 16 over the last put-down $\pm$4\,s, both
clipped to the video prefix; a frame shared by the two windows appears once, so the list can be shorter than 32.
The \taskDE{} key input also includes the query frame as its last frame.

\newpage
\subsection{Model Settings and Answer Extraction}
\label{app:model-settings}
\begin{table*}[t]
\centering\small
\caption{\textbf{Evaluated models.} \emph{Reasoning}: the setting used, or --- when
the model has no reasoning mode.}
\label{tab:q1-models}
\begin{tabular}{@{}llll@{}}
\toprule
Model & Identifier & Revision & Reasoning \\
\midrule
Gemma 4 31B & {\texttt{google/gemma-4-31b-it}} & {\texttt{842da3794eaa}} & off \\
Qwen3.6-27B & {\texttt{Qwen/Qwen3.6-27B}} & {\texttt{8f33b98937c6}} & off \\
Gemma 4 12B & {\texttt{google/gemma-4-12b-it}} & {\texttt{43c9d014b231}} & off \\
Qwen3.5-9B & {\texttt{Qwen/Qwen3.5-9B}} & {\texttt{c20223623576}} & off \\
GLM-4.6V-Flash & {\texttt{zai-org/GLM-4.6V-Flash}} & {\texttt{411bb4d77144}} & off \\
Qwen3-VL-8B & {\texttt{Qwen/Qwen3-VL-8B-Instruct}} & {\texttt{0c351dd01ed8}} & --- \\
InternVL3.5-8B & {\texttt{OpenGVLab/InternVL3\_5-8B-HF}} & {\texttt{741a7d030204}} & --- \\
\midrule
GPT-6.1 Sol & {\texttt{gpt-6.1-sol}} & API & low \\
Gemini 3.8 Flash & {\texttt{gemini-3.8-flash}} & API & low \\
\bottomrule
\end{tabular}
\end{table*}

\noindent\textbf{Models and inference settings.}
Tab.~\ref{tab:q1-models} lists the evaluated models. In the main evaluation, the open-weight models run under
vLLM 0.32.0 with BF16. GPT-6.1 Sol~\cite{openai2026gpt61sol} uses image detail \emph{high}, and
Gemini~3.8 Flash media resolution \emph{low} and temperature 0. Both receive the
same prompts, frames and reference images as the open-weight models.

\noindent\textbf{Answer extraction.}
For open-weight models, we select the highest-scoring available A--D token at the first answer position.
For proprietary models, we extract the final choice from the response.

\newpage
\subsection{Annotation-Based Priors}
\label{app:category-pose-priors}
The annotation-based baselines in Tab.~\ref{tab:main-results} use category and camera-pose priors
computed from privileged annotations, without video pixels. These priors audit correlations in the question
distribution. They exclude the target recording and use statistics from other recordings of the same kitchen.
We split credit equally among choices tied for the highest score.

For \taskPT{}, category-based scores use annotated placement frequencies,
with fine-to-coarse category back-off. Pose-based scores vote over the
15 nearest queries by camera position and heading. We divide each place's vote count by 15, add its category score,
and select the highest-scoring of the four candidate places. On all 2,880 questions, the combined prior obtains
35.7\% accuracy (95\% CI: 33.1--38.3).

For \taskDE{}, the 15-neighbor prior uses device XY position and RGB-camera
heading at the exact query frame. Its distance is XY separation in meters
plus wrapped heading difference in degrees divided by 60; neighbors vote
for direction. It obtains 62.0\% macro recall on 1,586 queries (95\% CI:
56.8--66.7).
The \taskDE{} prior uses measured camera poses and performs near chance on the challenge subset
(App.~\ref{app:q4}) by construction.

For the frame-selection baselines (MEMO and CLIP), see App.~\ref{app:frame-budgets}.

\section{Metrics and Matched Comparisons}
\label{app:metrics}

\subsection{Question Matching and Analysis Populations}
\label{app:pairing}
\label{app:cross-task-matching}
For pairwise cross-task comparisons, questions are matched by recording, object instance,
referring event, query time, and target-reference condition.

\paragraph{Matched inputs.}
Reference comparisons retain the same video frames and answer options for both target references.
Matched \taskID{}--\taskPT{} questions use identical uniform frame lists; key frames follow the task-specific
sampling rules in App.~\ref{app:video-sampling}.

\paragraph{Place Tracking counterparts.}
Each \taskDE{} question is paired with a \taskPT{} question at the same query time.
When that time is absent from the main \taskPT{} set,
the counterpart is constructed only for cross-task analysis and does not enter
the main \taskPT{} scores. Questions are answered independently, so these
comparisons describe associations between answers.

\subsection{Scoring, Paired Metrics, and Uncertainty}
\label{app:paired-comparisons}
\paragraph{Task scores and option orders.}
We report accuracy for \taskID{} and \taskPT{}, and macro recall over the four directions for \taskDE{}.
In the main evaluation, \taskID{} and \taskPT{} scores average correctness within each question
over the evaluated option orders.
Event descriptions use the generic wording unless noted (App.~\ref{app:results-by-reference}).

\paragraph{Paired metrics.}
For two matched answers $A\to B$, $\Delta$ is the score of $B$ minus that of $A$, in percentage points.
\emph{Joint} is the share with both answers correct; \emph{Kept} and \emph{Recovered} are the rates of correct
$B$ answers when $A$ is correct and incorrect, respectively. In cross-task comparisons, $A$ and $B$ are the
earlier and later tasks in the chain. Three-task joint accuracy requires all three answers for the same matched
object to be correct, using an event description for \taskID{}, an instance image for \taskPT{}, and the correct
place image for \taskDE{}.
Independent uniform guessing gives probability $0.25^m$ for $m$ answers all correct.

For temporal pairs, $A$ and $B$ are the earlier and later queries. Conditional later-query accuracy is the
accuracy of $B$ among pairs with a correct $A$. Repetition is the share with the same predicted place or
direction at both queries; the old-answer rate is the share of later predictions naming the earlier correct
answer on changed-answer pairs. Complete-group accuracy requires every query in a temporal group to be correct.

\paragraph{Aggregation and direction balancing.}
We evaluate joint correctness within each matched unit before aggregation.
For joint and conditional rates in \taskPT{} reference comparisons, we pair distinct option orders where available
and otherwise use the recorded order.
For temporal comparisons, we compute pair- or group-level rates
within each option order and then average across orders. Three-task joint accuracy gives each object equal weight.

For \taskDE{}, we average the scores of accepted wordings or reference photos within each question and
target-reference condition. For pairwise comparisons involving \taskDE{} in Tab.~\ref{tab:paired-comparisons-full}, we give
the four correct directions equal weight before computing $\Delta$ and the joint and conditional rates.

\paragraph{Uncertainty.}
We draw 2,000 bootstrap samples of recordings, keeping all observations from each recording together.
For each statistic, we use the 2.5th and 97.5th percentiles of the bootstrap estimates as the 95\% confidence limits.
In the supplementary tables, gray marks scores whose intervals include the corresponding chance level and
differences whose intervals include zero.

\section{Human Study}
\label{app:human-diagnostics}
\label{app:human-protocol}
\label{app:human-coverage}

Four participants not involved in benchmark construction answered a shared set of 60 questions per task.
In one condition, they viewed the same uniformly sampled frames as the models. In the other, they
could freely seek through the full video prefix. Different participants answered the same question in the two
conditions.

Within each input condition, we average the correctness of the final human answers to each question.
For \taskID{} and \taskPT{}, we average these scores over questions. For \taskDE{}, we average within each direction
and then across the four directions. Tab.~\ref{tab:human-matched} compares humans and models on the same questions,
with generic event descriptions.
Humans score 89.2--90.8\% across the three tasks with the sampled frames,
and 96.7--97.5\% with the full video prefix.

\begin{table}[t]
\centering\footnotesize
\setlength{\tabcolsep}{3pt}
\caption{\textbf{Human and model scores on identical questions (\%).} Each task uses 60 questions with event descriptions.
The sampled frames are identical for humans and models. We average human answer correctness within each question.
\taskDE{} reports four-direction macro recall.}
\label{tab:human-matched}
\begin{tabular*}{\columnwidth}{@{\extracolsep{\fill}}l ccc@{}}
\toprule
Participant / model & \taskID{} & \taskPT{} & \taskDE{} \\
\midrule
Humans, sampled frames & 89.2 & 90.8 & 90.0 \\
Humans, full video & 96.7 & 96.7 & 97.5 \\
\midrule
GPT-6.1 Sol & 76.7 & 70.0 & 58.3 \\
Gemini 3.8 Flash & 81.7 & 66.7 & 56.7 \\
\midrule
Gemma 4 31B & 45.0 & 33.3 & 25.0 \\
Qwen3.6-27B & 48.3 & 36.7 & 21.7 \\
Gemma 4 12B & 45.0 & 21.7 & 20.0 \\
Qwen3.5-9B & 56.7 & 26.7 & 21.7 \\
GLM-4.6V-Flash & 38.3 & 23.3 & 23.3 \\
Qwen3-VL-8B & 38.3 & 26.7 & 20.0 \\
InternVL3.5-8B & 26.7 & 21.7 & 25.0 \\
\bottomrule
\end{tabular*}
\end{table}

Tab.~\ref{tab:human-coverage} examines how humans and models perform when uniform sampling misses the use
event or last put-down. A question is covered if at least one sampled frame falls within the use event (\taskID{}) or within
2\,s of the last put-down (\taskPT{} and \taskDE{}). For \taskDE{}, we use the same put-down time as the key-frame input.
On the 43 uncovered \taskPT{} questions, humans score 87.2\%, compared with 67.4\% for both
proprietary models on the same input.

\begin{table}[t]
\centering\footnotesize
\setlength{\tabcolsep}{3pt}
\caption{\textbf{Human-study scores by sampling coverage (\%).} All answers use the same sampled frames and event descriptions.
A question is covered if at least one sampled frame falls within the use event (\taskID{}) or within 2\,s of the last put-down
(\taskPT{} and \taskDE{}). Scores average questions; \taskDE{} additionally balances directions within each group.}
\label{tab:human-coverage}
\begin{tabular*}{\columnwidth}{@{\extracolsep{\fill}}l c c ccc@{}}
\toprule
Task & Covered & $n$ & Human & GPT & Gemini \\
\midrule
ID & yes & 30 & 90.0 & 80.0 & 83.3 \\
ID & no & 30 & 88.3 & 73.3 & 80.0 \\
\midrule
PT & yes & 17 & 100.0 & 76.5 & 64.7 \\
PT & no & 43 & 87.2 & 67.4 & 67.4 \\
\midrule
DE & yes & 13 & 93.8 & 77.1 & 68.8 \\
DE & no & 47 & 89.4 & 53.4 & 53.4 \\
\bottomrule
\end{tabular*}
\end{table}

\section{Additional Results}
\label{app:additional-results}

\newcommand{\appendixinlinefloat}[2]{%
  \begingroup
  \renewenvironment{#1}[1][]{\captionsetup{type=#1}}{\par}%
  \renewenvironment{#1*}[1][]{\captionsetup{type=#1}}{\par}%
  \input{#2}%
  \endgroup
}
\newcommand{\appendixtablepair}[2]{%
  \noindent
  \begin{minipage}[t]{\dimexpr(\linewidth-\columnsep)/2\relax}
    \vspace{0pt}%
  \begingroup
  \renewenvironment{table}[1][]{\captionsetup{type=table}}{\par}%
  \renewenvironment{table*}[1][]{\captionsetup{type=table}}{\par}%
  \input{#1}%
  \endgroup

  \end{minipage}\hfill
  \begin{minipage}[t]{\dimexpr(\linewidth-\columnsep)/2\relax}
    \vspace{0pt}%
  \begingroup
  \renewenvironment{table}[1][]{\captionsetup{type=table}}{\par}%
  \renewenvironment{table*}[1][]{\captionsetup{type=table}}{\par}%
  \input{#2}%
  \endgroup

  \end{minipage}\par
}

\subsection{Reference and Cross-Task Comparisons}
\label{app:results-by-reference}
\label{app:q1-results}
We first examine sensitivity to how the target is named.
Tab.~\ref{tab:results-by-reference} extends the generic event-description results in
Tab.~\ref{tab:main-results} with coarse- and fine-category wordings.
For the seven open-weight models, replacing generic wording with a coarse or fine category
changes \taskPT{} accuracy by $-1.3$ to $+7.6$ percentage points across input conditions.
For these models with uniform frames, none of the three wordings yields a 95\% interval entirely above
chance (25\%) for \taskDE{} macro recall.

\begin{table*}[t]
\centering
\footnotesize
\setlength{\tabcolsep}{3pt}
\newcommand{\ch}[1]{\textcolor{black!42}{#1}}
\caption{\textbf{Results for every reference (\%).}
Rows are grouped by model. \emph{generic}, \emph{coarse} and \emph{fine} are
the three wordings of the event description; \emph{instance} and
\emph{place} are the instance image and the place image. \emo{which}: \taskID{};
\emo{where}: \taskPT{}; \emo{way}: \taskDE{}; \emo{text}: text;
\mbox{\emo{image}: image}. Inputs and metrics are those
of Tab.~\ref{tab:main-results}, whose event-description columns are the
\emph{generic} rows here. Brackets show 95\% confidence intervals for accuracy (\taskID{} and \taskPT{})
or macro recall (\taskDE{}). \emph{view}: the current query frame alone (App.~\ref{app:de-current-only}).
\textemdash: not run.}
\label{tab:results-by-reference}
\begin{tabular*}{\textwidth}{@{\extracolsep{\fill}}l ccc @{\hspace{1.5em}} l cccc@{}}
\toprule
\multicolumn{4}{@{}l}{\emo{which}\,\textcolor{nodeI}{Instance} and \emo{where}\,\textcolor{nodeP}{Place}} & \multicolumn{5}{l}{\emo{way}\,\textcolor{nodeD}{Direction}} \\
\cmidrule(r){1-4}\cmidrule(l){5-9}
Reference & none & unif. & key & Reference & none & unif. & key & view \\
\midrule
\multicolumn{9}{@{}l}{\emph{Gemma 4 31B}} \\
\emo{which}\,\emo{text}\ generic & 43.6\,{\scriptsize[40.7,\,46.5]} & 48.3\,{\scriptsize[45.7,\,51.2]} & 61.4\,{\scriptsize[58.2,\,64.8]} & \emo{way}\,\emo{text}\ generic & \ch{23.7\,{\scriptsize[22.0,\,25.6]}} & \ch{26.1\,{\scriptsize[24.2,\,28.1]}} & \ch{27.3\,{\scriptsize[24.9,\,29.6]}} & 32.9\,{\scriptsize[29.9,\,35.7]} \\
\emo{where}\,\emo{text}\ generic & 29.3\,{\scriptsize[27.6,\,31.2]} & 35.1\,{\scriptsize[32.9,\,37.4]} & 55.2\,{\scriptsize[52.9,\,57.8]} & \emo{way}\,\emo{text}\ coarse & 23.0\,{\scriptsize[21.2,\,24.7]} & \ch{26.3\,{\scriptsize[24.5,\,28.3]}} & \textemdash & 31.7\,{\scriptsize[28.7,\,34.6]} \\
\emo{where}\,\emo{text}\ coarse & 29.3\,{\scriptsize[27.7,\,31.0]} & 34.9\,{\scriptsize[32.6,\,37.1]} & 56.0\,{\scriptsize[53.7,\,58.5]} & \emo{way}\,\emo{text}\ fine & \ch{25.1\,{\scriptsize[23.3,\,27.2]}} & \ch{26.8\,{\scriptsize[24.9,\,28.7]}} & \textemdash & 32.6\,{\scriptsize[30.0,\,34.9]} \\
\emo{where}\,\emo{text}\ fine & 31.2\,{\scriptsize[29.1,\,33.4]} & 38.2\,{\scriptsize[36.0,\,40.4]} & 57.3\,{\scriptsize[55.1,\,59.7]} & \emo{way}\,\emo{image}\ instance & \ch{23.5\,{\scriptsize[21.2,\,26.3]}} & \ch{24.3\,{\scriptsize[22.4,\,26.5]}} & \ch{25.3\,{\scriptsize[23.1,\,27.5]}} & 31.9\,{\scriptsize[29.1,\,34.5]} \\
\emo{where}\,\emo{image}\ instance & 33.6\,{\scriptsize[31.8,\,35.5]} & 38.2\,{\scriptsize[36.2,\,40.4]} & 58.6\,{\scriptsize[56.7,\,60.7]} & \emo{way}\,\emo{image}\ place & \ch{23.3\,{\scriptsize[20.9,\,25.9]}} & 30.2\,{\scriptsize[27.5,\,33.3]} & \ch{27.6\,{\scriptsize[25.0,\,30.2]}} & 36.5\,{\scriptsize[33.0,\,39.9]} \\
\addlinespace[2pt]
\multicolumn{9}{@{}l}{\emph{Qwen3.6-27B}} \\
\emo{which}\,\emo{text}\ generic & 43.3\,{\scriptsize[40.5,\,46.2]} & 53.6\,{\scriptsize[50.6,\,56.6]} & 67.2\,{\scriptsize[64.4,\,70.2]} & \emo{way}\,\emo{text}\ generic & \ch{25.6\,{\scriptsize[23.7,\,27.3]}} & \ch{22.7\,{\scriptsize[20.2,\,25.4]}} & \ch{26.7\,{\scriptsize[24.0,\,29.6]}} & 27.7\,{\scriptsize[25.1,\,30.2]} \\
\emo{where}\,\emo{text}\ generic & 29.0\,{\scriptsize[27.3,\,30.8]} & 38.8\,{\scriptsize[36.5,\,41.1]} & 59.7\,{\scriptsize[57.1,\,62.5]} & \emo{way}\,\emo{text}\ coarse & \ch{25.9\,{\scriptsize[23.7,\,27.9]}} & \ch{23.7\,{\scriptsize[20.8,\,26.8]}} & \textemdash & 30.0\,{\scriptsize[26.9,\,33.0]} \\
\emo{where}\,\emo{text}\ coarse & 29.1\,{\scriptsize[27.5,\,30.8]} & 38.6\,{\scriptsize[36.2,\,41.1]} & 60.7\,{\scriptsize[58.3,\,63.5]} & \emo{way}\,\emo{text}\ fine & 27.4\,{\scriptsize[25.5,\,29.2]} & \ch{24.7\,{\scriptsize[21.9,\,27.6]}} & \textemdash & 29.5\,{\scriptsize[26.2,\,32.6]} \\
\emo{where}\,\emo{text}\ fine & 30.7\,{\scriptsize[28.9,\,32.5]} & 40.5\,{\scriptsize[38.2,\,42.8]} & 64.1\,{\scriptsize[61.7,\,66.6]} & \emo{way}\,\emo{image}\ instance & \ch{25.1\,{\scriptsize[22.7,\,27.2]}} & \ch{23.7\,{\scriptsize[20.9,\,26.6]}} & \ch{24.7\,{\scriptsize[22.0,\,27.3]}} & \ch{26.8\,{\scriptsize[24.0,\,29.6]}} \\
\emo{where}\,\emo{image}\ instance & 32.9\,{\scriptsize[31.4,\,34.5]} & 41.9\,{\scriptsize[39.7,\,44.2]} & 66.0\,{\scriptsize[63.3,\,68.7]} & \emo{way}\,\emo{image}\ place & \ch{24.2\,{\scriptsize[22.0,\,26.4]}} & 29.1\,{\scriptsize[27.1,\,31.2]} & 27.7\,{\scriptsize[25.2,\,30.3]} & 42.5\,{\scriptsize[39.0,\,46.1]} \\
\addlinespace[2pt]
\multicolumn{9}{@{}l}{\emph{Gemma 4 12B}} \\
\emo{which}\,\emo{text}\ generic & 36.2\,{\scriptsize[33.6,\,38.9]} & 37.4\,{\scriptsize[34.9,\,39.8]} & 47.3\,{\scriptsize[44.5,\,50.2]} & \emo{way}\,\emo{text}\ generic & \ch{27.3\,{\scriptsize[25.0,\,29.5]}} & \ch{23.9\,{\scriptsize[22.0,\,25.8]}} & \ch{24.5\,{\scriptsize[22.9,\,26.2]}} & \ch{26.4\,{\scriptsize[23.9,\,28.8]}} \\
\emo{where}\,\emo{text}\ generic & 27.5\,{\scriptsize[25.9,\,29.2]} & 29.6\,{\scriptsize[27.5,\,31.6]} & 37.9\,{\scriptsize[35.7,\,40.0]} & \emo{way}\,\emo{text}\ coarse & \ch{25.9\,{\scriptsize[24.0,\,27.9]}} & \ch{25.2\,{\scriptsize[23.3,\,27.1]}} & \textemdash & \ch{26.9\,{\scriptsize[24.4,\,29.2]}} \\
\emo{where}\,\emo{text}\ coarse & 27.8\,{\scriptsize[26.1,\,29.7]} & 30.2\,{\scriptsize[28.1,\,32.2]} & 39.7\,{\scriptsize[37.3,\,42.0]} & \emo{way}\,\emo{text}\ fine & \ch{26.1\,{\scriptsize[24.1,\,28.1]}} & 23.1\,{\scriptsize[21.2,\,24.8]} & \textemdash & \ch{26.3\,{\scriptsize[23.6,\,29.0]}} \\
\emo{where}\,\emo{text}\ fine & 29.6\,{\scriptsize[27.9,\,31.4]} & 32.5\,{\scriptsize[30.5,\,34.6]} & 42.1\,{\scriptsize[40.0,\,44.1]} & \emo{way}\,\emo{image}\ instance & \ch{24.8\,{\scriptsize[22.8,\,26.5]}} & \ch{25.0\,{\scriptsize[23.0,\,27.2]}} & \ch{24.1\,{\scriptsize[22.0,\,26.2]}} & \ch{25.7\,{\scriptsize[23.5,\,27.8]}} \\
\emo{where}\,\emo{image}\ instance & 32.5\,{\scriptsize[30.6,\,34.6]} & 30.5\,{\scriptsize[28.4,\,32.6]} & 40.4\,{\scriptsize[38.0,\,42.8]} & \emo{way}\,\emo{image}\ place & \ch{25.3\,{\scriptsize[22.3,\,28.0]}} & \ch{24.3\,{\scriptsize[22.3,\,26.4]}} & \ch{25.4\,{\scriptsize[23.2,\,27.7]}} & 36.4\,{\scriptsize[33.8,\,39.2]} \\
\addlinespace[2pt]
\multicolumn{9}{@{}l}{\emph{Qwen3.5-9B}} \\
\emo{which}\,\emo{text}\ generic & 36.5\,{\scriptsize[34.1,\,39.0]} & 47.9\,{\scriptsize[45.4,\,50.5]} & 58.8\,{\scriptsize[55.9,\,61.9]} & \emo{way}\,\emo{text}\ generic & \ch{24.2\,{\scriptsize[22.0,\,26.5]}} & \ch{25.9\,{\scriptsize[23.8,\,28.2]}} & \ch{26.7\,{\scriptsize[24.8,\,28.7]}} & \ch{24.8\,{\scriptsize[22.1,\,27.7]}} \\
\emo{where}\,\emo{text}\ generic & \ch{26.2\,{\scriptsize[24.6,\,27.9]}} & 33.3\,{\scriptsize[31.4,\,35.3]} & 54.2\,{\scriptsize[51.7,\,56.8]} & \emo{way}\,\emo{text}\ coarse & \ch{23.3\,{\scriptsize[21.0,\,25.7]}} & \ch{25.5\,{\scriptsize[23.1,\,27.8]}} & \textemdash & \ch{26.2\,{\scriptsize[23.3,\,29.1]}} \\
\emo{where}\,\emo{text}\ coarse & 27.0\,{\scriptsize[25.2,\,29.0]} & 33.5\,{\scriptsize[31.6,\,35.6]} & 54.7\,{\scriptsize[52.3,\,57.2]} & \emo{way}\,\emo{text}\ fine & \ch{23.7\,{\scriptsize[22.1,\,25.5]}} & \ch{26.2\,{\scriptsize[23.8,\,28.8]}} & \textemdash & \ch{26.7\,{\scriptsize[24.2,\,29.3]}} \\
\emo{where}\,\emo{text}\ fine & 28.7\,{\scriptsize[26.6,\,30.9]} & 37.0\,{\scriptsize[35.1,\,39.0]} & 57.7\,{\scriptsize[55.6,\,59.8]} & \emo{way}\,\emo{image}\ instance & \ch{23.5\,{\scriptsize[21.7,\,25.2]}} & \ch{25.7\,{\scriptsize[23.7,\,27.8]}} & \ch{25.7\,{\scriptsize[23.7,\,27.9]}} & \ch{23.6\,{\scriptsize[21.6,\,25.8]}} \\
\emo{where}\,\emo{image}\ instance & 31.9\,{\scriptsize[30.4,\,33.6]} & 35.5\,{\scriptsize[33.4,\,37.6]} & 55.4\,{\scriptsize[52.6,\,58.1]} & \emo{way}\,\emo{image}\ place & \ch{24.7\,{\scriptsize[21.7,\,27.8]}} & \ch{24.7\,{\scriptsize[22.0,\,27.9]}} & \ch{27.0\,{\scriptsize[24.4,\,29.8]}} & 33.4\,{\scriptsize[30.2,\,36.8]} \\
\addlinespace[2pt]
\multicolumn{9}{@{}l}{\emph{GLM-4.6V-Flash}} \\
\emo{which}\,\emo{text}\ generic & 35.0\,{\scriptsize[32.3,\,37.6]} & 37.0\,{\scriptsize[34.4,\,39.5]} & 49.3\,{\scriptsize[46.4,\,52.4]} & \emo{way}\,\emo{text}\ generic & \ch{24.6\,{\scriptsize[22.5,\,26.5]}} & \ch{26.2\,{\scriptsize[24.4,\,28.1]}} & \ch{24.7\,{\scriptsize[22.3,\,27.0]}} & \ch{24.9\,{\scriptsize[22.8,\,27.0]}} \\
\emo{where}\,\emo{text}\ generic & 26.5\,{\scriptsize[25.1,\,28.1]} & 35.3\,{\scriptsize[33.2,\,37.6]} & 57.0\,{\scriptsize[54.9,\,59.4]} & \emo{way}\,\emo{text}\ coarse & \ch{24.2\,{\scriptsize[22.1,\,26.2]}} & \ch{24.7\,{\scriptsize[23.0,\,26.5]}} & \textemdash & \ch{25.3\,{\scriptsize[23.1,\,27.5]}} \\
\emo{where}\,\emo{text}\ coarse & \ch{26.5\,{\scriptsize[25.0,\,28.1]}} & 35.3\,{\scriptsize[33.3,\,37.6]} & 57.2\,{\scriptsize[55.0,\,59.5]} & \emo{way}\,\emo{text}\ fine & \ch{24.5\,{\scriptsize[22.3,\,26.7]}} & \ch{24.8\,{\scriptsize[22.7,\,27.0]}} & \textemdash & \ch{23.9\,{\scriptsize[22.0,\,25.7]}} \\
\emo{where}\,\emo{text}\ fine & 29.0\,{\scriptsize[27.3,\,30.8]} & 37.2\,{\scriptsize[35.0,\,39.6]} & 59.4\,{\scriptsize[57.5,\,61.6]} & \emo{way}\,\emo{image}\ instance & \ch{25.2\,{\scriptsize[23.1,\,27.5]}} & \ch{25.3\,{\scriptsize[22.8,\,27.8]}} & \ch{24.8\,{\scriptsize[22.5,\,27.0]}} & \ch{26.0\,{\scriptsize[23.9,\,28.2]}} \\
\emo{where}\,\emo{image}\ instance & 29.7\,{\scriptsize[28.7,\,30.6]} & 37.3\,{\scriptsize[35.2,\,39.6]} & 58.6\,{\scriptsize[56.4,\,61.1]} & \emo{way}\,\emo{image}\ place & \ch{23.5\,{\scriptsize[21.1,\,25.8]}} & \ch{26.1\,{\scriptsize[24.0,\,28.3]}} & \ch{26.1\,{\scriptsize[23.5,\,28.7]}} & 30.4\,{\scriptsize[27.9,\,32.7]} \\
\addlinespace[2pt]
\multicolumn{9}{@{}l}{\emph{Qwen3-VL-8B}} \\
\emo{which}\,\emo{text}\ generic & 37.5\,{\scriptsize[34.7,\,40.2]} & 41.4\,{\scriptsize[38.9,\,44.1]} & 56.9\,{\scriptsize[54.0,\,60.2]} & \emo{way}\,\emo{text}\ generic & \ch{25.6\,{\scriptsize[23.8,\,27.3]}} & 23.0\,{\scriptsize[21.0,\,24.9]} & \ch{24.7\,{\scriptsize[23.0,\,26.6]}} & \ch{26.4\,{\scriptsize[24.0,\,28.6]}} \\
\emo{where}\,\emo{text}\ generic & 28.0\,{\scriptsize[26.1,\,30.1]} & 34.9\,{\scriptsize[32.6,\,37.2]} & 53.2\,{\scriptsize[50.0,\,56.2]} & \emo{way}\,\emo{text}\ coarse & \ch{26.8\,{\scriptsize[25.0,\,28.5]}} & \ch{23.9\,{\scriptsize[21.7,\,26.1]}} & \textemdash & \ch{26.4\,{\scriptsize[24.0,\,28.7]}} \\
\emo{where}\,\emo{text}\ coarse & 26.7\,{\scriptsize[25.1,\,28.4]} & 34.7\,{\scriptsize[32.5,\,37.1]} & 55.0\,{\scriptsize[52.0,\,57.9]} & \emo{way}\,\emo{text}\ fine & \ch{26.2\,{\scriptsize[24.4,\,28.0]}} & \ch{23.9\,{\scriptsize[21.4,\,26.3]}} & \textemdash & \ch{25.8\,{\scriptsize[23.5,\,28.2]}} \\
\emo{where}\,\emo{text}\ fine & 30.9\,{\scriptsize[28.7,\,33.2]} & 39.0\,{\scriptsize[36.7,\,41.5]} & 60.8\,{\scriptsize[57.9,\,63.6]} & \emo{way}\,\emo{image}\ instance & \ch{24.6\,{\scriptsize[22.4,\,27.0]}} & \ch{24.0\,{\scriptsize[21.6,\,26.3]}} & \ch{23.5\,{\scriptsize[21.2,\,26.1]}} & \ch{25.9\,{\scriptsize[23.4,\,28.3]}} \\
\emo{where}\,\emo{image}\ instance & 31.1\,{\scriptsize[29.4,\,33.0]} & 37.5\,{\scriptsize[35.2,\,40.0]} & 58.6\,{\scriptsize[55.7,\,61.6]} & \emo{way}\,\emo{image}\ place & \ch{22.3\,{\scriptsize[19.3,\,25.1]}} & \ch{24.9\,{\scriptsize[22.4,\,27.5]}} & \ch{24.6\,{\scriptsize[21.9,\,27.3]}} & 30.5\,{\scriptsize[27.7,\,33.5]} \\
\addlinespace[2pt]
\multicolumn{9}{@{}l}{\emph{InternVL3.5-8B}} \\
\emo{which}\,\emo{text}\ generic & 30.9\,{\scriptsize[28.6,\,33.4]} & 28.4\,{\scriptsize[26.3,\,30.5]} & 38.1\,{\scriptsize[35.9,\,40.3]} & \emo{way}\,\emo{text}\ generic & \ch{23.8\,{\scriptsize[21.1,\,26.6]}} & \ch{23.8\,{\scriptsize[21.6,\,26.1]}} & \ch{24.4\,{\scriptsize[22.5,\,26.1]}} & \ch{23.6\,{\scriptsize[20.6,\,26.6]}} \\
\emo{where}\,\emo{text}\ generic & \ch{26.7\,{\scriptsize[25.0,\,28.6]}} & 30.5\,{\scriptsize[28.8,\,32.4]} & 49.3\,{\scriptsize[46.7,\,52.0]} & \emo{way}\,\emo{text}\ coarse & \ch{24.3\,{\scriptsize[21.9,\,26.8]}} & \ch{22.5\,{\scriptsize[20.2,\,25.0]}} & \textemdash & \ch{25.8\,{\scriptsize[23.0,\,28.6]}} \\
\emo{where}\,\emo{text}\ coarse & \ch{26.5\,{\scriptsize[25.0,\,28.2]}} & 30.6\,{\scriptsize[28.9,\,32.4]} & 50.6\,{\scriptsize[48.0,\,53.3]} & \emo{way}\,\emo{text}\ fine & \ch{25.5\,{\scriptsize[23.1,\,27.8]}} & \ch{23.4\,{\scriptsize[21.0,\,25.8]}} & \textemdash & \ch{24.2\,{\scriptsize[21.5,\,27.1]}} \\
\emo{where}\,\emo{text}\ fine & 28.8\,{\scriptsize[26.7,\,30.8]} & 32.8\,{\scriptsize[31.0,\,34.7]} & 52.9\,{\scriptsize[50.2,\,55.6]} & \emo{way}\,\emo{image}\ instance & \ch{24.2\,{\scriptsize[21.7,\,26.8]}} & \ch{24.7\,{\scriptsize[22.2,\,27.0]}} & \ch{22.7\,{\scriptsize[20.5,\,25.2]}} & \ch{24.7\,{\scriptsize[22.0,\,27.7]}} \\
\emo{where}\,\emo{image}\ instance & 29.2\,{\scriptsize[27.6,\,30.9]} & 28.6\,{\scriptsize[26.8,\,30.4]} & 48.9\,{\scriptsize[46.7,\,51.2]} & \emo{way}\,\emo{image}\ place & \ch{27.4\,{\scriptsize[24.7,\,30.0]}} & \ch{22.8\,{\scriptsize[20.4,\,25.3]}} & \ch{25.7\,{\scriptsize[23.0,\,28.3]}} & 31.6\,{\scriptsize[28.4,\,34.8]} \\
\addlinespace[2pt]
\multicolumn{9}{@{}l}{\emph{Gemini 3.8 Flash}} \\
\emo{which}\,\emo{text}\ generic & 61.0\,{\scriptsize[57.0,\,65.1]} & 75.8\,{\scriptsize[72.1,\,79.6]} & 78.7\,{\scriptsize[75.6,\,82.2]} & \emo{way}\,\emo{text}\ generic & \ch{25.2\,{\scriptsize[22.7,\,27.7]}} & 48.3\,{\scriptsize[43.0,\,54.2]} & 55.0\,{\scriptsize[50.6,\,59.9]} & 35.2\,{\scriptsize[31.6,\,38.9]} \\
\emo{where}\,\emo{text}\ generic & 37.3\,{\scriptsize[33.3,\,41.3]} & 65.2\,{\scriptsize[60.5,\,70.2]} & 88.0\,{\scriptsize[85.1,\,90.8]} & \emo{way}\,\emo{text}\ coarse & \textemdash & \textemdash & \textemdash & \textemdash \\
\emo{where}\,\emo{text}\ coarse & \textemdash & \textemdash & \textemdash & \emo{way}\,\emo{text}\ fine & \textemdash & \textemdash & \textemdash & \textemdash \\
\emo{where}\,\emo{text}\ fine & \textemdash & \textemdash & \textemdash & \emo{way}\,\emo{image}\ instance & \ch{25.0\,{\scriptsize[22.6,\,27.3]}} & 49.4\,{\scriptsize[44.7,\,54.4]} & 55.6\,{\scriptsize[50.8,\,61.1]} & 34.9\,{\scriptsize[30.9,\,38.8]} \\
\emo{where}\,\emo{image}\ instance & 40.7\,{\scriptsize[36.5,\,45.0]} & 65.7\,{\scriptsize[61.3,\,70.3]} & 89.5\,{\scriptsize[86.7,\,92.0]} & \emo{way}\,\emo{image}\ place & 22.7\,{\scriptsize[20.6,\,24.9]} & 58.1\,{\scriptsize[52.8,\,63.7]} & 59.7\,{\scriptsize[54.9,\,64.7]} & 52.7\,{\scriptsize[49.0,\,57.0]} \\
\addlinespace[2pt]
\multicolumn{9}{@{}l}{\emph{GPT-6.1 Sol}} \\
\emo{which}\,\emo{text}\ generic & 55.3\,{\scriptsize[51.1,\,59.8]} & 75.0\,{\scriptsize[71.6,\,78.6]} & 77.2\,{\scriptsize[73.1,\,81.6]} & \emo{way}\,\emo{text}\ generic & \ch{25.4\,{\scriptsize[21.3,\,29.5]}} & 59.1\,{\scriptsize[53.7,\,64.8]} & 67.9\,{\scriptsize[63.2,\,72.6]} & 31.7\,{\scriptsize[26.8,\,36.3]} \\
\emo{where}\,\emo{text}\ generic & 35.0\,{\scriptsize[31.0,\,39.0]} & 67.8\,{\scriptsize[63.5,\,72.1]} & 95.3\,{\scriptsize[93.2,\,97.3]} & \emo{way}\,\emo{text}\ coarse & \textemdash & \textemdash & \textemdash & \textemdash \\
\emo{where}\,\emo{text}\ coarse & \textemdash & \textemdash & \textemdash & \emo{way}\,\emo{text}\ fine & \textemdash & \textemdash & \textemdash & \textemdash \\
\emo{where}\,\emo{text}\ fine & \textemdash & \textemdash & \textemdash & \emo{way}\,\emo{image}\ instance & \ch{26.9\,{\scriptsize[24.1,\,29.7]}} & 56.0\,{\scriptsize[50.6,\,61.2]} & 68.0\,{\scriptsize[64.1,\,72.0]} & 32.6\,{\scriptsize[27.6,\,37.5]} \\
\emo{where}\,\emo{image}\ instance & 33.8\,{\scriptsize[29.3,\,38.8]} & 72.7\,{\scriptsize[68.1,\,77.3]} & 95.7\,{\scriptsize[93.9,\,97.2]} & \emo{way}\,\emo{image}\ place & \ch{24.8\,{\scriptsize[21.8,\,27.4]}} & 72.9\,{\scriptsize[67.5,\,78.2]} & 69.4\,{\scriptsize[65.2,\,73.9]} & 59.7\,{\scriptsize[54.9,\,64.5]} \\
\bottomrule
\end{tabular*}
\end{table*}

\paragraph{Instance category competition.}
With uniform frames, every model scores lower when all four options share a fine category
than when they share only a coarse category (Tab.~\ref{tab:q1-difficulty}). This gap persists
with key frames for every model.

\begin{table*}[t]
\centering\small
\setlength{\tabcolsep}{4pt}
\caption{\textbf{\taskID{} category strata (accuracy, \%).}
Frame conditions follow Tab.~\ref{tab:main-results}. Same fine requires all four options to share a
fine category; same coarse only requires coarse agreement without complete
fine agreement. Other includes galleries with mixed coarse categories or missing
category labels.}
\label{tab:q1-difficulty}
\begin{tabular}{lrrr@{\hspace{12pt}}rrr@{\hspace{12pt}}rrr}
\toprule
& \multicolumn{3}{c}{Same fine}
& \multicolumn{3}{c}{Same coarse only}
& \multicolumn{3}{c}{Other} \\
\cmidrule(lr){2-4}\cmidrule(lr){5-7}\cmidrule(lr){8-10}
Model & none & unif. & key & none & unif. & key & none & unif. & key \\
\midrule
Qwen3.6-27B & 30.8 & 40.3 & 56.1 & 48.8 & 59.3 & 72.5 & 50.3 & 61.4 & 71.0 \\
Gemma 4 31B & 33.2 & 35.5 & 48.5 & 48.6 & 53.8 & 66.8 & 46.9 & 55.9 & 69.3 \\
Qwen3.5-9B & 30.8 & 37.2 & 48.0 & 39.2 & 52.5 & 64.3 & 39.0 & 53.8 & 60.7 \\
Qwen3-VL-8B & 30.9 & 32.0 & 49.1 & 40.8 & 46.2 & 61.3 & 39.0 & 43.4 & 56.6 \\
Gemma 4 12B & 29.2 & 30.3 & 39.7 & 39.8 & 40.5 & 51.3 & 37.2 & 41.0 & 48.3 \\
GLM-4.6V-Flash & 29.6 & 29.9 & 42.5 & 37.6 & 40.0 & 52.9 & 36.6 & 41.4 & 49.3 \\
InternVL3.5-8B & 28.0 & 25.7 & 31.9 & 32.4 & 29.7 & 41.5 & 31.7 & 29.0 & 37.9 \\
\midrule
Gemini 3.8 Flash & 54.0 & 67.9 & 71.5 & 64.9 & 82.1 & 84.1 & 61.1 & 79.5 & 87.5 \\
GPT-6.1 Sol & 43.9 & 68.3 & 69.5 & 61.1 & 79.5 & 82.1 & 58.3 & 85.2 & 86.4 \\
\bottomrule
\end{tabular}
\end{table*}

\paragraph{\taskPT{} recovery with an instance image.}
We test whether supplying the instance image recovers \taskPT{} errors made with the event description.
With uniform frames, the recovery rate with an instance image is 20--26\% across the seven
open-weight models. None of the 95\% confidence intervals for recovery lies entirely above the 25\% chance rate
(Tabs.~\ref{tab:paired-reference-crosstask} and~\ref{tab:paired-comparisons-full}).

\paragraph{Cross-task comparison.}
We next examine how correctness is related across independently answered tasks for the same object.
For the seven open-weight models, Tab.~\ref{tab:paired-reference-crosstask} reports results on matched
\taskID{}--\taskPT{} question pairs with generic event descriptions. Joint accuracy is 11--26\% with uniform
frames and 18--43\% with key frames. For every model and both inputs, it is within about 2 percentage points
of the product of the two task accuracies, indicating a weak association between \taskID{} and \taskPT{}
correctness on these pairs.

For \taskPT{}--\taskDE{}, Tab.~\ref{tab:paired-comparisons-full} reports joint and conditional rates.
With generic event descriptions and uniform frames, \taskDE{} scores are higher on
\taskPT{}-correct pairs than on \taskPT{}-incorrect pairs, by 15.9 percentage points for Gemini 3.8 Flash
and 19.1 for GPT-6.1 Sol. For the open-weight models, they remain 21--30\% when the \taskPT{} answer is correct.

\begin{table*}[t]
\centering
\footnotesize
\setlength{\tabcolsep}{3pt}
\newcommand{\ch}[1]{\textcolor{black!42}{#1}}
\caption{\textbf{Reference and cross-task comparisons (\%).}
\emph{Kept} and \emph{Recovered} report \taskPT{} accuracy with the instance image for questions answered
correctly or incorrectly with the event description, respectively. \emph{Both} is the share of matched
\taskID{}--\taskPT{} pairs with two correct answers.
With uniform frames, \emph{Image gain} is the change in \taskPT{} accuracy from description to image, grouped by
\taskID{} correctness.
For image gain, \emph{right} and \emph{wrong} group objects whose \taskID{} answers are all correct or all incorrect,
respectively.}
\label{tab:paired-reference-crosstask}
\begin{tabular*}{\textwidth}{@{\extracolsep{\fill}}l cccc cccccc cc@{}}
\toprule
& \multicolumn{4}{c}{Reference comparison} & \multicolumn{8}{c}{Cross-task comparison} \\
\cmidrule(lr){2-5}\cmidrule(l){6-13}
& \multicolumn{2}{c}{kept} & \multicolumn{2}{c}{recovered} & \multicolumn{3}{c}{unif.} & \multicolumn{3}{c}{key} & \multicolumn{2}{c}{image gain} \\
\cmidrule(lr){2-3}\cmidrule(lr){4-5}\cmidrule(lr){6-8}\cmidrule(lr){9-11}\cmidrule(l){12-13}
Model & unif. & key & unif. & key & \taskID{} & \taskPT{} & both & \taskID{} & \taskPT{} & both & \taskID{} right & \taskID{} wrong \\
\midrule
Chance & 25.0 & 25.0 & 25.0 & 25.0 & 25.0 & 25.0 & 6.25 & 25.0 & 25.0 & 6.25 & 0.0 & 0.0 \\
\midrule
Gemma 4 31B & 61.0 & 78.2 & 25.9 & 34.5 & 47.1 & 37.0 & 18.4 & 60.3 & 57.8 & 36.1 & $+5.7$ & \ch{$+3.6$} \\
Qwen3.6-27B & 71.7 & 85.9 & 23.0 & 36.6 & 52.5 & 45.1 & 25.7 & 66.9 & 63.1 & 43.2 & \ch{$-0.5$} & $+4.5$ \\
Gemma 4 12B & 49.1 & 61.9 & 22.6 & 27.3 & 36.5 & 31.5 & 11.8 & 47.6 & 38.1 & 18.3 & \ch{$-2.1$} & \ch{$-3.2$} \\
Qwen3.5-9B & 58.0 & 76.0 & 24.2 & 31.0 & 47.0 & 36.4 & 18.1 & 59.1 & 59.2 & 36.2 & \ch{$+3.6$} & \ch{$-0.4$} \\
GLM-4.6V-Flash & 68.8 & 80.5 & 20.1 & 29.5 & 36.7 & 40.8 & 15.4 & 49.8 & 61.5 & 31.2 & $+6.1$ & \ch{$+1.1$} \\
Qwen3-VL-8B & 67.7 & 80.2 & 21.4 & 34.1 & 40.4 & 41.4 & 17.1 & 57.9 & 59.0 & 36.2 & \ch{$+2.9$} & \ch{$+2.9$} \\
InternVL3.5-8B & 42.1 & 70.4 & 22.6 & 28.1 & 28.2 & 34.9 & 10.7 & 38.5 & 54.0 & 21.6 & $-7.7$ & $-2.9$ \\
\midrule
Gemini 3.8 Flash & 87.0 & 95.1 & 25.8 & 48.6 & 75.6 & 71.1 & 55.4 & 80.4 & 86.9 & 69.3 & \ch{$+0.6$} & \ch{$-8.1$} \\
GPT-6.1 Sol & 93.1 & 98.6 & 29.5 & 35.7 & 75.1 & 68.3 & 53.9 & 79.1 & 95.4 & 76.5 & \ch{$-3.4$} & \ch{$+6.6$} \\
\bottomrule
\end{tabular*}
\end{table*}

\begin{table*}[t]
\centering
\footnotesize
\setlength{\tabcolsep}{3pt}
\newcommand{\ch}[1]{\textcolor{black!42}{#1}}
\caption{\textbf{Reference and cross-task comparisons with uniform frames (\%).}
For a paired comparison $A\to B$, $\Delta$ is the score of $B$ minus that of $A$ in percentage points.
\emph{Joint} is the share with both answers correct. \emph{Kept} and \emph{Rec.} give the score of $B$ when $A$ is correct
or incorrect, respectively. See App.~\ref{app:metrics} for question matching and \taskDE{} direction weighting.}
\label{tab:paired-comparisons-full}
\begin{tabular*}{\textwidth}{@{\extracolsep{\fill}}l cccc cccc ccc ccc@{}}
\toprule
& \multicolumn{8}{c}{Reference comparison} & \multicolumn{6}{c}{Cross-task comparison} \\
\cmidrule(lr){2-9}\cmidrule(l){10-15}
& \multicolumn{4}{c}{\emo{where}\,\taskPT{}: description $\to$ instance image} & \multicolumn{4}{c}{\emo{way}\,\taskDE{}: description $\to$ place image}
& \multicolumn{3}{c}{\taskID{} $\to$ \taskPT{}} & \multicolumn{3}{c}{\taskPT{} $\to$ \taskDE{}} \\
\cmidrule(lr){2-5}\cmidrule(lr){6-9}\cmidrule(lr){10-12}\cmidrule(l){13-15}
Model & $\Delta$ & Joint & Kept & Rec. & $\Delta$ & Joint & Kept & Rec. & Joint & Kept & Rec. & Joint & Kept & Rec. \\
\midrule
Chance & 0.0 & 6.3 & 25.0 & 25.0 & 0.0 & 6.3 & 25.0 & 25.0 & 6.3 & 25.0 & 25.0 & 6.3 & 25.0 & 25.0 \\
\midrule
Gemma 4 31B & $+3.1$ & 21.4 & 61.0 & \ch{25.9} & $+4.1$ & 15.2 & 58.3 & 20.3 & 18.4 & 39.1 & 35.1 & 9.0 & \ch{26.0} & \ch{26.2} \\
Qwen3.6-27B & $+3.1$ & 27.8 & 71.7 & 23.0 & $+6.3$ & 11.3 & 49.9 & \ch{22.9} & 25.7 & 48.9 & 40.9 & 8.3 & 21.3 & \ch{23.6} \\
Gemma 4 12B & \ch{$+0.9$} & 14.5 & 49.1 & 22.6 & \ch{$+0.4$} & 9.0 & 37.6 & 20.1 & 11.8 & 32.2 & 31.1 & \ch{6.5} & \ch{24.0} & \ch{23.9} \\
Qwen3.5-9B & $+2.2$ & 19.3 & 58.0 & \ch{24.2} & \ch{$-1.2$} & 13.6 & 52.5 & 15.0 & 18.1 & 38.5 & 34.5 & 10.4 & \ch{29.5} & \ch{24.0} \\
GLM-4.6V-Flash & $+2.0$ & 24.3 & 68.8 & 20.1 & \ch{$-0.1$} & 13.9 & 52.8 & 16.6 & 15.4 & 41.9 & 40.2 & 9.4 & \ch{27.1} & \ch{25.8} \\
Qwen3-VL-8B & $+2.6$ & 23.6 & 67.7 & 21.4 & \ch{$+1.9$} & 11.4 & 49.5 & 17.6 & 17.1 & 42.4 & 40.8 & 8.2 & \ch{25.0} & 22.0 \\
InternVL3.5-8B & $-2.0$ & 12.8 & 42.1 & 22.6 & \ch{$-1.0$} & 11.3 & 47.4 & 15.1 & 10.7 & 37.8 & 33.8 & \ch{7.7} & \ch{25.7} & \ch{23.0} \\
\midrule
Gemini 3.8 Flash & \ch{$+0.5$} & 56.7 & 87.0 & \ch{25.8} & $+9.7$ & 39.0 & 80.8 & 36.8 & 55.4 & 73.3 & 64.3 & 36.2 & 53.5 & 37.6 \\
GPT-6.1 Sol & $+4.8$ & 63.2 & 93.1 & \ch{29.5} & $+13.8$ & 53.3 & 90.2 & 48.0 & 53.9 & 71.8 & 58.0 & 43.7 & 65.4 & 46.3 \\
\bottomrule
\end{tabular*}
\end{table*}

\paragraph{Three-task joint accuracy.}
\label{app:three-task-joint}
We provide the correct instance image for \taskPT{} and the correct place image for \taskDE{}.
On 298 objects matched at the same query frame, we measure how often all three independently answered
questions are correct (Fig.~\ref{fig:chain-accuracy}).
Even with these references, joint accuracy among the models shown is at most 38.9\% for proprietary models
and 3.1\% for open-weight models with uniform frames. With key frames for all three tasks, the
corresponding maxima are 52.3\% and 7.0\%.

\subsection{Evidence Selection and Sampling Coverage}
\label{app:frame-budgets}
\paragraph{Frame budgets.}
We compare 64, 128 and 256 uniformly sampled frames on matched question sets for four
open-weight models, with fixed target references and option orders (Tab.~\ref{tab:frames}).

For \taskPT{} with generic event descriptions, these models gain at most 2.1 percentage points from
64 to 256 frames. On the \taskPT{} temporal-group subset, the same increase raises GPT-6.1 Sol accuracy
from 63.8\% to 78.7\%.

\begin{table*}[t]
\appendixtablepair{tables/frames}{tables/evidence_selection_full}
\end{table*}

\paragraph{Fixed-budget frame selection.}
\label{app:evidence-selection-full}
We run Qwen3-VL-8B with Hugging Face Transformers and compare frame-selection methods with a
16-frame budget (Tab.~\ref{tab:evidence-selection}(b)).

Uniform sampling and retrieval use a common pool sampled at one frame per second from the video prefix.
Uniform sampling selects evenly from this pool. MEMO~\cite{li2026memo} uses the full question to retrieve up to
three historical chunks and samples up to eight frames each from the retrieved history and the current chunk.
MEMO (cue) uses the same selection rule, with the timestamp removed from text queries or the supplied reference
image used as the query. CLIP~\cite{radford2021clip} retrieval keeps the last eight frames and selects up to eight
earlier frames most similar to the full question. The key-frame control uses annotation-selected frames and
retains the query frame for \taskDE{}.

Tab.~\ref{tab:evidence-selection-full} reports results on the full task sets, including no-video controls
and all three \taskDE{} references. In this 16-frame comparison with Qwen3-VL-8B, MEMO and CLIP retrieval
scores on \taskID{} and \taskPT{} differ from uniform sampling by at most 2.5 percentage points and are
15--22 points below annotation-selected key frames.

\paragraph{Sampling coverage.}
\label{app:coverage}
With the standard uniform input, 39.8\% of \taskID{} questions have a sampled frame within the use event,
and 27.9\% of the \taskPT{} query rows in temporal groups have one within 2\,s of the decisive put-down
(Tab.~\ref{tab:coverage}).
Across the seven open-weight models and the reported reference conditions, covered queries are answered
correctly more often, by 1.5--10.4 percentage points. The 95\% interval of the difference excludes zero
for five models on \taskID{}, five on \taskPT{} with event descriptions, and six on \taskPT{} with instance images.
On the human-study subset, Tab.~\ref{tab:human-coverage} compares human and proprietary-model scores
on covered and uncovered questions.

\begin{table*}[t]
\centering
\footnotesize
\setlength{\tabcolsep}{3pt}
\newcommand{\ch}[1]{\textcolor{black!42}{#1}}
\caption{\textbf{Accuracy by sampling coverage (\%).}
The \emph{covered} column includes questions with at least one of the 64 uniformly sampled frames within the
annotated use event (\taskID{}) or within 2\,s of the put-down that determines the answer (\taskPT{}).
\taskPT{} uses queries from temporal groups. Differences are covered minus uncovered accuracy in percentage points,
with 95\% confidence intervals in brackets.}
\label{tab:coverage}
\begin{tabular*}{\textwidth}{@{\extracolsep{\fill}}l ccc ccc ccc@{}}
\toprule
& \multicolumn{3}{c}{\cellcolor{nodeI!14}\emo{which}\,$\nodeE\!\to\!\nodeI$} & \multicolumn{3}{c}{\cellcolor{nodeP!14}\emo{where}\,$\nodeE\!\to\!\nodeP$} & \multicolumn{3}{c}{\cellcolor{nodeP!14}\emo{where}\,$\nodeI\!\to\!\nodeP$} \\
Model & covered & not & difference & covered & not & difference & covered & not & difference \\
\midrule
Gemma 4 31B & 53.7 & 44.8 & {$+8.8$\,{\scriptsize[3.7,\,14.1]}} & 35.8 & 34.4 & \ch{$+1.5$\,{\scriptsize[-2.2,\,5.2]}} & 43.3 & 34.7 & {$+8.6$\,{\scriptsize[5.2,\,12.2]}} \\
Qwen3.6-27B & 58.2 & 50.6 & {$+7.7$\,{\scriptsize[3.0,\,12.6]}} & 42.7 & 35.6 & {$+7.1$\,{\scriptsize[2.8,\,11.2]}} & 46.2 & 38.1 & {$+8.2$\,{\scriptsize[3.7,\,12.5]}} \\
Gemma 4 12B & 40.2 & 35.5 & {$+4.7$\,{\scriptsize[0.6,\,8.9]}} & 30.1 & 28.3 & \ch{$+1.8$\,{\scriptsize[-1.3,\,4.9]}} & 31.0 & 29.3 & \ch{$+1.8$\,{\scriptsize[-1.2,\,5.0]}} \\
Qwen3.5-9B & 52.6 & 44.8 & {$+7.9$\,{\scriptsize[2.7,\,12.8]}} & 36.7 & 30.9 & {$+5.8$\,{\scriptsize[2.5,\,9.2]}} & 39.3 & 32.5 & {$+6.9$\,{\scriptsize[2.8,\,10.8]}} \\
GLM-4.6V-Flash & 41.1 & 34.3 & {$+6.9$\,{\scriptsize[2.4,\,11.4]}} & 39.1 & 32.1 & {$+7.0$\,{\scriptsize[2.7,\,11.2]}} & 42.7 & 32.9 & {$+9.9$\,{\scriptsize[5.3,\,14.3]}} \\
Qwen3-VL-8B & 44.1 & 39.7 & \ch{$+4.3$\,{\scriptsize[-0.9,\,9.5]}} & 39.1 & 31.5 & {$+7.6$\,{\scriptsize[3.3,\,11.5]}} & 43.6 & 33.1 & {$+10.4$\,{\scriptsize[5.6,\,14.6]}} \\
InternVL3.5-8B & 30.1 & 27.3 & \ch{$+2.8$\,{\scriptsize[-1.2,\,6.9]}} & 34.6 & 27.4 & {$+7.3$\,{\scriptsize[3.9,\,10.5]}} & 32.1 & 26.2 & {$+6.0$\,{\scriptsize[3.0,\,8.8]}} \\
\bottomrule
\end{tabular*}
\end{table*}

\subsection{Tracking Across Moves}
\label{app:tracking-results}
\begin{table*}[t]
\centering
\footnotesize
\setlength{\tabcolsep}{3pt}
\newcommand{\ch}[1]{\textcolor{black!42}{#1}}
\caption{\textbf{\taskPT{} by group structure (\%), event description.}
Q1--Q3 report accuracy at each query in time order. \emph{All} is the share of groups answered entirely correctly.
{\setlength{\fboxsep}{1pt}\colorbox{nodeP!14}{Pink headers}} mark queries asked after the object has moved (\qtl{1} in the group label).
\textemdash: not run.}
\label{tab:tracking-by-structure}
\begin{tabular*}{\textwidth}{@{\extracolsep{\fill}}l c ccc ccc cccc cccc}
\toprule
& \multicolumn{1}{c}{\qtl{0} (270)} & \multicolumn{3}{c}{\qtl{0,0} (393)} & \multicolumn{3}{c}{\qtl{0,1} (176)}
& \multicolumn{4}{c}{\qtl{0,1,1} (267)} & \multicolumn{4}{c}{\qtl{0,0,1} (328)} \\
\cmidrule(lr){2-2}\cmidrule(lr){3-5}\cmidrule(lr){6-8}\cmidrule(lr){9-12}\cmidrule(l){13-16}
Model & Q1 & Q1 & Q2 & \emph{All} & Q1 & \cellcolor{nodeP!14}Q2 & \emph{All}
& Q1 & \cellcolor{nodeP!14}Q2 & \cellcolor{nodeP!14}Q3 & \emph{All} & Q1 & Q2 & \cellcolor{nodeP!14}Q3 & \emph{All} \\
\midrule
Chance & 25.0 & 25.0 & 25.0 & 6.3 & 25.0 & 25.0 & 6.3 & 25.0 & 25.0 & 25.0 & 1.6 & 25.0 & 25.0 & 25.0 & 1.6 \\
\midrule
\multicolumn{16}{@{}>{\columncolor{black!5}[0pt][0pt]}l@{}}{\rule{0pt}{2.1ex}\textbf{Uniform frames}} \\
Gemini 3.8 Flash & \multicolumn{7}{c}{\textemdash} & 73.8 & 45.2 & 56.0 & 23.8 & 63.8 & 69.0 & 47.4 & 23.3 \\
GPT-6.1 Sol & \multicolumn{7}{c}{\textemdash} & 75.0 & 53.6 & 58.3 & 29.8 & 69.0 & 70.7 & 55.2 & 26.7 \\
\specialrule{.25pt}{1pt}{1pt}
Gemma 4 31B & 43.6 & 41.9 & 38.7 & 30.9 & 36.8 & \ch{28.7} & \ch{5.3} & 33.1 & 32.5 & 32.0 & \ch{2.7} & \ch{27.7} & \ch{27.4} & 36.2 & 3.1 \\
Qwen3.6-27B & 54.0 & 44.7 & 43.7 & 37.0 & 54.3 & 18.2 & \ch{4.8} & 48.7 & \ch{20.9} & \ch{21.6} & \ch{2.9} & 38.6 & 38.6 & \ch{25.4} & 3.0 \\
Gemma 4 12B & 37.7 & 29.8 & 29.9 & 22.6 & 40.3 & 17.6 & 1.6 & 36.4 & \ch{21.3} & \ch{19.8} & \ch{1.4} & 30.0 & 30.3 & \ch{23.6} & \ch{1.2} \\
Qwen3.5-9B & 40.8 & 37.1 & 33.3 & 27.7 & 47.4 & 16.6 & 4.0 & 40.4 & \ch{24.4} & \ch{23.4} & \ch{1.6} & 35.4 & 33.1 & \ch{24.0} & \ch{2.1} \\
GLM-4.6V-Flash & 47.2 & 38.0 & 37.2 & 28.2 & 56.0 & 15.3 & \ch{5.7} & 49.3 & 19.2 & 17.3 & \ch{1.7} & 38.4 & 37.7 & 18.5 & \ch{2.0} \\
Qwen3-VL-8B & 49.1 & 35.4 & 34.7 & 28.3 & 57.5 & 14.3 & 2.6 & 54.5 & 14.1 & 12.0 & \ch{1.4} & 41.6 & 40.2 & 17.4 & \ch{1.7} \\
InternVL3.5-8B & 42.7 & 28.8 & \ch{27.0} & 22.0 & 49.4 & 14.6 & 3.6 & 45.2 & 14.8 & 15.4 & 0.7 & 36.8 & 35.2 & 16.5 & 0.6 \\
\midrule
\multicolumn{16}{@{}>{\columncolor{black!5}[0pt][0pt]}l@{}}{\rule{0pt}{2.1ex}\textbf{Annotation-selected key frames}} \\
Gemini 3.8 Flash & \multicolumn{7}{c}{\textemdash} & 83.3 & 85.7 & 83.3 & 67.9 & 85.3 & 85.3 & 92.2 & 71.6 \\
GPT-6.1 Sol & \multicolumn{7}{c}{\textemdash} & 91.7 & 91.7 & 89.3 & 82.1 & 96.6 & 96.6 & 94.0 & 88.8 \\
\specialrule{.25pt}{1pt}{1pt}
Gemma 4 31B & 64.5 & 65.5 & 65.8 & 63.7 & 53.0 & 45.7 & 20.3 & 47.4 & 55.4 & 55.7 & 23.7 & 40.5 & 41.5 & 60.0 & 21.3 \\
Qwen3.6-27B & 68.2 & 67.7 & 67.4 & 66.3 & 67.9 & 39.8 & 25.1 & 61.2 & 48.7 & 48.5 & 26.5 & 56.6 & 56.6 & 54.6 & 29.8 \\
Gemma 4 12B & 44.9 & 38.4 & 38.0 & 36.1 & 40.2 & 34.7 & 8.9 & 40.9 & 34.4 & 33.8 & 8.2 & 34.6 & 34.0 & 38.0 & 7.5 \\
Qwen3.5-9B & 60.6 & 63.4 & 64.0 & 62.3 & 64.2 & 34.7 & 20.2 & 56.9 & 44.6 & 44.2 & 19.9 & 49.4 & 48.9 & 45.4 & 17.8 \\
GLM-4.6V-Flash & 65.6 & 63.4 & 63.5 & 61.9 & 69.2 & 40.1 & 25.6 & 60.4 & 44.7 & 44.7 & 22.0 & 54.3 & 55.0 & 51.8 & 26.0 \\
Qwen3-VL-8B & 64.2 & 55.2 & 54.6 & 53.8 & 69.6 & 35.7 & 22.2 & 67.0 & 36.0 & 36.4 & 19.0 & 54.5 & 54.6 & 42.2 & 20.2 \\
InternVL3.5-8B & 59.6 & 53.7 & 54.2 & 51.7 & 68.5 & 31.4 & 16.8 & 60.2 & 30.1 & 30.6 & 15.4 & 50.9 & 50.6 & 34.5 & 14.2 \\
\midrule
\multicolumn{16}{@{}>{\columncolor{black!5}[0pt][0pt]}l@{}}{\rule{0pt}{2.1ex}\textbf{No video}} \\
Gemini 3.8 Flash & \multicolumn{7}{c}{\textemdash} & \ch{25.0} & 38.1 & 35.7 & \ch{2.4} & \ch{22.4} & \ch{19.8} & 48.3 & \ch{0.9} \\
GPT-6.1 Sol & \multicolumn{7}{c}{\textemdash} & \ch{29.8} & 36.9 & 38.1 & \ch{3.6} & \ch{28.4} & \ch{25.9} & 33.6 & 0.0 \\
\specialrule{.25pt}{1pt}{1pt}
Gemma 4 31B & 38.2 & 32.1 & 32.1 & 30.2 & 32.7 & 17.6 & 0.3 & 30.1 & \ch{24.0} & \ch{23.6} & 0.3 & \ch{27.8} & \ch{27.7} & \ch{24.6} & 0.5 \\
Qwen3.6-27B & 38.3 & 30.5 & 30.5 & 29.3 & 36.6 & 17.2 & 0.3 & 32.2 & 20.3 & 20.8 & 0.0 & 30.3 & 30.4 & 21.4 & 0.2 \\
Gemma 4 12B & 35.8 & 29.5 & 29.8 & 28.3 & 33.2 & 14.8 & 0.4 & 30.4 & 19.9 & 20.0 & 0.3 & \ch{26.8} & \ch{26.8} & \ch{22.7} & 0.2 \\
Qwen3.5-9B & 35.6 & \ch{27.7} & \ch{28.2} & 26.8 & 33.0 & 14.8 & 0.1 & 31.0 & 17.9 & 18.1 & 0.1 & \ch{26.8} & \ch{26.4} & 17.9 & 0.1 \\
GLM-4.6V-Flash & 31.5 & \ch{28.0} & \ch{27.8} & 27.5 & 30.1 & 15.8 & 0.0 & 34.1 & 19.9 & 19.8 & 0.0 & \ch{26.3} & \ch{26.4} & \ch{22.8} & 0.1 \\
Qwen3-VL-8B & 37.0 & \ch{26.8} & \ch{26.3} & 25.8 & 41.2 & 13.6 & 0.1 & 39.8 & 18.7 & 18.5 & 0.0 & 30.0 & 29.9 & 19.1 & 0.0 \\
InternVL3.5-8B & 34.8 & \ch{28.0} & \ch{27.9} & 26.9 & 32.8 & 17.2 & 0.7 & 36.9 & 15.5 & 15.5 & 0.4 & \ch{28.1} & \ch{28.7} & 18.9 & 0.2 \\
\bottomrule
\end{tabular*}
\end{table*}
\begin{table*}[t]
\centering
\footnotesize
\setlength{\tabcolsep}{3pt}
\newcommand{\ch}[1]{\textcolor{black!42}{#1}}
\caption{\textbf{The old place after a move, by group structure (\%).}
For each post-move query with a generic event description, we report the share of answers naming the previous
resting place. Q2 and Q3 denote the second and third queries in a group. Accuracy at the same queries is in
Tab.~\ref{tab:tracking-by-structure}.
\textemdash: not run.}
\label{tab:tracking-old-by-structure}
\begin{tabular*}{\textwidth}{@{\extracolsep{\fill}}l cccc cccc cccc@{}}
\toprule
{\setlength{\fboxsep}{1pt}\colorbox{nodeP!14}{\emo{where}\,\textbf{\taskPT{}}}} & \multicolumn{4}{c}{\cellcolor{black!5}\textbf{Uniform frames}}
& \multicolumn{4}{c}{\cellcolor{black!5}\textbf{Annotation-selected key frames}}
& \multicolumn{4}{c}{\cellcolor{black!5}\textbf{No video}} \\
\cmidrule(lr){2-5}\cmidrule(lr){6-9}\cmidrule(l){10-13}
Model & \qtl{0,1}~Q2 & \qtl{0,1,1}~Q2 & \qtl{0,1,1}~Q3 & \qtl{0,0,1}~Q3
& \qtl{0,1}~Q2 & \qtl{0,1,1}~Q2 & \qtl{0,1,1}~Q3 & \qtl{0,0,1}~Q3
& \qtl{0,1}~Q2 & \qtl{0,1,1}~Q2 & \qtl{0,1,1}~Q3 & \qtl{0,0,1}~Q3 \\
\midrule
Chance & 25.0 & 25.0 & 25.0 & 25.0 & 25.0 & 25.0 & 25.0 & 25.0 & 25.0 & 25.0 & 25.0 & 25.0 \\
\midrule
\multicolumn{13}{@{}>{\columncolor{black!5}[0pt][0pt]}l@{}}{\rule{0pt}{2.1ex}\emph{Proprietary models}} \\
Gemini 3.8 Flash & \textemdash & \ch{35.7} & \ch{19.0} & 37.9 & \textemdash & 8.3 & 9.5 & 4.3 & \textemdash & \ch{23.8} & \ch{27.4} & \ch{21.6} \\
GPT-6.1 Sol & \textemdash & \ch{23.8} & \ch{21.4} & \ch{31.0} & \textemdash & 6.0 & 7.1 & 5.2 & \textemdash & \ch{27.4} & \ch{26.2} & \ch{24.1} \\
\midrule
\multicolumn{13}{@{}>{\columncolor{black!5}[0pt][0pt]}l@{}}{\rule{0pt}{2.1ex}\emph{Open-weight models}} \\
Gemma 4 31B & 38.1 & 31.9 & 31.2 & \ch{26.1} & \ch{27.7} & \ch{21.1} & \ch{21.6} & 20.2 & 32.5 & 29.8 & 30.2 & \ch{27.0} \\
Qwen3.6-27B & 52.1 & 41.9 & 39.6 & 36.7 & 35.9 & \ch{28.5} & \ch{28.7} & \ch{22.4} & 36.8 & 31.7 & 31.6 & 30.9 \\
Gemma 4 12B & 40.5 & 35.1 & 34.7 & \ch{29.0} & \ch{28.7} & \ch{28.7} & \ch{28.8} & \ch{24.2} & 33.7 & 30.1 & 30.8 & \ch{27.1} \\
Qwen3.5-9B & 48.2 & 40.7 & 36.6 & 33.8 & 38.5 & 32.9 & 33.1 & \ch{28.2} & 33.0 & 31.5 & 31.9 & \ch{26.3} \\
GLM-4.6V-Flash & 51.0 & 44.0 & 44.8 & 38.4 & 36.1 & 32.8 & 33.0 & \ch{25.0} & 30.3 & 34.5 & 34.3 & \ch{26.1} \\
Qwen3-VL-8B & 56.1 & 52.4 & 52.1 & 43.0 & 40.8 & 44.9 & 44.9 & 30.7 & 40.6 & 40.1 & 40.5 & 29.6 \\
InternVL3.5-8B & 44.0 & 41.9 & 39.2 & 35.5 & 43.6 & 42.3 & 42.4 & 34.5 & 33.1 & 37.3 & 37.1 & \ch{28.4} \\
\bottomrule
\end{tabular*}
\end{table*}

\begin{table*}[tp]
\centering
\footnotesize
\setlength{\tabcolsep}{2pt}
\renewcommand{\arraystretch}{.95}
\setlength{\belowrulesep}{.55ex}
\caption{\textbf{Temporal comparisons with generic event descriptions (\%).}
\emph{Before} and \emph{next} give earlier and later accuracy for consecutive queries about the same object.
\emph{Old} and \emph{rep.} measure how often the later answer matches the earlier correct answer and the model's
earlier answer, respectively. \emph{Cond.} gives later accuracy given a correct earlier answer.
$\Delta$ is later minus earlier accuracy (pp). \emph{All correct} gives the share of groups answered entirely
correctly among those with a change in the correct answer.
Inputs are uniform frames (\emph{unif.}), annotation-selected key frames (\emph{key}),
the query frame alone (\emph{view}), and no video (\emph{none}). Chance assumes independent uniform guessing.
Bold marks the higher of \emph{old} and \emph{next} when the confidence interval for their difference
excludes zero.
\textemdash: not run.}
\label{tab:after-move-full}
\begin{tabular*}{\textwidth}{@{\extracolsep{\fill}}l l ccccc cccc cc@{}}
\toprule
& & \multicolumn{5}{c}{Correct answer changed} & \multicolumn{4}{c}{Correct answer unchanged} & \multicolumn{2}{c}{All correct} \\
\cmidrule(lr){3-7}\cmidrule(lr){8-11}\cmidrule(l){12-13}
Model & Input & before & old & next & cond. & rep. & next & $\Delta$ & cond. & rep. & 2 queries & 3 queries \\
\midrule
Chance & & 25.0 & 25.0 & 25.0 & 25.0 & 25.0 & 25.0 & 0.0 & 25.0 & 25.0 & 6.3 & 1.6 \\
\midrule
\multicolumn{13}{@{}>{\columncolor{nodeP!14}[0pt][0pt]}l@{}}{\rule{0pt}{2.4ex}\emo{where}\,\textbf{Place Tracking}} \\
\multicolumn{13}{@{}>{\columncolor{black!5}[0pt][0pt]}l@{}}{\emph{Proprietary models}} \\
\multirow{3}{*}{Gemini 3.8 Flash} & unif. & 71.0 & 37.0 & 46.5 & 47.9 & 43.0 & 63.5 & $+7.5$ & 79.5 & 63.0 & \textemdash & 23.5 \\
 & key & 84.5 & 6.0 & \textbf{89.5} & 88.8 & 16.0 & 84.5 & $-1.0$ & 92.4 & 86.5 & \textemdash & 70.0 \\
 & none & 22.0 & 22.5 & \textbf{44.0} & 15.9 & 78.5 & 26.5 & $-2.5$ & 69.0 & 76.5 & \textemdash & 1.5 \\
\arrayrulecolor{black!18}\specialrule{.3pt}{.25ex}{.25ex}\arrayrulecolor{black}
\multirow{3}{*}{GPT-6.1 Sol} & unif. & 72.5 & 28.0 & \textbf{54.5} & 53.1 & 36.5 & 65.5 & $+3.0$ & 76.8 & 61.0 & \textemdash & 28.0 \\
 & key & 94.5 & 5.5 & \textbf{93.0} & 93.1 & 6.5 & 93.5 & $-1.0$ & 97.9 & 97.0 & \textemdash & 86.0 \\
 & none & 27.5 & 25.5 & 35.0 & 14.5 & 76.0 & 31.0 & $-1.0$ & 75.0 & 78.5 & \textemdash & 1.5 \\
\midrule
\multicolumn{13}{@{}>{\columncolor{black!5}[0pt][0pt]}l@{}}{\emph{Open-weight models}} \\
\multirow{3}{*}{Gemma 4 31B} & unif. & 31.5 & 30.8 & 33.2 & 15.8 & 71.2 & 33.2 & $-1.5$ & 73.0 & 71.9 & 5.3 & 2.9 \\
 & key & 46.2 & 22.2 & \textbf{55.2} & 49.2 & 49.0 & 55.0 & $+0.5$ & 97.4 & 95.0 & 20.3 & 22.4 \\
 & none & 29.7 & \textbf{29.2} & 22.8 & 2.0 & 93.8 & 28.4 & $-0.1$ & 94.0 & 93.9 & 0.3 & 0.4 \\
\arrayrulecolor{black!18}\specialrule{.3pt}{.25ex}{.25ex}\arrayrulecolor{black}
\multirow{3}{*}{Qwen3.6-27B} & unif. & 45.7 & \textbf{42.1} & 22.2 & 9.7 & 74.5 & 36.1 & $-0.2$ & 81.6 & 77.8 & 4.8 & 3.0 \\
 & key & 60.8 & 27.6 & \textbf{49.2} & 46.6 & 48.2 & 58.7 & $-0.2$ & 97.6 & 96.1 & 25.1 & 28.3 \\
 & none & 32.5 & \textbf{32.5} & 20.1 & 0.7 & 94.9 & 27.8 & $+0.2$ & 96.0 & 95.3 & 0.3 & 0.1 \\
\arrayrulecolor{black!18}\specialrule{.3pt}{.25ex}{.25ex}\arrayrulecolor{black}
\multirow{3}{*}{Gemma 4 12B} & unif. & 34.7 & \textbf{33.8} & 21.5 & 6.3 & 72.8 & 27.3 & $-0.3$ & 77.1 & 75.3 & 1.6 & 1.3 \\
 & key & 37.8 & 26.8 & \textbf{36.0} & 22.5 & 62.1 & 35.5 & $-0.5$ & 94.0 & 93.6 & 8.9 & 7.9 \\
 & none & 29.5 & \textbf{29.7} & 19.9 & 1.5 & 94.2 & 26.2 & $+0.2$ & 94.7 & 94.0 & 0.4 & 0.2 \\
\arrayrulecolor{black!18}\specialrule{.3pt}{.25ex}{.25ex}\arrayrulecolor{black}
\multirow{3}{*}{Qwen3.5-9B} & unif. & 38.9 & \textbf{39.5} & 22.5 & 8.4 & 71.2 & 30.6 & $-2.5$ & 75.0 & 75.5 & 4.0 & 1.8 \\
 & key & 55.2 & 32.2 & \textbf{42.7} & 35.3 & 55.6 & 53.6 & $-0.1$ & 97.7 & 96.4 & 20.2 & 18.8 \\
 & none & 29.5 & \textbf{29.6} & 17.2 & 0.8 & 94.3 & 24.8 & $+0.1$ & 95.5 & 95.1 & 0.1 & 0.1 \\
\arrayrulecolor{black!18}\specialrule{.3pt}{.25ex}{.25ex}\arrayrulecolor{black}
\multirow{3}{*}{GLM-4.6V-Flash} & unif. & 45.8 & \textbf{43.2} & 18.0 & 9.5 & 67.4 & 32.0 & $-1.1$ & 73.0 & 70.5 & 5.7 & 1.8 \\
 & key & 60.1 & 30.2 & \textbf{46.7} & 42.0 & 44.4 & 55.6 & $+0.3$ & 97.7 & 95.9 & 25.6 & 24.2 \\
 & none & 29.9 & \textbf{29.9} & 20.2 & 0.4 & 98.6 & 25.2 & $-0.1$ & 98.5 & 98.7 & 0.0 & 0.0 \\
\arrayrulecolor{black!18}\specialrule{.3pt}{.25ex}{.25ex}\arrayrulecolor{black}
\multirow{3}{*}{Qwen3-VL-8B} & unif. & 49.1 & \textbf{49.3} & 15.6 & 5.6 & 78.4 & 30.4 & $-1.3$ & 79.1 & 79.0 & 2.6 & 1.6 \\
 & key & 62.4 & 37.9 & 38.6 & 32.9 & 58.7 & 49.7 & $-0.1$ & 98.3 & 97.8 & 22.2 & 19.7 \\
 & none & 35.9 & \textbf{35.7} & 17.7 & 0.3 & 97.5 & 25.4 & $-0.3$ & 96.6 & 97.3 & 0.1 & 0.0 \\
\arrayrulecolor{black!18}\specialrule{.3pt}{.25ex}{.25ex}\arrayrulecolor{black}
\multirow{3}{*}{InternVL3.5-8B} & unif. & 41.9 & \textbf{39.7} & 15.5 & 5.3 & 78.9 & 26.6 & $-1.0$ & 78.9 & 80.4 & 3.6 & 0.6 \\
 & key & 58.0 & \textbf{39.3} & 32.3 & 27.2 & 55.3 & 46.6 & $+0.2$ & 96.2 & 94.0 & 16.8 & 14.7 \\
 & none & 32.5 & \textbf{32.5} & 17.3 & 1.5 & 94.1 & 24.8 & $+0.2$ & 95.7 & 94.9 & 0.7 & 0.3 \\
\midrule
\multicolumn{13}{@{}>{\columncolor{nodeD!14}[0pt][0pt]}l@{}}{\rule{0pt}{2.4ex}\emo{way}\,\textbf{Direction Estimation}} \\
\multicolumn{13}{@{}>{\columncolor{black!5}[0pt][0pt]}l@{}}{\emph{Open-weight models}} \\
\multirow{3}{*}{Gemma 4 31B} & unif. &  & \textbf{32.9} & 21.1 & 5.1 & 59.9 & 12.0 &  & 68.2 & 53.9 & 1.9 & 0.0 \\
 & view &  & 19.4 & 28.1 & 19.0 & 42.7 & 8.1 &  & 52.9 & 51.7 & 5.8 & 0.0 \\
 & none &  & \textbf{31.4} & 20.0 & 12.1 & 51.6 & 25.5 &  & 56.2 & 45.4 & 2.6 & 0.0 \\
\arrayrulecolor{black!18}\specialrule{.3pt}{.25ex}{.25ex}\arrayrulecolor{black}
\multirow{3}{*}{Qwen3.6-27B} & unif. &  & \textbf{28.0} & 17.8 & 8.3 & 55.3 & 11.2 &  & 33.8 & 26.1 & 3.2 & 0.0 \\
 & view &  & 19.7 & 21.2 & 16.4 & 40.8 & 8.5 &  & 16.3 & 23.5 & 3.2 & 1.6 \\
 & none &  & 17.8 & 24.8 & 13.7 & 53.6 & 25.8 &  & 23.0 & 36.2 & 2.6 & 0.0 \\
\arrayrulecolor{black!18}\specialrule{.3pt}{.25ex}{.25ex}\arrayrulecolor{black}
\multirow{3}{*}{Gemma 4 12B} & unif. &  & \textbf{29.8} & 19.7 & 11.0 & 48.1 & 15.0 &  & 41.4 & 45.7 & 2.6 & 0.0 \\
 & view &  & 19.4 & \textbf{28.1} & 31.2 & 30.6 & 22.6 &  & 23.7 & 20.3 & 10.3 & 0.0 \\
 & none &  & 28.9 & 35.1 & 20.8 & 56.2 & 50.8 &  & 54.7 & 39.6 & 6.4 & 0.0 \\
\arrayrulecolor{black!18}\specialrule{.3pt}{.25ex}{.25ex}\arrayrulecolor{black}
\multirow{3}{*}{Qwen3.5-9B} & unif. &  & \textbf{32.6} & 21.7 & 7.3 & 64.3 & 11.2 &  & 71.8 & 63.9 & 2.6 & 0.0 \\
 & view &  & 25.2 & 23.4 & 12.9 & 43.4 & 9.6 &  & 42.3 & 44.3 & 2.6 & 0.0 \\
 & none &  & 25.7 & 27.0 & 23.7 & 39.1 & 33.5 &  & 34.3 & 23.7 & 7.1 & 1.6 \\
\arrayrulecolor{black!18}\specialrule{.3pt}{.25ex}{.25ex}\arrayrulecolor{black}
\multirow{3}{*}{GLM-4.6V-Flash} & unif. &  & 29.9 & 25.3 & 15.3 & 41.8 & 19.7 &  & 30.8 & 29.5 & 3.8 & 0.0 \\
 & view &  & 28.6 & 27.3 & 13.8 & 35.0 & 20.9 &  & 10.4 & 30.5 & 1.9 & 1.6 \\
 & none &  & 25.7 & 28.0 & 15.5 & 40.1 & 22.2 &  & 3.2 & 6.3 & 4.5 & 0.0 \\
\arrayrulecolor{black!18}\specialrule{.3pt}{.25ex}{.25ex}\arrayrulecolor{black}
\multirow{3}{*}{Qwen3-VL-8B} & unif. &  & \textbf{31.4} & 15.6 & 8.1 & 48.7 & 11.8 &  & 70.0 & 47.0 & 2.6 & 0.0 \\
 & view &  & 26.0 & 27.5 & 20.1 & 43.1 & 14.0 &  & 60.3 & 44.3 & 5.8 & 1.6 \\
 & none &  & 26.3 & 25.0 & 19.0 & 47.4 & 45.1 &  & 42.3 & 29.1 & 3.8 & 0.0 \\
\arrayrulecolor{black!18}\specialrule{.3pt}{.25ex}{.25ex}\arrayrulecolor{black}
\multirow{3}{*}{InternVL3.5-8B} & unif. &  & 24.5 & 21.1 & 4.8 & 46.2 & 10.2 &  & 38.3 & 33.3 & 0.0 & 1.6 \\
 & view &  & 25.8 & 22.0 & 13.3 & 38.8 & 11.3 &  & 52.5 & 45.2 & 3.8 & 1.6 \\
 & none &  & 15.6 & 19.9 & 8.6 & 50.3 & 4.1 &  & 0.0 & 16.9 & 0.6 & 0.0 \\
\bottomrule
\end{tabular*}
\end{table*}

\paragraph{By group structure.}
Tabs.~\ref{tab:tracking-by-structure} and~\ref{tab:tracking-old-by-structure} break down \taskPT{}
results with generic event descriptions by group structure, reporting accuracy at each query and the share
of post-move answers naming the old place, respectively.
With uniform frames, each open-weight model's rate of choosing the old place differs by
at most 4.1 percentage points between the two post-move queries in \qtl{0,1,1} groups.

\paragraph{Repetition across a move.}
Tab.~\ref{tab:after-move-full} compares consecutive \taskPT{} queries about the same object,
with metrics defined in App.~\ref{app:paired-comparisons}. With uniform frames, these seven open-weight models
predict the same place at both queries in 67--79\% of pairs with a move and 71--80\% of pairs without a move.
Within each model, repetition is 0.6--4.3 percentage points higher on unchanged pairs;
with key frames, this gap is about 32--52 points. Without video, repetition is 94--99\% in both categories.

\paragraph{Sampling coverage.}
With uniform frames, we split the later queries of the 771 moved pairs by whether a sampled
frame falls within 2\,s of the new put-down: 138 pairs are covered and 633 are not. Across the seven open-weight
models, mean post-move accuracy is 21.2\% in both groups, with differences of about 2.3 percentage points or less
for individual models. Even in the covered group, every model chooses the old place more often than the new one.

\paragraph{Recovery with key frames.}
For the same post-move query, we compare answers with uniform and key frames, keeping the event
description and option order fixed. Among the open-weight models' post-move answers that select the old place with
uniform frames, 33.0\% switch to the new place with key frames and 52.5\% still select the old place. On the
post-move queries answered by all models, the corresponding rates are 36.5\% and 49.8\% for the pooled open-weight models,
85.1\% and 10.8\% for Gemini 3.8 Flash, and 91.1\% and 7.1\% for GPT-6.1 Sol.

With reasoning and uniform frames, all four tested models score lower after a move than before it
(App.~\ref{app:extended}, Tab.~\ref{tab:answer-interface}).

\newpage
  \begingroup
  \renewenvironment{figure}[1][]{\captionsetup{type=figure}}{\par}%
  \renewenvironment{figure*}[1][]{\captionsetup{type=figure}}{\par}%
  \begin{figure}[t]
\centering
\includegraphics[width=\columnwidth]{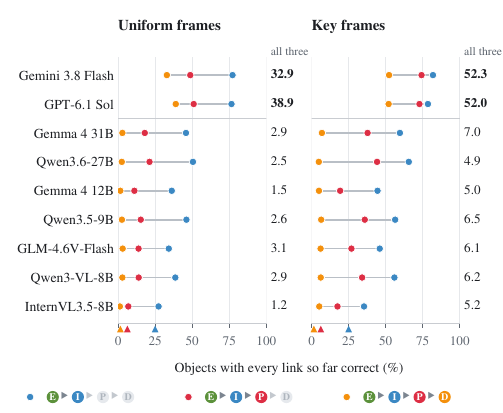}
\caption{\textbf{Joint accuracy along the chain (\%).}
For each of the same 298 objects, all models answer three questions independently at a shared query frame.
References are the use-event description (\taskID{}), correct instance image (\taskPT{}), and correct place image (\taskDE{}).
Dots show the share with \taskID{} correct, both \taskID{} and \taskPT{} correct, and all three correct (printed at right).
Triangles mark chance. The joint score weights objects equally.}
\label{fig:chain-accuracy}
\end{figure}
  \endgroup

\twocolumn[{%
\begin{minipage}{\textwidth}
\appendixtablepair{tables/direction_current_only}{tables/de_history_full}
\medskip
\subsection{Direction Estimation}
\label{app:direction-results}
\label{app:de-current-only}
\paragraph{History and the current view.}
Tab.~\ref{tab:de-current-only} reports \taskDE{} from the query frame alone (\emph{view}),
with the question's target reference, on the full set and challenge subset.

\medskip
\phantomsection
\label{app:de-direction-recall}
\begin{minipage}{\textwidth}
  \begingroup
  \renewenvironment{figure}[1][]{\captionsetup{type=figure}}{\par}%
  \renewenvironment{figure*}[1][]{\captionsetup{type=figure}}{\par}%
  \begin{figure*}[t]
\centering
\includegraphics[width=\textwidth]{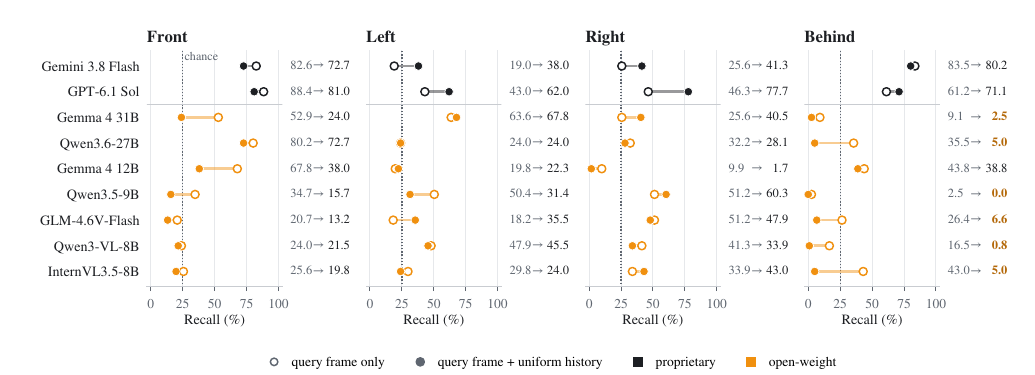}
\caption{\textbf{Direction-specific \taskDE{} recall (\%), with the correct
place image supplied.} Both inputs include the query frame. The history condition adds uniformly
sampled frames. All models use the same 484 challenge
queries, 121 per direction.}
\label{fig:de-direction-recall}
\end{figure*}
  \endgroup

\end{minipage}\par\smallskip
\end{minipage}
}]

On the shared direction-balanced challenge subset, all models receive the correct place image.
Under the main evaluation protocol, adding uniform history raises macro recall for both proprietary models
and lowers it for all seven open-weight models (Fig.~\ref{fig:de-direction-recall}). Both proprietary models gain recall for
\emph{left} and \emph{right}, and \emph{behind} recall falls to 0--7\% for six of the seven open-weight models.
\par\newpage
Tab.~\ref{tab:de-history-full} extends the comparison to annotation-selected history. Relative to \emph{view},
key frames lower macro recall by 4.2--14.8 percentage points for all seven open-weight models and raise it by
7.0--9.7 points for both proprietary models.

\twocolumn[{%
\begin{minipage}{\textwidth}
  \begingroup
  \renewenvironment{table}[1][]{\captionsetup{type=table}}{\par}%
  \renewenvironment{table*}[1][]{\captionsetup{type=table}}{\par}%
  \begin{table*}[t]
\centering
\footnotesize
\setlength{\tabcolsep}{2pt}
\caption{\textbf{\taskDE{} temporal joint and conditional accuracy (\%).}
Consecutive queries about the same object use generic event descriptions and are grouped by whether the correct
direction changes. \emph{Joint} is the share with both answers correct. \emph{Cond.} is later accuracy given a
correct earlier answer. Its denominator, \emph{n}\textsubscript{1}, can be fractional because each pair contributes
the fraction of its matched variants with a correct earlier answer. Brackets show confidence intervals for
\emph{Joint} and \emph{Cond.} Inputs are uniform frames (\emph{unif.}), the query frame alone (\emph{view}),
and no video (\emph{none}). Chance assumes independent uniform guessing.}
\label{tab:de-temporal-joint}
\begin{tabular*}{\textwidth}{@{\extracolsep{\fill}}l l ccr ccr@{}}
\toprule
& & \multicolumn{3}{c}{\cellcolor{nodeD!13}Correct direction unchanged}
& \multicolumn{3}{c}{\cellcolor{nodeD!13}Correct direction changed} \\
\cmidrule(lr){3-5}\cmidrule(l){6-8}
Model & Input & Joint & Cond. & \emph{n}\textsubscript{1} & Joint & Cond. & \emph{n}\textsubscript{1} \\
\midrule
Chance & & 6.3 & 25.0 & & 6.3 & 25.0 & \\
\midrule
\multirow{3}{*}{Gemma 4 31B} & unif. & 6.1\,{\scriptsize[3.0, 10.1]} & 68.2\,{\scriptsize[47.4, 86.4]} & 22.0 & 1.6\,{\scriptsize[0.3, 3.4]} & 5.1\,{\scriptsize[1.0, 10.4]} & 98.0 \\
 & view & 3.7\,{\scriptsize[1.7, 6.1]} & 52.9\,{\scriptsize[33.3, 73.3]} & 17.0 & 4.6\,{\scriptsize[1.8, 8.0]} & 19.0\,{\scriptsize[7.9, 31.7]} & 73.5 \\
 & none & 12.0\,{\scriptsize[7.7, 16.7]} & 56.2\,{\scriptsize[43.2, 69.4]} & 52.5 & 3.3\,{\scriptsize[1.6, 5.3]} & 12.1\,{\scriptsize[5.8, 20.2]} & 82.5 \\
\midrule
\multirow{3}{*}{Qwen3.6-27B} & unif. & 3.1\,{\scriptsize[1.2, 5.4]} & 33.8\,{\scriptsize[15.4, 53.8]} & 22.7 & 2.0\,{\scriptsize[0.6, 3.7]} & 8.3\,{\scriptsize[2.8, 14.3]} & 72.7 \\
 & view & 2.0\,{\scriptsize[0.4, 4.4]} & 16.3\,{\scriptsize[3.0, 32.1]} & 30.7 & 3.6\,{\scriptsize[1.7, 5.7]} & 16.4\,{\scriptsize[8.1, 25.9]} & 67.0 \\
 & none & 6.9\,{\scriptsize[3.5, 10.9]} & 23.0\,{\scriptsize[12.8, 35.0]} & 73.8 & 3.0\,{\scriptsize[1.0, 5.4]} & 13.7\,{\scriptsize[4.8, 23.1]} & 65.5 \\
\midrule
\multirow{3}{*}{Gemma 4 12B} & unif. & 4.9\,{\scriptsize[2.4, 8.1]} & 41.4\,{\scriptsize[25.9, 57.1]} & 29.0 & 3.0\,{\scriptsize[1.4, 5.0]} & 11.0\,{\scriptsize[5.1, 18.4]} & 82.0 \\
 & view & 7.3\,{\scriptsize[2.6, 12.8]} & 23.7\,{\scriptsize[10.3, 35.9]} & 76.0 & 7.6\,{\scriptsize[4.9, 10.6]} & 31.2\,{\scriptsize[21.2, 42.0]} & 73.7 \\
 & none & 27.4\,{\scriptsize[19.9, 34.1]} & 54.7\,{\scriptsize[45.1, 63.3]} & 123.5 & 6.2\,{\scriptsize[3.5, 9.2]} & 20.8\,{\scriptsize[12.5, 29.3]} & 91.5 \\
\midrule
\multirow{3}{*}{Qwen3.5-9B} & unif. & 8.3\,{\scriptsize[4.7, 12.9]} & 71.8\,{\scriptsize[57.6, 85.4]} & 28.3 & 2.3\,{\scriptsize[0.7, 4.2]} & 7.3\,{\scriptsize[2.4, 12.8]} & 96.2 \\
 & view & 4.5\,{\scriptsize[1.6, 8.5]} & 42.3\,{\scriptsize[19.2, 68.0]} & 26.0 & 3.3\,{\scriptsize[1.5, 5.3]} & 12.9\,{\scriptsize[6.4, 19.9]} & 77.5 \\
 & none & 9.8\,{\scriptsize[5.7, 13.7]} & 34.3\,{\scriptsize[21.7, 46.2]} & 70.0 & 6.6\,{\scriptsize[3.7, 9.8]} & 23.7\,{\scriptsize[13.8, 33.1]} & 84.5 \\
\midrule
\multirow{3}{*}{GLM-4.6V-Flash} & unif. & 4.9\,{\scriptsize[2.2, 8.4]} & 30.8\,{\scriptsize[16.9, 46.4]} & 39.0 & 4.8\,{\scriptsize[2.2, 7.8]} & 15.3\,{\scriptsize[7.2, 24.2]} & 95.0 \\
 & view & 2.6\,{\scriptsize[0.9, 4.8]} & 10.4\,{\scriptsize[4.2, 17.9]} & 62.7 & 3.6\,{\scriptsize[1.8, 5.7]} & 13.8\,{\scriptsize[7.0, 21.4]} & 80.0 \\
 & none & 0.8\,{\scriptsize[0.0, 2.1]} & 3.2\,{\scriptsize[0.0, 7.8]} & 62.5 & 4.3\,{\scriptsize[2.4, 6.4]} & 15.5\,{\scriptsize[9.0, 23.7]} & 84.0 \\
\midrule
\multirow{3}{*}{Qwen3-VL-8B} & unif. & 6.6\,{\scriptsize[3.1, 11.4]} & 70.0\,{\scriptsize[50.0, 87.0]} & 23.3 & 2.0\,{\scriptsize[0.4, 3.9]} & 8.1\,{\scriptsize[2.0, 15.6]} & 74.0 \\
 & view & 7.1\,{\scriptsize[4.2, 11.0]} & 60.3\,{\scriptsize[43.8, 78.3]} & 29.0 & 5.6\,{\scriptsize[2.9, 8.5]} & 20.1\,{\scriptsize[11.4, 28.8]} & 84.5 \\
 & none & 17.3\,{\scriptsize[12.9, 21.9]} & 42.3\,{\scriptsize[33.8, 50.9]} & 100.5 & 3.9\,{\scriptsize[1.5, 7.1]} & 19.0\,{\scriptsize[8.0, 31.8]} & 63.0 \\
\midrule
\multirow{3}{*}{InternVL3.5-8B} & unif. & 4.7\,{\scriptsize[1.9, 8.5]} & 38.3\,{\scriptsize[20.0, 55.6]} & 30.0 & 1.0\,{\scriptsize[0.0, 2.7]} & 4.8\,{\scriptsize[0.0, 13.2]} & 62.5 \\
 & view & 6.3\,{\scriptsize[3.0, 10.5]} & 52.5\,{\scriptsize[31.2, 72.2]} & 29.5 & 3.3\,{\scriptsize[1.4, 5.5]} & 13.3\,{\scriptsize[6.2, 20.9]} & 75.0 \\
 & none & 0.0\,{\scriptsize[0.0, 0.0]} & 0.0\,{\scriptsize[0.0, 0.0]} & 13.5 & 1.6\,{\scriptsize[0.3, 3.3]} & 8.6\,{\scriptsize[1.7, 17.5]} & 58.0 \\
\bottomrule
\end{tabular*}
\end{table*}
  \endgroup

\smallskip
\end{minipage}
}]
\vbox{%
  \begingroup
  \renewenvironment{table}[1][]{\captionsetup{type=table}}{\par}%
  \renewenvironment{table*}[1][]{\captionsetup{type=table}}{\par}%
  \begin{table}[t]
\centering\footnotesize
\setlength{\tabcolsep}{3pt}
\caption{\textbf{\taskDE{} errors on the direction-balanced challenge subset (\%).}
Models receive the correct place image and uniform frames. \emph{Recall} is macro recall.
\emph{Opposite} and \emph{Adjacent} are percentages among incorrect answers. Under uniform guessing,
they are one-third and two-thirds, respectively.}
\label{tab:direction-error-structure}
\begin{tabular*}{\columnwidth}{@{\extracolsep{\fill}}l ccc@{}}
\toprule
\cellcolor{nodeD!14}\emo{way}\,$\nodeP\!\to\!\nodeD$ & Recall & Opposite & Adjacent \\
\midrule
GPT-6.1 Sol & 72.9 & 4.6 & 95.4 \\
Gemini 3.8 Flash & 58.1 & 8.4 & 91.6 \\
\midrule
Gemma 4 31B & 33.7 & 29.0 & 71.0 \\
Qwen3.6-27B & 32.4 & 31.5 & 68.5 \\
Gemma 4 12B & 25.2 & 34.8 & 65.2 \\
Qwen3.5-9B & 26.9 & 29.7 & 70.3 \\
GLM-4.6V-Flash & 25.8 & 35.4 & 64.6 \\
Qwen3-VL-8B & 25.4 & 29.9 & 70.1 \\
InternVL3.5-8B & 22.9 & 34.0 & 66.0 \\
\bottomrule
\end{tabular*}
\end{table}
  \endgroup

}
\newpage

\paragraph{Temporal pairs.}
\begingroup
\makeatletter
\protected@edef\@currentlabel{\thesubsection}
\makeatother
\phantomsection
\label{app:direction-pairs}
\endgroup
With generic event descriptions, we pair consecutive \taskDE{} queries about the same object and
use event within each group. We separate pairs by whether the correct direction changes
(App.~\ref{app:paired-comparisons}). With uniform frames, five of the seven open-weight models select the earlier
correct direction significantly more often than the new one on changed pairs, by 10--16 percentage points
(Tab.~\ref{tab:after-move-full}). When the earlier answer is correct, later-query accuracy is 5--15\% if the
direction changes and 31--72\% if it stays the same (Tab.~\ref{tab:de-temporal-joint}).

\paragraph{Error structure.}
On the challenge subset used in Fig.~\ref{fig:de-direction-recall}, we examine errors from models given
the correct place image and uniform frames. Tab.~\ref{tab:direction-error-structure} distinguishes answers opposite and
adjacent to the correct direction. The opposite direction accounts for 4.6\% of GPT-6.1 Sol's errors
and 8.4\% of Gemini 3.8 Flash's, compared with 29--35\% for the open-weight models.
Uniform guessing gives one-third opposite among incorrect answers.

\twocolumn[{%
\begin{minipage}{\textwidth}
\begingroup
\centering\footnotesize
\captionsetup{aboveskip=0pt}
\setlength{\tabcolsep}{1.8pt}
\renewcommand{\arraystretch}{0.93}
\setlength{\aboverulesep}{0.25ex}
\setlength{\belowrulesep}{0.4ex}
\newcommand{\ci}[2]{\,{\scriptsize[$#1$, $#2$]}}
\captionof{table}{\textbf{Answer interface control (\%).}
\emph{First token} selects the highest-scoring option letter at the first output position. Within each model and input condition, interfaces use the same
questions, frames, references, and option order. \taskPT{} uses 200 three-query groups that contain a move,
with generic event descriptions and uniform frames. \emph{Overall acc.} covers all \taskPT{} queries.
\emph{Post-move acc.} and \emph{Old-place rate} give the shares of post-move answers naming the new and old places,
respectively. The \taskPT{} differences are later minus earlier accuracy for pairs with and without a move.
\taskDE{} reports macro recall on the direction-balanced challenge subset with the correct place image.
Differences are in percentage points, with confidence intervals in brackets.}
\label{tab:answer-interface}
\begin{tabular*}{\textwidth}{@{\extracolsep{\fill}}ll ccccc ccc@{}}
\toprule
& & \multicolumn{5}{c}{\cellcolor{nodeP!14}\emo{where}\,\taskPT{}}
& \multicolumn{3}{>{\columncolor{nodeD!14}[\tabcolsep][0pt]}c@{}}{\emo{way}\,\taskDE{}} \\
\cmidrule(lr){3-7}\cmidrule(lr){8-10}
Model & Answer interface & Overall acc. & Post-move acc.
& Old-place rate & $\Delta$ move & $\Delta$ no move
& unif. & view & unif. $-$ view \\
\midrule
\multirow{3}{*}{Qwen3.6-27B} & First token & 29.5 & 18.0 & 42.0 & $-23.5$\ci{-32.4}{-14.8} & $+1.5$\ci{-3.4}{6.9} & 31.4 & 42.4 & $-11.0$\ci{-16.4}{-5.4} \\
 & Free-text answer & 29.8 & 18.0 & 41.0 & $-24.0$\ci{-32.5}{-15.3} & $+1.5$\ci{-3.1}{6.4} & 31.6 & 42.4 & $-10.7$\ci{-16.4}{-4.9} \\
 & Reasoning & 38.0 & 22.0 & 50.5 & $-34.0$\ci{-42.8}{-25.1} & $+0.5$\ci{-7.1}{8.6} & 44.2 & 38.8 & $+5.4$\ci{0.2}{10.7} \\
\midrule
\multirow{2}{*}{Gemma 4 31B} & First token & 27.0 & 27.0 & 31.0 & $0.0$\ci{-7.7}{8.2} & $-6.5$\ci{-12.7}{0.4} & 33.1 & 37.2 & $-4.1$\ci{-10.2}{1.8} \\
 & Reasoning & 30.0 & 14.5 & 44.5 & $-32.0$\ci{-40.5}{-23.6} & $-0.5$\ci{-5.7}{4.8} & 41.3 & 40.1 & $+1.2$\ci{-3.9}{6.3} \\
\midrule
\multirow{2}{*}{Qwen3.5-9B} & First token & 29.7 & 22.5 & 36.5 & $-12.0$\ci{-21.6}{-3.0} & $-0.5$\ci{-4.8}{4.3} & 27.1 & 35.1 & $-8.1$\ci{-13.5}{-2.5} \\
 & Reasoning & 34.7 & 16.0 & 48.5 & $-36.5$\ci{-44.5}{-28.7} & $+7.5$\ci{1.4}{14.1} & 31.2 & 38.4 & $-7.2$\ci{-13.1}{-1.7} \\
\midrule
\multirow{2}{*}{Gemma 4 12B} & First token & 26.2 & 20.5 & 35.0 & $-12.5$\ci{-23.4}{-1.0} & $+2.0$\ci{-2.6}{6.5} & 26.0 & 35.1 & $-9.1$\ci{-14.2}{-3.5} \\
 & Reasoning & 25.2 & 15.0 & 32.5 & $-19.0$\ci{-26.6}{-12.2} & $-7.0$\ci{-14.4}{0.6} & 26.2 & 39.3 & $-13.0$\ci{-19.3}{-6.6} \\
\bottomrule
\end{tabular*}
\par\endgroup\smallskip
\end{minipage}
}]

\subsection{Answer Interface Control}
\label{app:extended}
\label{app:behavior}
In the main evaluation, open-weight models answer at the first output position without reasoning, and proprietary models
can reason before answering (Sec.~\ref{sec:eval-protocol}). Tab.~\ref{tab:answer-interface} tests how answer interfaces
affect four of the open-weight models with a reasoning mode. Within each model, questions, frames, references, and option order
are held fixed.
Reasoning uses each model's thinking mode with a budget of 8,192 tokens. If reasoning is unfinished
at the limit, we close it and request an answer for the Qwen models. Unfinished Gemma~4 responses count as incorrect.

For Qwen3.6-27B, free-text answers without reasoning closely match the first-token scores.
With reasoning, \taskPT{} accuracy is 19.0--36.5 percentage points lower after a move than
before it across the four models. On post-move queries, each model chooses the old place more often than the
new one (Tab.~\ref{tab:answer-interface}).
For \taskDE{} with the correct place image (Sec.~\ref{sec:results-direction}), adding history lowers macro recall
by 4.1--11.0 points in the first-token condition. With reasoning, the effect varies across models. Qwen3.6-27B
gains 5.4 points, with a confidence interval above zero. The estimate for Gemma~4 31B is $+1.2$ points, with
an interval spanning zero. Recall still falls for Qwen3.5-9B and Gemma~4 12B.

\section{Qualitative Examples}
\label{app:qualitative}

\label{app:qualitative-conventions}
We show three matched questions about one object, followed by six incorrect answers from
Qwen3.6-27B in reasoning mode (App.~\ref{app:extended}), two per task. Under matched input conditions,
GPT-6.1 Sol answers all six of these questions correctly, and Gemini 3.8 Flash misses only the question
in Fig.~\ref{fig:reasoning-select}(d).

\begin{samepage}
Each error case highlights
a statement from the model's reasoning alongside the relevant evidence in its input frames. The excerpts show
the model selecting the wrong event or object, misreading visual evidence, or drawing the wrong
conclusion from an accurate observation.
\par
\end{samepage}

\paragraph{Supplementary video.}
The video follows the rice bowl in Fig.~\ref{fig:task-overview} as the bowl
moves and the wearer's viewpoint changes. It also shows examples from
other kitchens and illustrates model errors on all three tasks.

\subsection{Example Questions}
\label{app:qualitative-questions}
Fig.~\ref{fig:example-questions} shows how three questions at one query time connect a black pepper
jar's use to its identity, last resting place, and that place's direction.

\begin{figure*}[t]
\begingroup
\small
\definecolor{exgreen}{HTML}{1E8A4C}%
\definecolor{exquery}{HTML}{14171C}%
\input{figures/example_questions/content}
\newlength{\ExTileWidth}
\setlength{\ExTileWidth}{0.186\textwidth}
\newlength{\ExReferenceWidth}
\setlength{\ExReferenceWidth}{0.125\textwidth}
\newsavebox{\ExHeadingBox}

\newcommand{\ExHead}[5]{%
  \sbox{\ExHeadingBox}{\textbf{(#1)}~%
    {\setlength{\fboxsep}{1.5pt}\colorbox{#4!16}{\emo{#3}\,\textbf{#2}}}}%
  \begingroup\raggedright
  \hangindent=\dimexpr\wd\ExHeadingBox+8pt\relax
  \noindent\usebox{\ExHeadingBox}\hspace{8pt}\emph{#5}\par
  \endgroup\smallskip}

\newcommand{\ExTile}[3]{%
  \begin{minipage}[t]{\ExTileWidth}\centering
  \def\extmp{#3}%
  \ifx\extmp\empty
    \parbox[b][\linewidth][c]{\linewidth}{\centering
      \includegraphics[width=\linewidth,height=\linewidth,keepaspectratio]{figures/example_questions/#1}}%
  \else
    {\setlength{\fboxsep}{0pt}\setlength{\fboxrule}{1.6pt}%
     \raisebox{\fboxrule}{\fcolorbox{#3}{white}{\parbox[b][\dimexpr\linewidth-3.2pt\relax][c]{\dimexpr\linewidth-3.2pt\relax}{\centering
       \includegraphics[width=\dimexpr\linewidth-3.2pt\relax,height=\dimexpr\linewidth-3.2pt\relax,keepaspectratio]{figures/example_questions/#1}}}}}%
  \fi\par\vspace{1.5pt}
  {\footnotesize #2\par}
  \end{minipage}}
\newcommand{\ExOpt}[4]{\def\exa{#3}\edef\exb{#4}%
  \ifx\exa\exb\ExTile{#1}{\textcolor{exgreen}{\textbf{#2 #3 (correct)}}}{exgreen}\else\ExTile{#1}{#2 #3}{}\fi}
\newcommand{\ExDE}[2]{\def\exa{#1}\edef\exb{\ExDEAnswer}%
  \ifx\exa\exb\textcolor{exgreen}{\textbf{#1.\enspace #2 (correct)}}\else #1.\enspace #2\fi}
\newcommand{\ExSep}{\hfill{\color{black!25}\rule{0.4pt}{\ExTileWidth}}\hfill}
\newcommand{\ExReference}[4]{%
  \begin{minipage}[c]{#1\textwidth}
    \parbox[c]{\ExReferenceWidth}{%
      \includegraphics[width=\linewidth]{figures/example_questions/#2}}%
    \hspace{6pt}%
    \parbox[c]{\dimexpr\linewidth-\ExReferenceWidth-6pt\relax}{%
      \raggedright\textbf{#3}\par\footnotesize #4}%
  \end{minipage}}

\ExHead{a}{\taskID}{which}{nodeI}{\ExIDQuestion}
\noindent
\ExOpt{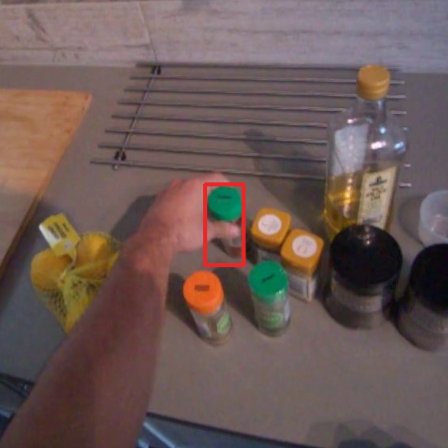}{Candidate}{A}{\ExIDAnswer}\hfill
\ExOpt{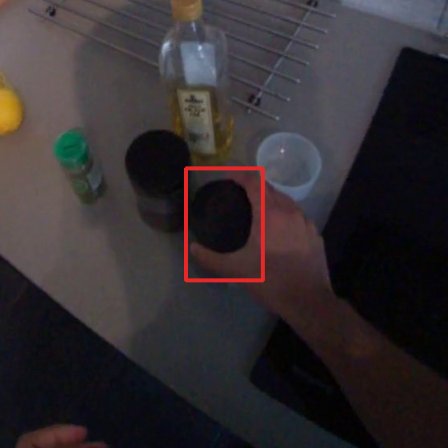}{Candidate}{B}{\ExIDAnswer}\hfill
\ExOpt{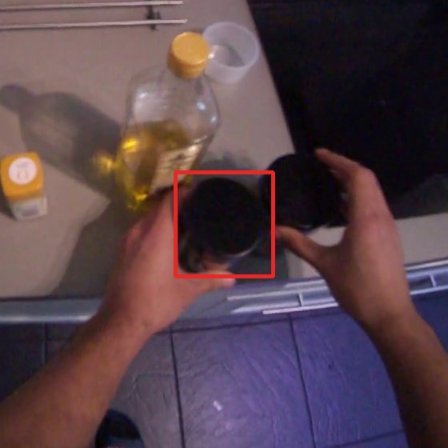}{Candidate}{C}{\ExIDAnswer}\hfill
\ExOpt{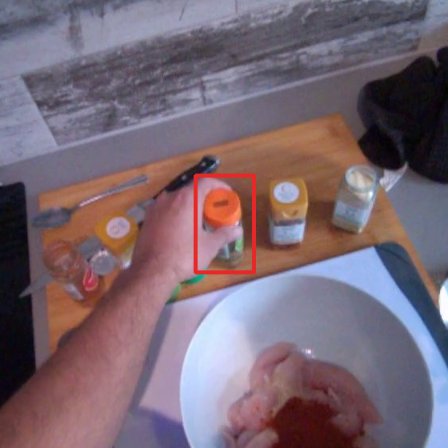}{Candidate}{D}{\ExIDAnswer}\ExSep
\ExTile{frame_\ExEventPos.png}{\textcolor{exgreen}{Frame \ExEventPos{} (\ExEventFrameClock)\\use event}}{exgreen}\par\medskip

\ExHead{b}{\taskPT}{where}{nodeP}{\ExPTQuestion}
\noindent
\ExOpt{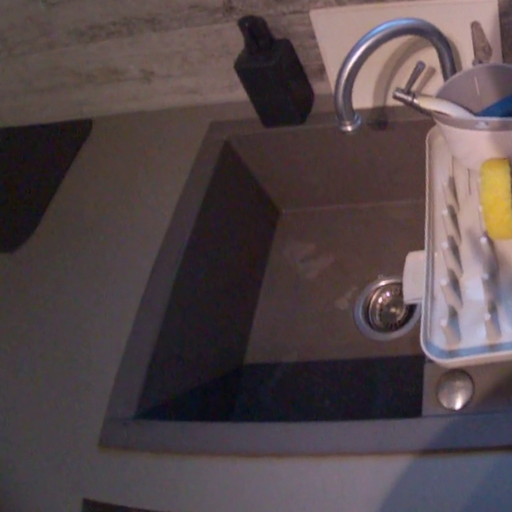}{Location}{A}{\ExPTAnswer}\hfill
\ExOpt{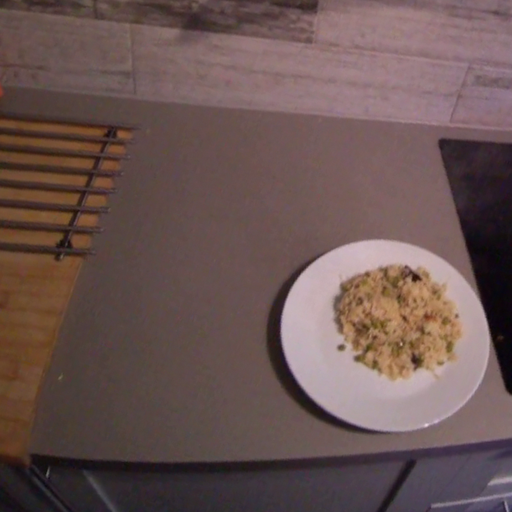}{Location}{B}{\ExPTAnswer}\hfill
\ExOpt{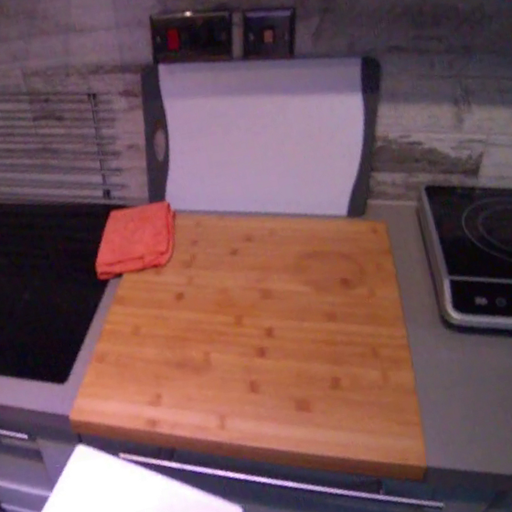}{Location}{C}{\ExPTAnswer}\hfill
\ExOpt{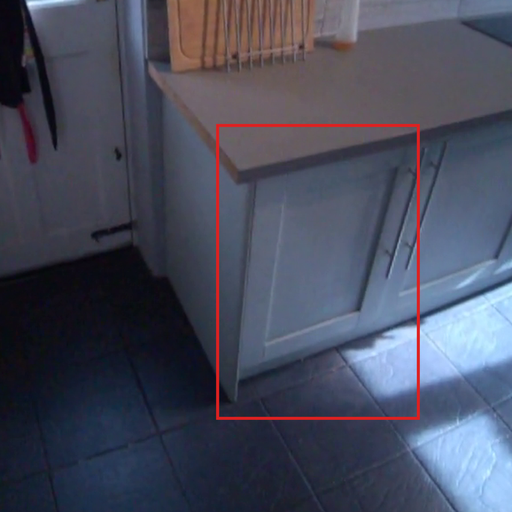}{Location}{D}{\ExPTAnswer}\ExSep
\ExTile{frame_\ExPutPos.png}{\textcolor{exgreen}{Frame \ExPutPos{} (\ExPutFrameClock)\\last put-down}}{exgreen}\par\medskip

\noindent
\begin{minipage}[t]{0.786\textwidth}
  \vspace{0pt}%
  \ExHead{c}{\taskDE}{way}{nodeD}{At \ExQueryClock{}, in which direction from where I am now is the place where I last left the object I \mbox{scooped ground black pepper from?}}
  {\raggedright
    \leftskip=\dimexpr\wd\ExHeadingBox+8pt\relax
    \setlength{\parskip}{3pt}%
    \noindent\ExDE{A}{\ExDEOptionA}\par
    \noindent\ExDE{B}{\ExDEOptionB}\par
    \noindent\ExDE{C}{\ExDEOptionC}\par
    \noindent\ExDE{D}{\ExDEOptionD}\par}
\end{minipage}\hfill
{\color{black!25}\raisebox{-\ExTileWidth}{\rule{0.4pt}{\ExTileWidth}}}\hfill
\begin{minipage}[t]{\ExTileWidth}
  \vspace{0pt}%
  \noindent\ExTile{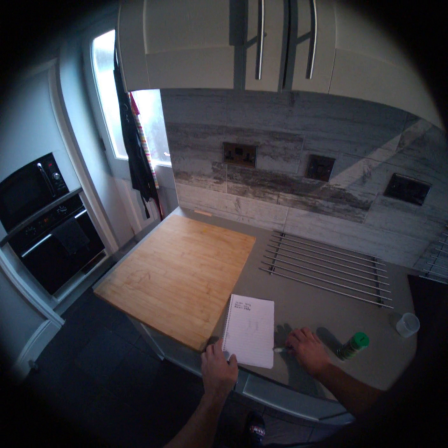}{Frame 64 (\ExQueryClock)\\query frame}{exquery}
\end{minipage}\par\medskip

{\color{black!25}\hrule height 0.4pt}
\smallskip
\noindent\textbf{Alternative target references}\quad
{\footnotesize Each is used in a separate question.}\par\smallskip
\noindent
\ExReference{0.30}{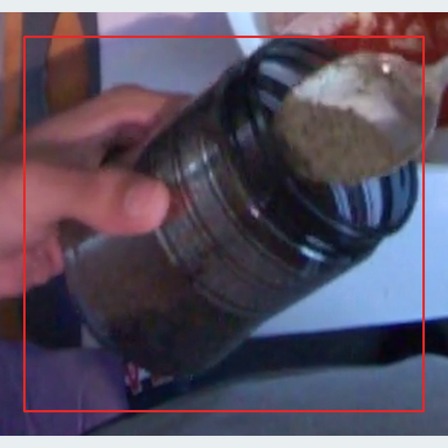}{Instance image}{\taskPT{} and \taskDE{}}\hfill
\ExReference{0.34}{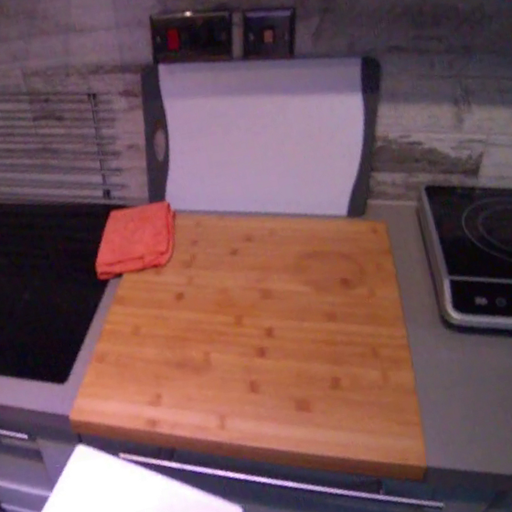}{Place image}{\taskDE{}, from \taskPT{} option~\ExPTAnswer{}}\hfill
\begin{minipage}[c]{0.31\textwidth}
  \raggedright\textbf{Category wording}\par
  {\footnotesize \taskPT{} and \taskDE{}\par
  \emph{object} \(\to\) \emph{\ExCoarseWord} (coarse) or \emph{\ExFineWord} (fine)\par}
\end{minipage}\par

\caption[Interaction-grounded object memory in RePin.]{%
\textbf{Interaction-grounded object memory in \benchmarkname{}.} At a shared query time, \taskID{} asks which jar
the wearer scooped black pepper from, \taskPT{} asks where they last left it, and \taskDE{} asks for the direction
of that place from the current view. Each question is answered independently. The correct \taskPT{} option
(Location~\ExPTAnswer{}) also serves as the \taskDE{} place image. Green marks the use-event and last put-down frames
and the correct answers. A black outline marks the query frame.}
\label{fig:example-questions}
\endgroup
\end{figure*}

\subsection{Misattributing Evidence}
\label{app:qualitative-select}
In both cases in Fig.~\ref{fig:reasoning-select}(a,b), the model links an observed action to the wrong
event or object. In (a), it takes a later mixing action to be the queried use event. In (b), it assigns the put-down
to a different object.

\subsection{Misreading the Evidence}
\label{app:qualitative-read}
Both cases in Fig.~\ref{fig:reasoning-select}(c,d) involve an incorrect description of the scene.
In (c), the model describes the scissors as being on the counter in frames showing them being put into a drawer.
In (d), it reverses the left--right relation between the sink and dishwasher, citing a frame that shows only the dishwasher.
The question in (c) is asked after the scissors were moved, and the answer names their earlier place,
the old-place error measured across moves in App.~\ref{app:tracking-results}.

\begin{figure*}[p]
\small
\input{figures/reasoning_cases/defs}
\tcbset{before upper=\raggedright}
\input{figures/reasoning_cases/evidence}
\caption{\textbf{Misattributing and misreading evidence.}
Green marks frames showing the relevant evidence and indicates the correct answer.
Red marks other frames cited by Qwen3.6-27B, its answer, and key reasoning statements. Black marks the query frame.
Panels (a) and (d) use uniform frames, with the correct place image in (d). Panels (b) and (c) use key frames.}
\label{fig:reasoning-select}
\end{figure*}

\begin{samepage}
\subsection{Misusing Correct Observations}
\label{app:qualitative-use}
In Fig.~\ref{fig:reasoning-use}, the errors occur when the model draws a conclusion from accurate
local observations. In (a), it describes the vessel in use and then matches a candidate by the mixture shown in
its reference image. In (b), it combines left--right relations that hold in different views, shown in
frames~17 and~63, and applies the combined ordering to the query view. It answers \emph{left} for a \emph{behind}
target.
\par
\end{samepage}

\begin{figure*}[p]
\small
\captionsetup{skip=4pt}
\setlength{\smallskipamount}{1pt}
\setlength{\medskipamount}{4pt}
\input{figures/reasoning_cases_use}
\par\vspace{16pt}
\input{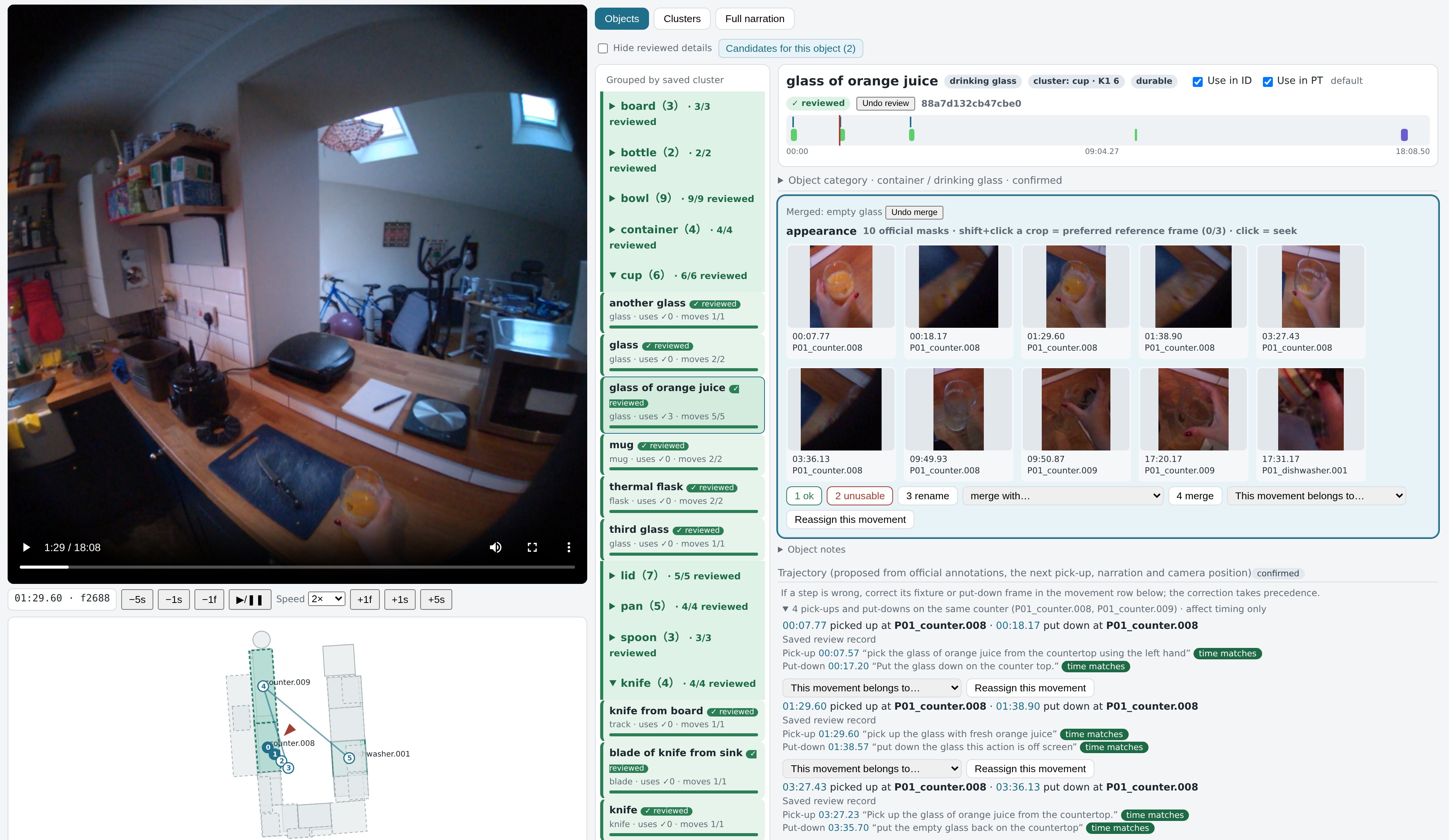}
\end{figure*}

\endgroup

\fi
\end{document}